\documentclass[10pt,twocolumn,letterpaper]{article}

\usepackage[pagenumbers]{cvpr}

\usepackage{float}
\usepackage{placeins}
\usepackage[dvipsnames]{xcolor}
\usepackage{booktabs}
\usepackage{makecell}
\usepackage{pifont}
\usepackage{threeparttable}
\usepackage{multirow}
\usepackage{adjustbox}
\usepackage{xcolor}
\usepackage{tikz}
\usepackage{colortbl}

\newcommand{\yes}{\ding{51}}
\newcommand{\no}{\textcolor{gray}{\ding{55}}}
\definecolor{c4dbody}{HTML}{637893}
\definecolor{c4dhandL}{HTML}{815FDB}
\definecolor{c4dhandR}{HTML}{25864F}
\definecolor{c4dclay}{HTML}{C05613}
\definecolor{c4dmaskhand}{HTML}{0066FF}
\definecolor{c4dmaskclay}{HTML}{8C7500}
\newcommand{\cbody}[1]{\textcolor{c4dbody}{#1}}
\newcommand{\chandL}[1]{\textcolor{c4dhandL}{#1}}
\newcommand{\chandR}[1]{\textcolor{c4dhandR}{#1}}
\newcommand{\cclay}[1]{\textcolor{c4dclay}{#1}}

\newcommand{\partialmark}{\textcolor{gray}{\ensuremath{\triangle}}}

\newcommand{\EvalNA}{\textemdash}

\newcommand{\datasetname}{\textup{\textsc{Clay4D}}}

\newcommand{\numartists}{3}
\newcommand{\numcaptures}{8}
\newcommand{\numsequences}{165}
\newcommand{\numhours}{2.2}
\newcommand{\numgroups}{157{,}000}
\newcommand{\numgroupspersequence}{950}
\newcommand{\numimages}{2.5}
\newcommand{\numexocameras}{17}
\newcommand{\numexoviews}{15--17}

\newcommand{\samplingrate}{20}

\newcommand{\numegoimages}{134{,}000}

\newcommand{\artistprofile}{seasoned ceramicists}

\usepackage{lato}
\newcommand{\figfont}{\flafamily}

\definecolor{cvprblue}{rgb}{0.21,0.49,0.74}
\usepackage[pagebackref,breaklinks,colorlinks,allcolors=cvprblue]{hyperref}
\usepackage[capitalize]{cleveref}
\crefname{section}{Sec.}{Secs.}
\Crefname{section}{Section}{Sections}
\Crefname{table}{Table}{Tables}
\crefname{table}{Tab.}{Tabs.}
\crefname{algocf}{Alg.}{Algs.}
\Crefname{algocf}{Algorithm}{Algorithms}

\makeatletter
\DeclareRobustCommand\onedot{\futurelet\@let@token\@onedot}
\def\@onedot{\ifx\@let@token.\else.\null\fi\xspace}

\def\ie{\emph{i.e}\onedot}

\makeatother

\newcommand{\img}{I}
\newcommand{\numcam}{C}
\newcommand{\campar}{\mathbf{Q}}
\newcommand{\proj}{\Pi}

\newcommand{\fbody}{f_{\text{body}}}
\newcommand{\fkp}{f_{\text{kp}}}
\newcommand{\fhand}{f_{\text{hand}}}
\newcommand{\fseg}{f_{\text{seg}}}
\newcommand{\fmvs}{f_{\text{mvs}}}

\newcommand{\smplx}{\boldsymbol{\Phi}'}
\newcommand{\smplxref}{\boldsymbol{\Phi}}

\newcommand{\shape}{\boldsymbol{\beta}}
\newcommand{\pose}{\boldsymbol{\theta}}
\newcommand{\posemean}{\bar{\boldsymbol{\theta}}}
\newcommand{\transl}{\boldsymbol{\gamma}}

\newcommand{\jreg}{J}
\newcommand{\handbox}{\mathbf{b}}
\newcommand{\kpt}{\boldsymbol{\mu}}
\newcommand{\vis}{p}
\newcommand{\visbar}{\bar{p}}
\newcommand{\joint}{\mathbf{X}}
\newcommand{\robust}{\rho}
\newcommand{\Ehand}{E_{\text{hand}}}
\newcommand{\Edata}{E_{\text{data}}}
\newcommand{\Elim}{E_{\text{lim}}}
\newcommand{\Etemp}{E_{\text{temp}}}
\newcommand{\Epen}{E_{\text{pen}}}
\newcommand{\wlim}{\lambda_{\text{lim}}}
\newcommand{\wtemp}{\lambda_{\text{temp}}}
\newcommand{\wpen}{\lambda_{\text{pen}}}
\newcommand{\limerr}{\mathbf{e}}
\newcommand{\limmat}{\mathbf{A}}
\newcommand{\limlo}{\mathbf{e}^{\min}}
\newcommand{\limhi}{\mathbf{e}^{\max}}
\newcommand{\handz}{\mathbf{z}}
\newcommand{\tempW}{\mathbf{W}}
\newcommand{\handmesh}{\mathcal{H}}
\newcommand{\hvtx}{\mathbf{x}}
\newcommand{\hnn}{\mathbf{q}}
\newcommand{\hnormal}{\mathbf{n}}
\newcommand{\pendepth}{d}
\newcommand{\penw}{\epsilon}

\newcommand{\labelmap}{\ell}
\newcommand{\depth}{D}
\newcommand{\wheelc}{\mathbf{w}}
\newcommand{\wheelax}{\mathbf{a}}
\newcommand{\state}{V}

\newcommand{\statehat}{\hat{V}}

\newcommand{\seen}{\mathcal{T}}
\newcommand{\tdecay}{\tau}
\newcommand{\meridian}{m}
\newcommand{\ctrl}{\mathbf{P}}
\newcommand{\axisoff}{\boldsymbol{\delta}}
\newcommand{\coef}{\boldsymbol{\Psi}}
\newcommand{\basis}{B}
\newcommand{\mbasis}{N}
\newcommand{\raddir}{\mathbf{e}}
\newcommand{\bweight}{\nu}
\newcommand{\prox}{\eta}
\newcommand{\ctime}{\tilde{t}}
\newcommand{\occ}{O}
\newcommand{\occw}{\omega}
\newcommand{\inside}{\chi}
\newcommand{\sd}{\mathrm{sd}}
\newcommand{\sigsoft}{\sigma}
\newcommand{\surf}{S}
\newcommand{\Eclay}{E_{\text{clay}}}
\newcommand{\Eprof}{E_{\text{prof}}}
\newcommand{\Ebend}{E_{\text{bend}}}
\newcommand{\wbend}{\lambda_{\text{bend}}}

\def\confName{CVPR}
\def\confYear{2027}

\title{\datasetname{}: A Video Dataset of Whole-Body and Hand Interactions with Deforming Clay}

\author{Zhewen Zheng \quad Simon Minami \quad Jyun-Ting Song \quad Nicol\'as Ugrinovic\\
Dina El-Zanfaly \quad Xiaoxuan Ma \quad Kris Kitani
}

\begin{document}
\twocolumn[{
\renewcommand\twocolumn[1][]{#1}
\maketitle
\begin{center}
  \captionsetup{type=figure}
  \includegraphics[width=\textwidth]{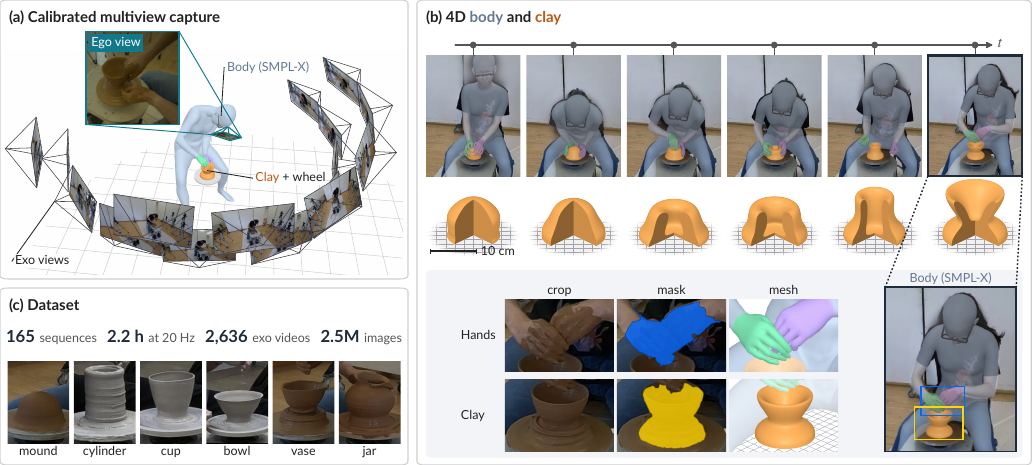}
  \captionof{figure}{\textbf{Overview of \datasetname{}, a multi-view 4D dataset of wheel-thrown pottery with joint annotations of the body, hands, and deforming clay.} (a)~Multi-view capture setup. (b)~4D annotations of an example sequence. (c)~Dataset statistics and example vessels.}
  \label{fig:teaser}
\end{center}
\vspace{2mm}

}]
\begin{abstract}
Reconstructing pottery making requires tracking the potter's whole-body and hand movements alongside the changing shape of the clay. This is challenging because the hands occlude the very regions of clay being deformed, while the clay's continuous deformation makes it difficult to attach markers that remain fixed relative to the material without interfering with the shaping process. Developing and evaluating reconstruction methods therefore requires data that jointly capture body motion, detailed hand movements, and evolving clay geometry, which no existing dataset provides. To address this gap, we introduce \datasetname{}, a multi-view ego--exo dataset of wheel-thrown pottery, together with a markerless annotation pipeline that reconstructs the body, both hands, and clay in a shared metric frame. \datasetname{} contains \numcaptures{} complete shaping sessions (\numsequences{} sequences, \numhours{} hours), recorded by \numexocameras{} synchronized, calibrated exo cameras and Aria glasses, with SMPL-X body and hand annotations and time-varying clay surfaces. Our pipeline first fits SMPL-X across views and refines hand geometry through multi-view triangulation. We then leverage the reconstructed hands to guide clay reconstruction through multi-view volumetric fusion, which recovers clay occupancy across views while excluding hand-occupied regions. Finally, we aggregate occupancy across time and exploit the rotational symmetry of wheel-thrown clay to fit parametric surfaces of revolution, yielding complete and temporally consistent clay geometry. We benchmark existing monocular hand, object, and hand--object reconstruction methods on \datasetname{}, highlighting their limitations in reconstructing hand motion and clay deformation during shaping.
\end{abstract}

\section{Introduction}
\label{sec:intro}
Reconstructing pottery making requires capturing the potter's whole-body and hand movements alongside the evolving shape of the clay. On the wheel, a potter transforms a lump of spinning clay into a vessel through continuous hand manipulation. Understanding this process requires jointly reconstructing three interconnected components: the potter's body, which captures how they position and move around the wheel; both hands, which reveal the detailed manipulation of the clay; and the evolving clay geometry, which records the physical outcome of these interactions.

Capturing these components together presents two fundamental challenges. First, the hands frequently occlude the very regions of clay undergoing deformation. For example, when raising a vessel's wall, the potter holds the clay between both hands, hiding the regions undergoing the greatest shape changes (\cref{fig:teaser}b). Second, unlike rigid objects, deforming clay has no fixed geometry to track over time. Its soft surface cannot reliably hold markers that remain fixed relative to the material, and attaching markers risks interfering with the shaping process itself. Studying and advancing reconstruction of pottery making requires data that jointly capture whole-body motion, detailed hand movements, and evolving clay geometry.

However, no existing dataset provides these annotations (\cref{tab:dataset-positioning}). Most whole-body and hand--object interaction datasets~\cite{taheri2020grab,bhatnagar2022behave,fan2023arctic,song2026contact4d,chao2021dexycb,liu2022hoi4d} focus on rigid or articulated objects, capturing human--object interactions without the shape changes induced by manipulation. The closest dataset to our setting~\cite{xie2023hmdo} captures hands deforming objects, but lacks whole-body motion and therefore provides only a partial account of the interaction.

To bridge this gap, we introduce \datasetname{}, a multi-view ego--exo dataset of wheel-thrown pottery, together with a markerless annotation pipeline that reconstructs the potter's body, both hands, and deforming clay in a shared metric frame (\cref{fig:teaser}). \datasetname{} contains \numcaptures{} complete pottery-making sessions (\numsequences{} sequences, \numhours{} hours), each capturing the transformation of a lump of clay into a finished vessel. Our capture setup combines \numexocameras{} synchronized, calibrated exo cameras surrounding the wheel with Aria glasses~\cite{engel2023projectaria}, providing complementary external and egocentric observations of shaping process. All sequences are annotated with SMPL-X body, hands and time-varying clay surfaces.

To obtain these annotations, we develop a markerless pipeline that first reconstructs the body and hands, then leverages the reconstructed hands to recover the deforming clay despite severe occlusion (\cref{fig:pipeline}). Specifically, we fit SMPL-X across views and refine hand geometry through multi-view triangulation, obtaining detailed hand reconstructions in the shared metric frame. We then introduce multi-view volumetric fusion to recover clay occupancy from multi-view segmentation and depth, explicitly excluding regions occupied by the reconstructed hands. Finally, we aggregate occupancy across time and exploit the approximate rotational symmetry of wheel-thrown clay to fit parametric surfaces of revolution. This yields complete and temporally consistent clay geometry, including regions persistently occluded by the hands.

Using \datasetname{}, we benchmark existing monocular hand, whole-body, object, and hand--object reconstruction methods, revealing substantial limitations in reconstructing pottery making under severe occlusion and continuous deformation. In particular, body and hand reconstruction accuracy degrades in complex interactions, while object reconstruction methods struggle to recover the complete clay geometry, often missing the vessel's hollow interior and temporal shape changes. These results highlight the challenges that remain in reconstructing contact-rich interactions with deformable objects. We hope \datasetname{} will facilitate future research on 4D reconstruction of human interactions with deformable objects, with potential applications in immersive craft teaching and digital preservation. Our contributions are as follows:
\begin{itemize}
    \item We introduce \datasetname{}, the first dataset providing joint annotations of the whole body, both hands, and deforming clay throughout complete pottery-making processes.
    \item We develop a markerless annotation pipeline that reconstructs the potter's body, both hands, and evolving clay geometry in a shared metric frame, recovering hand-occluded clay through multi-view volumetric fusion and temporal geometric constraints.
    \item We conduct a systematic benchmark of existing monocular reconstruction methods on \datasetname{}, revealing key limitations in reconstructing human interactions with continuously deforming objects under severe occlusion.
\end{itemize}

\section{Related Work}

\noindent\textbf{Whole-body, hand, and ego--exo capture.} Massively multiview systems resolve occlusion in markerless
capture~\cite{joo2015panoptic}, AMASS unifies marker-based motion in one body
model~\cite{mahmood2019amass}, and EgoBody pairs egocentric sensing with
multiview RGB-D bodies~\cite{zhang2022egobody}. Recent methods fit SMPL-X to
multiview video~\cite{velasquez2026mamma}, regress multiview keypoints across
camera layouts~\cite{liao2024mvgformer}, or recover a full body with hands
and feet from one image~\cite{yang2026sam3dbody}. Ego-Exo4D records paired
first- and third-person skilled activity at scale~\cite{grauman2024egoexo4d},
a precedent for our capture setting, but does not reconstruct the material.
Hand reconstruction has moved from the MANO model~\cite{romero2017mano} to
single-frame estimators~\cite{pavlakos2024hamer,potamias2025wilor}, temporally
coherent trajectories~\cite{ye2026haptic,zhang2025hawor}, and calibrated or
uncalibrated multiview hands~\cite{yang2025poemv2,lin2026omnihands}. In clay
shaping, both hands stay close, occlude each other, and are hidden by a
surface that keeps changing.

\vspace{0.6em}
\noindent\textbf{Rigid and articulated hand--object interaction.} GRAB~\cite{taheri2020grab}, HUMOTO~\cite{lu2025humoto},
BEHAVE~\cite{bhatnagar2022behave}, and InterCap~\cite{huang2024intercap}
capture whole-body interaction with rigid or articulated objects, and
Contact4D adds pressure-sensor finger contact during furniture
assembly~\cite{song2026contact4d}. Hand--object datasets record hand and
object pose at growing scale and view
count~\cite{chao2021dexycb,liu2022hoi4d,fan2023arctic,banerjee2025hot3d,fu2025gigahands,pokhariya2024manus,rim2026show3d}.
All describe the object by a fixed mesh under a rigid or articulated
transform, which cannot express an object whose shape accumulates the effect
of earlier contact. Contact4D and DyTact add measured contact, from sensors
or a physical reference~\cite{song2026contact4d,cong2026dytact}. \Cref{tab:dataset-positioning}
compares these datasets with \datasetname{}.
\begin{table}[t]
\centering
\caption{\textbf{Comparison of existing HOI datasets.}
\emph{Ego+Exo}: synchronized first- and third-person video.
\emph{Body+fingers}: full body with articulated hands.
\emph{3D obj.}: the object surface is annotated in 3D.
\emph{Perm.\ deform.}: the object keeps the shape that contact gives it.
\emph{No hand instr.}: no markers or sensors are attached to the hands.
\emph{Skilled}: trained practitioners performing their own craft, rather than participants following a scripted task.
\partialmark{} denotes partial or subset-only coverage.}
\label{tab:dataset-positioning}
\footnotesize
\setlength{\tabcolsep}{2pt}
\begin{tabular*}{\columnwidth}{@{\extracolsep{\fill}}lcccccc@{}}
\toprule
Dataset & \makecell{Ego+\\Exo} & \makecell{Body+\\fingers} & \makecell{3D\\obj.} & \makecell{Perm.\\deform.} & \makecell{No hand\\instr.} & Skilled \\
\midrule
Ego-Exo4D~\cite{grauman2024egoexo4d} & \yes & \partialmark & \no  & \no & \yes & \yes \\
GRAB~\cite{taheri2020grab}           & \no  & \yes & \yes & \no & \no  & \no \\
HUMOTO~\cite{lu2025humoto}           & \no  & \yes & \yes & \no & \no  & \no \\
BEHAVE~\cite{bhatnagar2022behave}    & \no  & \partialmark & \yes & \no & \yes & \no \\
InterCap~\cite{huang2024intercap}    & \no  & \yes & \yes & \no & \yes & \no \\
ARCTIC~\cite{fan2023arctic}          & \yes & \yes & \yes & \no & \no  & \no \\
HMDO~\cite{xie2023hmdo}              & \no  & \no  & \yes & \no & \yes & \no \\
Contact4D~\cite{song2026contact4d}   & \yes & \yes & \no  & \no & \no  & \no \\
\addlinespace[2pt]
\rowcolor{gray!12}
\textbf{\datasetname{} (ours)}       & \yes & \yes & \yes & \yes & \yes & \yes \\
\bottomrule
\end{tabular*}
\end{table}

\vspace{0.6em}
\noindent\textbf{Deformable interaction and reconstruction.} The closest precedent, HMDO, captures hands deforming dolls with ten cameras
and jointly optimizes hand and object motion~\cite{xie2023hmdo};
\datasetname{} adds the full actor, an ego view, permanent deformation, and
complete processes. DeformingThings4D~\cite{li20214dcomplete} and
DexDeform~\cite{li2023dexdeform} target synthetic shape completion and
robotic deformable manipulation. Multiview reconstruction, per frame with a
neural implicit surface~\cite{wang2023neus2} or
feed-forward~\cite{keetha2026mapanything}, does not model the hands that hide
and reshape the clay, and monocular hand--object methods assume a rigid
object~\cite{fan2024hold,on2025bigs,xie2025intertrack,chen2025hort,chen2026forehoi}.

\section{\datasetname}
\label{sec:dataset}

\begin{figure*}[t]
  \centering
  \includegraphics[width=\textwidth]{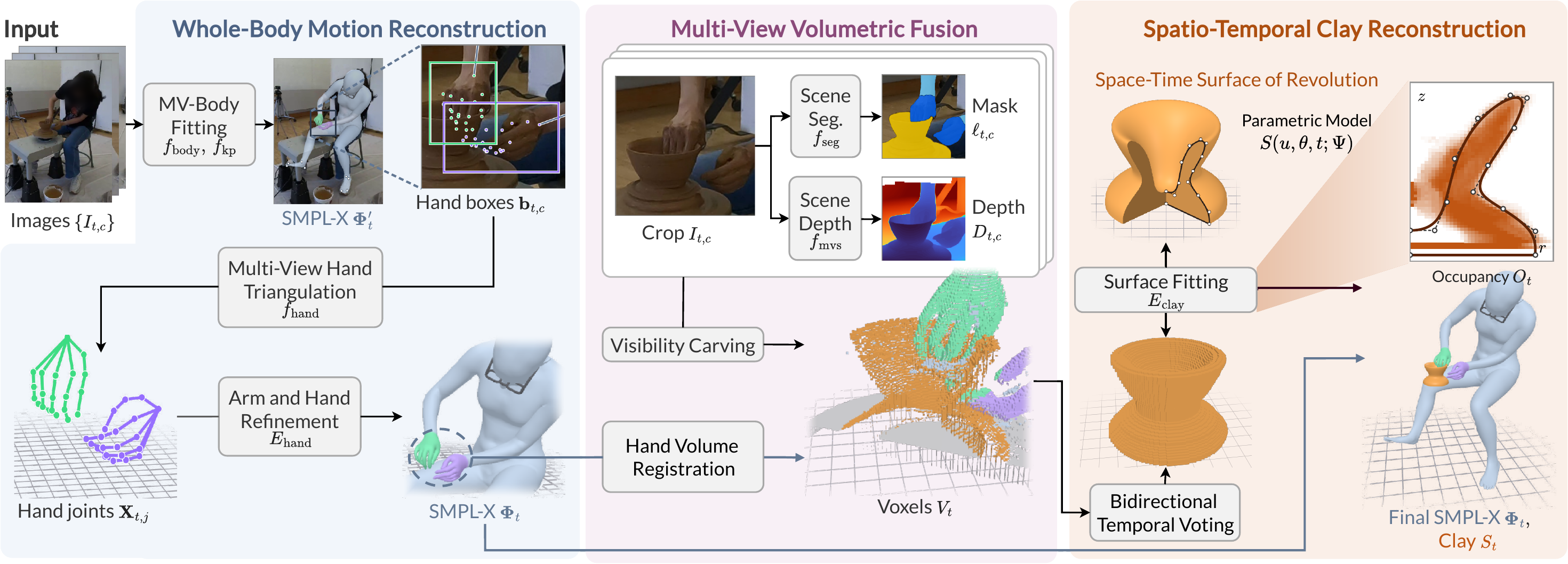}
  \caption{\textbf{Overview of the \datasetname{} annotation pipeline.} Given multi-view images $\{\img_{t,c}\}$, we reconstruct the \cbody{SMPL-X body} and hands $\smplxref_t$ and the \cclay{clay} surface $\surf_t$ in a shared metric frame. (1) Whole-body motion reconstruction (\cref{sec:human}) fits SMPL-X $\smplx_t$ across views, triangulates the hand joints $\joint_{t,j}$ inside the hand boxes $\handbox_{t,c}$ that $\fhand$ detects and $\smplx_t$ associates with each hand, and refines the arms and the \chandL{left} and \chandR{right} hands to them, giving $\smplxref_t$. (2) Multi-view volumetric fusion (\cref{sec:fusion}) carves the voxels $\state_t$ from per-view masks $\labelmap_{t,c}$ and depth $\depth_{t,c}$, and registers the hand volumes of $\smplxref_t$ into them. (3) Spatio-temporal clay reconstruction (\cref{sec:clay}) aggregates the voxels across time by bidirectional temporal voting into the radial occupancy $\occ_t$, exploiting the rotational symmetry of wheel-thrown clay, and fits the space-time surface of revolution $\surf(u,\theta,t;\coef)$ to it by minimizing $\Eclay$, yielding the clay surface $\surf_t$.}
  \label{fig:pipeline}
\end{figure*}

To capture the whole body and both hands as they interact with the deforming clay, we build a multi-view ego--exo capture setup around the potter's wheel (\cref{sec:setup}). Given the captured images $\{\img_{t,c}\}$, synchronized across calibrated cameras $c\in\{1,\dots,\numcam\}$ at time steps $t\in\{1,\dots,T\}$, we propose an annotation pipeline (\cref{sec:human,sec:fusion,sec:clay}) that reconstructs SMPL-X $\smplxref_t$ of the body and both hands and the clay surface $\surf_t$ for every timestep $t$ in one metric world frame (\cref{fig:pipeline}). \Cref{sec:statistics} presents dataset statistics.

\subsection{Data Collection Setup}
\label{sec:setup}

Our capture setup is designed to see the artist's body from all sides, the hands at the clay up close, and the inside of the vessel from the artist's own viewpoint, throughout complete pottery-making sessions. See \cref{sec:suppcapture} for additional details.

\vspace{0.55em}
\noindent\textbf{Multi-View Capture System.} We place \numexocameras{} static GoPro HERO10 Black cameras in a fan-shaped layout around the potter's wheel, at different heights (\cref{fig:teaser}a). Together they cover the whole body and observe the hand--clay interaction from many directions, so that a region hidden in one view can be visible in another. Each camera records $3840\times2160$ video at 60~fps. In addition, the artist wears Project Aria glasses~\cite{engel2023projectaria}, whose RGB camera records an ego view at 20~fps that looks down into the vessel.

\vspace{0.55em}
\noindent\textbf{Camera Calibration.} We jointly estimate the static cameras' intrinsics and extrinsics using
SfM~\cite{schonberger2016colmap}. We then align the SfM reconstruction
with Aria's metric SLAM trajectory~\cite{engel2023projectaria} using
a similarity transform estimated by Procrustes alignment, placing
all cameras in a common metric world frame.
We denote the resulting intrinsics and extrinsics of camera $c$ by
$\campar_c$, and its perspective projection by
$\proj(\joint,\campar_c)$, which maps a world point $\joint$ to
image coordinates.

\vspace{0.55em}
\noindent\textbf{Synchronization.} We synchronize all cameras to a shared LTC timecode. The exocentric
cameras record this timecode directly, while Aria is jam-synchronized
by capturing a QR code encoding the same timecode.
We then sample all videos on a common \samplingrate~Hz time grid,
selecting the source frame closest to each grid instant.
We call each grid instant a time step, and denote the image from camera
$c\in\{1,\dots,\numcam\}$ at time step $t$ by $\img_{t,c}$.

\subsection{Whole-Body Motion Reconstruction}
\label{sec:human}

We fit SMPL-X to multi-view images to reconstruct the body and hands
in a common world frame (\cref{fig:pipeline}). To capture fine-grained
finger motion, we estimate keypoints from hand crops and use the body
fit to associate hand detections across views. We then refine the
SMPL-X arm and hand poses using triangulated keypoints and regularize
them with anatomical and temporal priors.

\subsubsection{Multi-View Body Fitting}
We apply a multi-view body estimator $\fbody$~\cite{velasquez2026mamma} to the multi-view sequences
to estimate SMPL-X~\cite{pavlakos2019smplx} parameters
$\smplx_t=\{\shape,\pose_t,\transl_t\}$, where shape $\shape$ is
shared across the sequence, while pose $\pose_t$ and translation
$\transl_t$ vary per frame.
We reduce body temporal jitter by applying a Savitzky--Golay filter to
the root and body-joint rotations and translation. To improve foot estimates under occlusion in our capture setting,
we further refit the legs to triangulated foot keypoints detected by a keypoint detector
$\fkp$~\cite{jiang2024rtmw} across views.

\subsubsection{2D Hand Estimation and Association.}

In each view, a hand pose estimator $\fhand$~\cite{potamias2025wilor}
detects hand boxes $\handbox_{t,c}$ and estimates 3D hand keypoints in
each box. We assign each estimate to the left or right hand
by comparing it with the corresponding hand in the body fit
$\smplx_t$, using image-region overlap, 2D keypoint similarity, and a
3D OKS-style similarity threshold normalized by hand size.
We then project the assigned 3D keypoints into the image
to obtain $\kpt_{t,c,j}$, indexed by time $t$, camera $c$, and
joint $j\in\{1,\dots,42\}$, with 21 joints per hand.

\vspace{0.55em}
\noindent\textbf{Visibility-Weighted Triangulation.}
We use a hand visibility detector~\cite{hara2026hand} to estimate
a visibility probability $\vis_{t,c,j}$ for each keypoint
$\kpt_{t,c,j}$, reducing the influence of occluded observations
during triangulation. We initialize each 3D joint $\joint_{t,j}$
using visibility-weighted DLT and refine it by minimizing
the weighted reprojection error:
\begin{equation}
\small
  \joint_{t,j}=\arg\min_{\joint}\sum_{c}\vis_{t,c,j}\,
  \robust\big(\|\kpt_{t,c,j}-\proj(\joint,\campar_c)\|\big),
  \label{eq:triangulation}
\end{equation}
where $\robust$ is a robust loss function.
We retain joints supported by sufficiently many visible views,
interpolate missing positions between retained time steps,
and apply a short temporal filter to reduce residual jitter
(see \cref{sec:suppcapture} for more details).

\subsubsection{Hand Pose Refinement}
We refine the initial SMPL-X mesh by jointly adjusting hand placement
and finger articulation to match the triangulated 3D hand joints.
Specifically, we optimize the shoulder, elbow, wrist, and finger
rotations in the SMPL-X pose parameters $\pose_t$, while keeping
shape, translation, and all remaining pose parameters fixed at
their initial values in $\smplx_t$. The refined parameters
$\smplxref_t$ are obtained by minimizing
\begin{align}
\small
  \Ehand(\smplxref) &= \Edata
  + \wlim\Elim \nonumber\\
  &\quad + \wtemp\Etemp
  + \wpen\Epen,
  \label{eq:hand}\\
  \Edata &= \sum_{t,j}\visbar_{t,j}\,
  \robust\big(\|\jreg_j(\smplxref_t)-\joint_{t,j}\|\big),
  \label{eq:hand-data}
\end{align}
where $\jreg_j(\smplxref_t)$ is hand joint $j$ of the refined
SMPL-X mesh and $\visbar_{t,j}$ is the confidence of the triangulated
joint $\joint_{t,j}$. The joint-limit term $\Elim$ constrains finger
rotations to ranges derived from motion capture~\cite{fan2023arctic};
the temporal term $\Etemp$ penalizes hand-joint and rotational
acceleration; and the penetration term $\Epen$ discourages
interpenetration between the hands. Each $\lambda$ weights its
corresponding term. \Cref{sec:suppimplementation} provides more implementation details.

\subsection{Multi-View Volumetric Fusion}
\label{sec:fusion}
Having reconstructed the body and hands $\smplxref_t$, we leverage the reconstructed hands to guide clay reconstruction. We first recover the occupancy of the clay in a voxel grid by fusing all views at each time step, while excluding the regions occupied by the hands (\cref{fig:pipeline}). We then aggregate this occupancy across time and fit a parametric surface of revolution to it (\cref{sec:clay}).

\vspace{0.55em}
\noindent\textbf{Visibility Carving.} A segmenter $\fseg$~\cite{carion2025sam3} labels every image into clay, hand,
arm, wheel, and background, giving masks
$\labelmap_{t,c}=\fseg(\img_{t,c})$, and a multi-view stereo model
$\fmvs$~\cite{izquierdo2025mvsanywhere} estimates metric depth
$\depth_{t,c}$. We fuse them over all cameras into a coarse voxel grid
$\state_t$ aligned with the wheel head, which we model as a flat disc with centre $\wheelc$ and axis
$\wheelax$, kept separate from the deforming clay. The state
$\state_t(v)\in\{0,1,2,3,4\}$ of voxel $v$ is 2, 3, or 4 when several cameras
measure a surface there labelled clay, hand (hand or arm), or wheel; 1 (free)
when camera rays pass through it to a surface behind, which carves it out of
the grid; and 0 (unseen) otherwise. Depth measures only the surface of a hand, which would leave the
space inside it unseen and open to being filled with clay. We therefore
register the hand meshes of $\smplxref_t$ to $\depth_{t,c}$ and set the voxels
inside them to hand, which removes the space the hands occupy from the clay
(Hand Volume Registration in \cref{fig:pipeline}; details in
\cref{sec:supp-annotation}).

\subsection{Spatio-Temporal Clay Reconstruction}
\label{sec:clay}
Having recovered the voxel grids $\state_t$, we reconstruct a complete and
temporally consistent clay surface. We first aggregate the occupancy across
time by bidirectional temporal voting, which recovers the clay hidden by the
hands at each time step. We then leverage the approximate rotational symmetry
of wheel-thrown clay to represent the clay by a space-time surface of
revolution, and fit it to the aggregated occupancy (\cref{fig:pipeline}).

\vspace{0.55em}
{Bidirectional Temporal Voting.} In any time step the hands hide much of the clay. Each unseen voxel takes
the state observed most in the time steps before and after, weighted by
temporal distance,
\begin{equation}
  \statehat_t(v) = \arg\max_k \sum_{t'\in\seen_v} e^{-|t-t'|/\tdecay}\,
  [\,\state_{t'}(v)=k\,],
  \label{eq:carry}
\end{equation}
where $\seen_v$ are the time steps in which $v$ is seen, $\tdecay$ is a time
constant, and $[\cdot]$ is the indicator. Seen voxels keep their state.
We then use the rotational symmetry of the clay about the throwing axis, the
line through the clay's centre parallel to the wheel axis $\wheelax$. About
this axis, each radius $r$ and height $z$ defines a ring of voxels. The radial
occupancy $\occ_t(r,z)\in[0,1]$ is the fraction of the ring's voxels that are
clay, among those whose state is seen or inferred, and its weight
$\occw_t(r,z)$ counts these voxels, with seen voxels weighted more than
inferred ones.

\vspace{0.55em}
\noindent\textbf{Space-Time Surface of Revolution.} We represent the cross-section of the clay at time $t$ by one closed meridian
curve $\meridian_t(u)=\big(r_t(u),z_t(u)\big)$, $u\in[0,1]$, in the half-plane
of radius $r$ and height $z$, which starts on the axis, stands on the disc, and
closes on the axis, so one curve covers solid forms, walls, and cavities alike.
All meridians of a sequence come from one cubic B-spline over $u$ and contact
time $\ctime$, and revolving them about the throwing axis gives the space-time surface of revolution:
\begin{align}
  \meridian(u,\ctime;\coef) &= \textstyle\sum_n\sum_i \basis_n(\ctime)\,\mbasis_i(u)\,\coef_{n,i},
  \label{eq:meridian}\\
  \surf(u,\theta,t;\coef) &= \wheelc + \axisoff + r_t(u)\,\raddir(\theta) + z_t(u)\,\wheelax,
  \label{eq:revolution}
\end{align}
where $\meridian_t(u)=\meridian\big(u,\ctime(t);\coef\big)$, $\mbasis_i$ and
$\basis_n$ are cubic B-spline bases with knots uniform in $u$ and in $\ctime$,
$\raddir(\theta)$ is the unit vector at azimuth $\theta$ perpendicular to
$\wheelax$, and $\axisoff$ offsets the throwing axis from the disc centre
$\wheelc$. The clay surface at time $t$ is the slice
$\surf_t(u,\theta)=\surf(u,\theta,t;\coef)$, and its control points are
$\ctrl_{t,i}=\sum_n\basis_n(\ctime(t))\,\coef_{n,i}$. The coefficients
$\coef=\{\coef_{n,i}\}$ are the clay's parameters, as $\smplxref_t$ are the
body's; a surface of revolution does not change as the wheel spins, so the
wheel's rotation needs no tracking. Contact time $\ctime$ advances only while
a hand of $\smplxref_t$ is near the clay, so the surface stays exactly
constant whenever no hand touches it.

\vspace{0.55em}
\noindent\textbf{Surface Fitting.} Revolution turns the 3D fit into a 2D one: we fit to $\occ_t$ the soft
inside indicator of the meridian,
$\inside_{\meridian_t}(r,z)=\operatorname{sigmoid}\big(\sd_{\meridian_t}(r,z)/\sigsoft\big)$,
where $\sd_{\meridian_t}$ is the signed distance to $\meridian_t$, positive
inside, and $\sigsoft$ is annealed from coarse to fine:
\begin{equation}
  \Eprof = \sum_t\sum_{r,z}\occw_t(r,z)\,
  \mathrm{BCE}\big(\inside_{\meridian_t}(r,z),\,\occ_t(r,z)\big),
  \label{eq:profile}
\end{equation}
where BCE is the binary cross-entropy. We minimize $\Eclay(\coef)$, the sum
of $\Eprof$ and regularizers on bending, wall thickness, and the change of
$\coef_n$ over $n$ (\cref{sec:suppcapture}).

\subsection{Dataset Statistics}
\label{sec:statistics}

\begin{figure*}[t]
  \centering
  \includegraphics[width=\textwidth]{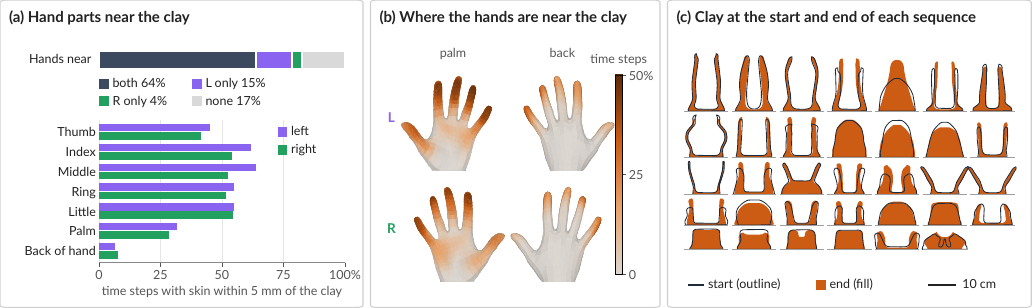}
  \caption{\textbf{Data distribution} over 34 sequences
  (529{,}379 frames). (a)~Share of time steps in
  which each part of the left and right hand has skin within 5\,mm of the
  reconstructed clay surface or inside it; the bar on top splits the time steps by
  how many hands are that near. Both hands are near the clay in 64\% of time steps;
  the four fingers come near it in 52--64\% of time steps, the thumb in 41--45\%,
  and the palm in 28--32\%.
  (b)~The same share for every vertex of the SMPL-X hands, shown in their rest
  pose. (c)~Cross-sections of the clay at the first (outline) and last (fill)
  time step of each of these sequences, at true relative size and sorted by height;
  24 of the 34 end as open vessels.}
  \label{fig:data-distribution}
\end{figure*}

\datasetname{} contains \numsequences{} sequences from \numartists{}
\artistprofile{} across \numcaptures{} sessions, totaling \numhours{} hours
and \numgroups{} time steps. Sequences span an average of
\numgroupspersequence{} consecutive time steps.
The dataset includes \numimages{}M exocentric images from
\numexoviews{} usable views and \numegoimages{} Aria images.
We release SMPL-X body and hand annotations, time-varying clay
surfaces, and per-view label maps of clay, hands, arms, and the wheel
rendered from temporally propagated voxels.
\Cref{fig:data-distribution} summarizes hand proximity to the clay
and changes in clay geometry within sequences.

\vspace{0.55em}
\noindent\textbf{Qualitative Examples.} \Cref{sec:suppexp} shows the body, hand, and clay annotations over seven
time steps of three sequences from three captures, chosen at a wide stride
so that the clay visibly changes between columns.

\section{Experiments}
\label{sec:experiments}

In this section, we first describe the experimental setup. We then benchmark
existing reconstruction methods on \datasetname{} and validate our whole-body
annotation on ARCTIC. Finally, we ablate the individual components of our
annotation pipeline.

\subsection{Experimental Setup}

\noindent\textbf{Datasets.} We benchmark existing methods on 34 evaluation sequences of \datasetname{}
and their static exo views. The sequences are drawn at random by sequence
and hold 20\% of the time steps of \datasetname{} (31,295 time steps). We
validate our whole-body annotation on ARCTIC~\cite{fan2023arctic},
whose marker-based annotations are independent of it. We use the public
validation subject s05, since the annotations of the test subject are
withheld, together with its eight allocentric views and five of its sequences
(\cref{sec:suppimplementation}). Since the objects of ARCTIC are rigid and articulated,
we evaluate clay reconstruction on the evaluation sequences of
\datasetname{}. Note that WiLoR, our
hand pose estimator, lists ARCTIC among its training data (subjects
unspecified), while MAMMA~\cite{velasquez2026mamma}, our body estimator, does not.

\vspace{0.6em}
\noindent\textbf{Baselines.} We evaluate existing hand, object, and hand--object reconstruction methods.
For hands, we evaluate methods that recover MANO hands per frame
(HaMeR~\cite{pavlakos2024hamer}, Hamba~\cite{dong2024hamba},
WiLoR~\cite{potamias2025wilor}) or over a video
(HaWoR~\cite{zhang2025hawor}, HaPTIC~\cite{ye2026haptic},
HandFlow~\cite{xu2026handflow}). Each method receives the hand box projected from our
annotation in every static exo view at every second time step. For objects, we evaluate general methods that
reconstruct the clay from one image (MapAnything~\cite{keetha2026mapanything},
SAM 3D Objects~\cite{sam3dteam2025sam3d}) or a video
(Lift4D~\cite{litman2026lift4d}). Each method receives one front exo view at every fifth time
step and the annotated clay mask. For hand--object reconstruction, we evaluate iHOI~\cite{ye2022ihoi},
MCC-HO~\cite{wu2024mccho}, EasyHOI~\cite{liu2025easyhoi},
HORT~\cite{chen2025hort}, ForeHOI~\cite{chen2026forehoi},
GraG~\cite{aytekin2026graspgaussiansfastmonocular}, HOLD~\cite{fan2024hold}, and
MagicHOI~\cite{wang2025magichoi}, which reconstruct a
hand-held object, and some the right hand, given the right hand's box or the
right-hand and clay masks. For fairness, we run each method with its released code and default settings and
provide the inputs its paper assumes, plus oracle localization from our annotations,
so the scores measure reconstruction rather than detection.
We give each method's frames,
cameras, and inputs in the supplement (\cref{sec:suppimplementation}); GraG is scored on two 8-frame windows per
sequence. In the supplement, we also evaluate whole-body recovery with SAM 3D
Body~\cite{yang2026sam3dbody} (\cref{tab:single-view-body}) and multiview
methods (\cref{tab:multi-view-baselines}).

\vspace{0.6em}
\noindent\textbf{Metrics.} For hands, we compare
21 joints per hand, matched by anatomical name across MANO, MHR, and
SMPL-X. We report MPJPE and PVE after aligning the wrist, and PA-MPJPE after a
similarity Procrustes alignment. For bodies, we use the 12 limb joints after aligning
the pelvis. For clay, we report Chamfer-$L_1$ (CD-$L_1$) and F-score at 5 and
10\,mm (F@5, F@10) after a similarity ICP, which fits pose and scale but no
deformation. We score each method only on the quantities it outputs; hand--object
methods without a refined hand mesh in camera coordinates (iHOI, HORT,
MCC-HO, ForeHOI) are scored on the object only. Errors are in mm, accelerations in mm/s$^2$, and F-scores in
\%. We average the scores over the valid outputs.

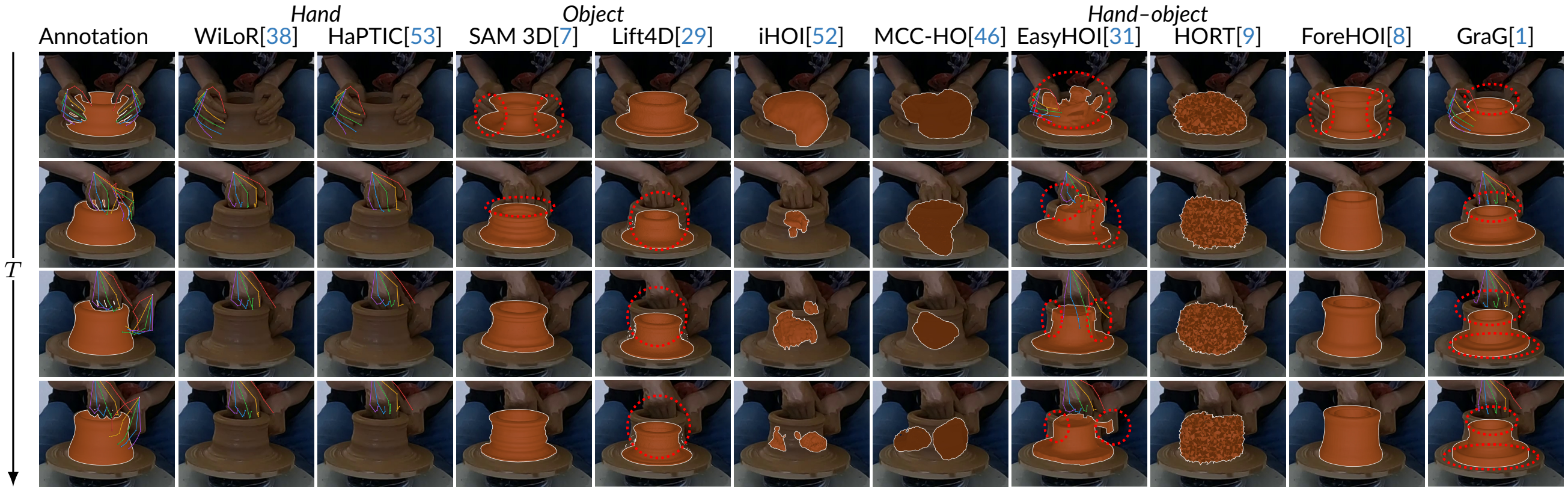
\begin{figure*}[t]
  \centering
  \setlength{\tabcolsep}{0.5pt}
  \renewcommand{\arraystretch}{0.4}
  \newlength{\hoicell}\setlength{\hoicell}{0.0855\textwidth}
  \newcommand{\hoitile}[2]{%
    \includegraphics[width=\hoicell]{sec/4_experiments_imgs/hoi_v2/#1_#2.jpg}}
  \newcommand{\hoitilec}[3]{%
    \begin{tikzpicture}[x=\hoicell, y=\hoih, baseline=0pt]
      \node[inner sep=0, anchor=south west] at (0,0) {\hoitile{#1}{#2}};
      \foreach \ex/\ey/\erx/\ery in {#3}
        {\draw[overlay, red, line width=0.8pt, densely dotted] (\ex,\ey) ellipse [x radius=\erx, y radius=\ery];}
    \end{tikzpicture}}
  \newlength{\hoih}\settoheight{\hoih}{\hoitile{gt}{80}}
  \scriptsize
  {\figfont\begin{tabular}{@{}c*{11}{c}@{}}
    & \multicolumn{1}{c}{} & \multicolumn{2}{c}{\textit{Hand}} & \multicolumn{2}{c}{\textit{Object}}
    & \multicolumn{6}{c}{\textit{Hand--object}} \\
    & \makecell{Annotation\phantom{[0]}} & \makecell{WiLoR\cite{potamias2025wilor}} & \makecell{HaPTIC\cite{ye2026haptic}} & \makecell{SAM 3D\cite{sam3dteam2025sam3d}} & \makecell{Lift4D\cite{litman2026lift4d}} & \makecell{iHOI\cite{ye2022ihoi}} & \makecell{MCC-HO\cite{wu2024mccho}} & \makecell{EasyHOI\cite{liu2025easyhoi}} & \makecell{HORT\cite{chen2025hort}} & \makecell{ForeHOI\cite{chen2026forehoi}} & \makecell{GraG\cite{aytekin2026graspgaussiansfastmonocular}} \\[1pt]
    \tikz[remember picture,baseline=0pt]\coordinate (hoiTop) at (0,\hoih);\hspace{7pt}
    & \hoitile{gt}{80}
    & \hoitile{wilor}{80}
    & \hoitile{haptic}{80}
    & \hoitilec{sam3d}{80}{0.259/0.405/0.115/0.193,0.688/0.397/0.103/0.196}
    & \hoitile{lift4d}{80}
    & \hoitile{ihoi}{80}
    & \hoitile{mccho}{80}
    & \hoitilec{easyhoi}{80}{0.447/0.547/0.282/0.265}
    & \hoitile{hort}{80}
    & \hoitilec{forehoi}{80}{0.244/0.423/0.087/0.191,0.662/0.420/0.087/0.226}
    & \hoitilec{grag}{80}{0.471/0.554/0.199/0.143} \\

    & \hoitile{gt}{480}
    & \hoitile{wilor}{480}
    & \hoitile{haptic}{480}
    & \hoitilec{sam3d}{480}{0.473/0.574/0.254/0.091}
    & \hoitilec{lift4d}{480}{0.478/0.439/0.214/0.273}
    & \hoitile{ihoi}{480}
    & \hoitile{mccho}{480}
    & \hoitilec{easyhoi}{480}{0.374/0.617/0.149/0.171,0.703/0.419/0.101/0.225}
    & \hoitile{hort}{480}
    & \hoitile{forehoi}{480}
    & \hoitilec{grag}{480}{0.479/0.573/0.207/0.140} \\

    & \hoitile{gt}{799}
    & \hoitile{wilor}{799}
    & \hoitile{haptic}{799}
    & \hoitile{sam3d}{799}
    & \hoitilec{lift4d}{799}{0.460/0.571/0.217/0.278}
    & \hoitile{ihoi}{799}
    & \hoitile{mccho}{799}
    & \hoitilec{easyhoi}{799}{0.302/0.553/0.073/0.172,0.649/0.537/0.088/0.200}
    & \hoitile{hort}{799}
    & \hoitile{forehoi}{799}
    & \hoitilec{grag}{799}{0.461/0.655/0.254/0.163,0.488/0.297/0.330/0.116} \\
    \tikz[remember picture,baseline=0pt]{\coordinate (hoiBot) at (0,0); \draw[overlay,-latex,line width=0.6pt] (hoiTop) -- node[fill=white,inner sep=1pt]{$T$} (hoiBot);}\hspace{7pt}
    & \hoitile{gt}{1119}
    & \hoitile{wilor}{1119}
    & \hoitile{haptic}{1119}
    & \hoitile{sam3d}{1119}
    & \hoitilec{lift4d}{1119}{0.473/0.565/0.230/0.294}
    & \hoitile{ihoi}{1119}
    & \hoitile{mccho}{1119}
    & \hoitilec{easyhoi}{1119}{0.751/0.562/0.127/0.163,0.338/0.567/0.089/0.146}
    & \hoitile{hort}{1119}
    & \hoitile{forehoi}{1119}
    & \hoitilec{grag}{1119}{0.474/0.623/0.187/0.134,0.466/0.281/0.349/0.118} \\
  \end{tabular}}
  \caption{\textbf{Qualitative comparison of reconstruction methods on \datasetname{}.} We show one evaluation
  sequence over time from the front exo camera. The first column shows our
  annotation of both hands and the clay, and the other columns show the right
  hand and clay of each method. We align the clay by the similarity ICP used for scoring and
  place the hands at our wrist, as in the hand metrics; point clouds (HORT,
  MCC-HO) are meshed for display. Dotted red circles mark shape errors.}
  \label{fig:qual-singleview}
\end{figure*}

\subsection{Benchmarking Reconstruction Methods}
\label{sec:benchmark}

We benchmark the hand, object, and hand--object methods on
\datasetname{}. We report the results in
\cref{tab:single-view-hands,tab:single-view-objects,tab:single-view-hand-objects}
and show them over one sequence in \cref{fig:qual-singleview}.
Consistent with \cref{sec:intro}, we observe that current methods achieve limited accuracy on
both the hands and the clay.

Among the hand methods, WiLoR, a per-frame method, and HaPTIC, a video method,
achieve the lowest MPJPE and PVE. However, even with oracle hand boxes, the errors of HaMeR and Hamba
on \datasetname{} are higher than the errors they report on FreiHAND~\cite{zimmermann2019freihand}.
Notably, reasoning over the whole video
brings no consistent gain over single frames. In addition, EasyHOI and GraG, the two hand--object methods
that output a hand, recover its articulation less
accurately than the dedicated hand methods.

Among the clay reconstructions, the methods that complete the object from a learned shape
prior are the closest to our annotation: Lift4D and SAM 3D Objects among the
object methods, and ForeHOI and HORT among the hand--object methods.
In contrast, MapAnything, which recovers only the surface seen in the image, is far less
accurate. Without a template for the clay, the remaining methods miss its
shape in characteristic ways, as shown in \cref{fig:qual-singleview}: GraG reconstructs
the wheel head as part of the clay, and iHOI and MCC-HO split the clay into
separate parts.
ForeHOI performs the best among the hand--object methods. However, even with oracle hand and clay
masks, its accuracy on \datasetname{} is lower than its
accuracy on HO3D~\cite{hampali2020honnotate}. Notably, HOLD and MagicHOI, the two methods that first build a rigid object model by structure
from motion, return no output at all
(\cref{sec:suppexp}). Overall, these results indicate that reconstructing
the hands and a deforming, template-free object during clay manipulation
poses a significant challenge for current methods.

\begin{table}[t]
  \centering
  \caption{\textbf{Benchmark of single-view hand reconstruction methods} on \datasetname{}.
  $^\dagger$Our hand annotation is fitted to WiLoR's detections.}
  \label{tab:single-view-hands}
  \small
  \setlength{\tabcolsep}{9pt}
  \renewcommand{\arraystretch}{1.15}
  \begin{tabular}{@{}lccc@{}}
    \toprule
    \textbf{Method} & \makecell{MPJPE$\downarrow$}
    & \makecell{PA-MPJPE$\downarrow$} & \makecell{PVE$\downarrow$} \\

    \midrule
    HaMeR~\cite{pavlakos2024hamer} & 27.58 & 7.93 & 26.98 \\
    Hamba~\cite{dong2024hamba} & 27.77 & 7.84 & 27.20 \\
    WiLoR$^{\dagger}$~\cite{potamias2025wilor} & \textbf{26.13} & \textbf{7.57} & \textbf{25.60} \\
    HaWoR~\cite{zhang2025hawor} & 30.72 & 8.98 & 29.95 \\
    HaPTIC~\cite{ye2026haptic} & 26.51 & 7.98 & 26.03 \\
    HandFlow~\cite{xu2026handflow} & 37.59 & 8.46 & 36.46 \\
    \bottomrule
  \end{tabular}
\end{table}

\newcommand{\maskprotocol}{gtmask}
\begin{table}[t]
  \centering
  \caption{\textbf{Single-view object reconstruction} on \datasetname{} given annotated masks.
  Lower CD-$L_1$ and higher F-scores are better.}
  \label{tab:single-view-objects}
  \small
  \setlength{\tabcolsep}{3pt}
  \renewcommand{\arraystretch}{1.15}
  \begin{tabular}{@{}lccc@{}}
    \toprule
    \textbf{Method} & \makecell{CD-$L_1$$\downarrow$}
    & \makecell{F@5$\uparrow$} & \makecell{F@10$\uparrow$} \\

    \midrule
    MapAnything~\cite{keetha2026mapanything} & 17.79 & 21.37 & 35.41 \\
    SAM 3D Objects~\cite{sam3dteam2025sam3d} & 6.63 & 62.19 & 78.58 \\
    Lift4D~\cite{litman2026lift4d} & 5.80 & 58.43 & 81.76 \\
    \bottomrule
  \end{tabular}

\end{table}

\begin{table}[tbp]
  \centering
  \caption{\textbf{Single-view hand--object reconstruction} on
  \datasetname{}. Lower is better except for F-scores. Methods that output no
  hand are crossed out in the hand columns. HOLD~\cite{fan2024hold} and
  MagicHOI~\cite{wang2025magichoi} return no output: both reconstruct the
  object by rigid structure from motion, which fails on the deforming,
  textureless, spinning clay. $^{\ddagger}$Two 8-frame windows per sequence.}
  \label{tab:single-view-hand-objects}
  \small
  \setlength{\tabcolsep}{3pt}
  \renewcommand{\arraystretch}{1.15}
  \begin{adjustbox}{max width=\columnwidth}
  \begin{tabular}{@{}l*{6}{c}@{}}
    \toprule
    \multirow{2}{*}{\textbf{Method}}
    & \multicolumn{3}{c}{\textbf{Hand}}
    & \multicolumn{3}{c}{\textbf{Object}} \\
    \cmidrule(lr){2-4}\cmidrule(lr){5-7}
    & \makecell{MPJPE$\downarrow$} & \makecell{PA-MPJPE$\downarrow$}
    & \makecell{PVE$\downarrow$}
    & \makecell{CD-$L_1$$\downarrow$} & \makecell{F@5$\uparrow$}
    & \makecell{F@10$\uparrow$} \\

    \midrule
    EasyHOI~\cite{liu2025easyhoi}
    & 36.82 & 13.54 & 35.80 & 9.15 & 38.63 & 64.65 \\
    GraG~\cite{aytekin2026graspgaussiansfastmonocular}$^{\ddagger}$
    & 38.85 & 12.27 & 38.16 & 7.38 & 45.94 & 75.81 \\
    \midrule
    iHOI~\cite{ye2022ihoi}
    & \multicolumn{3}{@{}l@{}}{\tikz[remember picture,overlay]\coordinate (noHandTL) at (2pt,2.3ex);}
    & 12.95 & 26.77 & 48.41 \\
    MCC-HO~\cite{wu2024mccho}
    & & & & 11.43 & 32.71 & 54.72 \\
    HORT~\cite{chen2025hort}
    & & & & 5.98 & 53.33 & 84.04 \\
    ForeHOI~\cite{chen2026forehoi}
    & \multicolumn{3}{@{}r@{}}{\tikz[remember picture,overlay]{\coordinate (noHandBR) at (-2pt,-0.45ex);
      \draw[black!55, line width=0.6pt] (noHandTL) -- (noHandBR);}}
    & 5.47 & 61.50 & 85.69 \\
    \bottomrule
  \end{tabular}
  \end{adjustbox}
\end{table}

\newlength{\qualcell}

\newlength{\qualcellmv}

\begin{table}[t]
  \centering
  \caption{\textbf{Ablation of hand refinement module on ARCTIC.}}
  \label{tab:arctic-stages}
  \small
  \setlength{\tabcolsep}{3pt}
  \renewcommand{\arraystretch}{1.15}
  \begin{adjustbox}{max width=\linewidth}
  \begin{tabular}{@{}l *{3}{c}@{}}
    \toprule
    \multirow{2}{*}{{Ablation}}
    & \multicolumn{3}{c}{\textbf{Hand}} \\
    \cmidrule(lr){2-4}
    & \makecell{MPJPE$\downarrow$} & \makecell{RR-MPJPE$\downarrow$}
    & \makecell{Accel$\downarrow$} \\
    \midrule
    (a)~Body fitting
    & 14.66 & 17.52 & 1524.16 \\
    \textbf{(b)~+ hand refinement}
    & 9.61 & 17.37 & 1338.45 \\
    \bottomrule
  \end{tabular}
  \end{adjustbox}
\end{table}

\subsection{Validation on ARCTIC}
\label{sec:annotation-accuracy}

We validate our whole-body annotation on ARCTIC. Specifically, we compare our full
whole-body annotation with the multiview body fit of MAMMA~\cite{velasquez2026mamma} it
starts from, shown in the first and last rows of \cref{tab:arctic-stages}. Our full annotation
reconstructs the hands substantially more accurately, at comparable
body accuracy (\cref{sec:suppexp}). In addition, we manually verify every evaluation
sequence of \datasetname{} (\cref{sec:suppimplementation}).

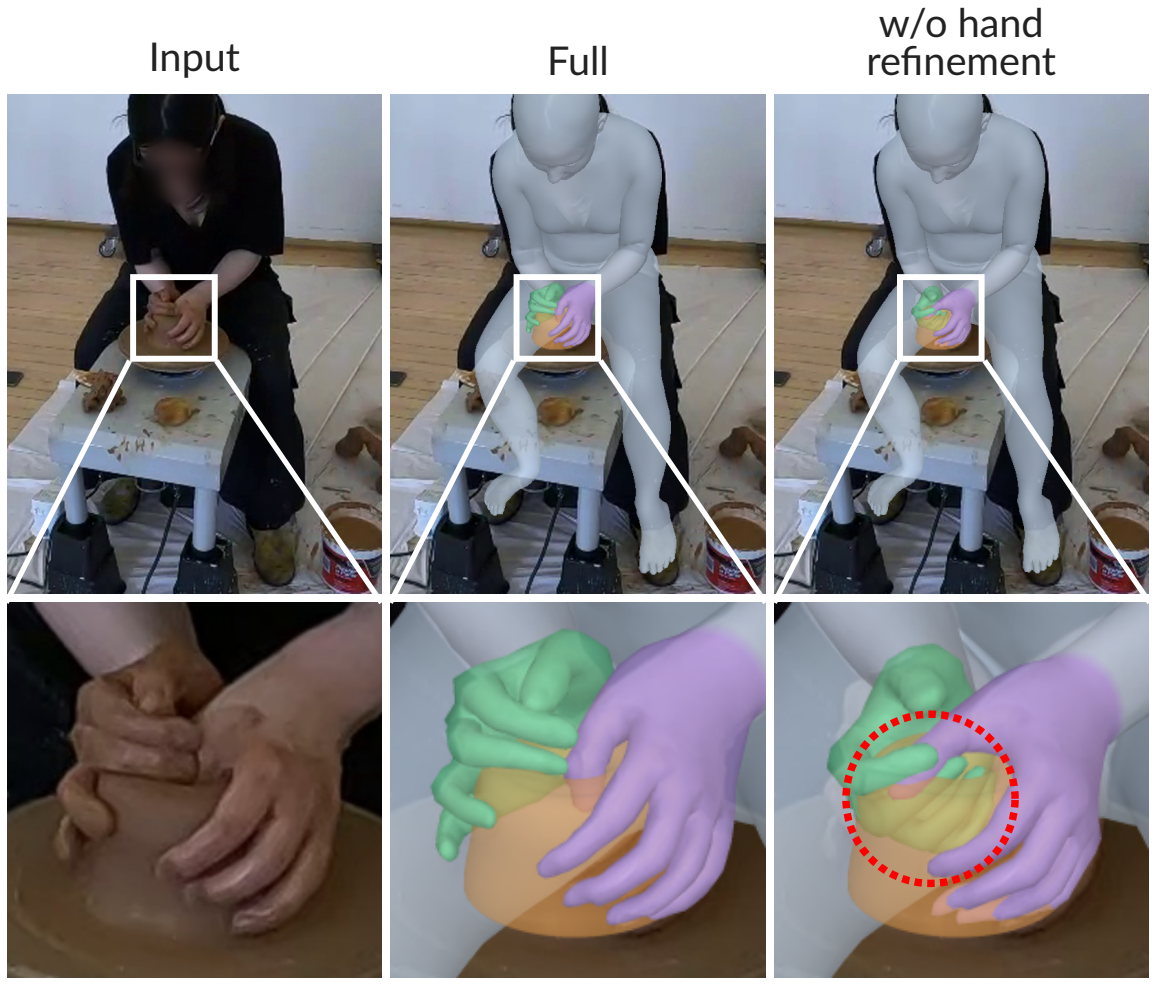
\begin{figure}[t]
  \centering
  \begin{tikzpicture}
    \node[inner sep=0, anchor=south west] (im) at (0,0)
      {\includegraphics[width=0.92\columnwidth]{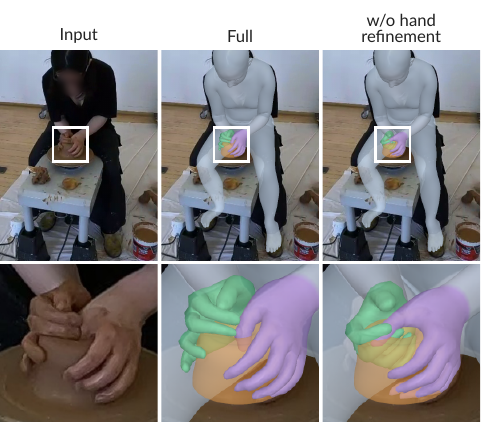}};
    \begin{scope}[x={(im.south east)}, y={(im.north west)}]
    \begin{scope}[white, line width=1pt]
    \draw (0.1062,0.6172) -- (0.0000,0.3781);
    \draw (0.1810,0.6172) -- (0.3231,0.3781);
    \draw (0.4369,0.6172) -- (0.3308,0.3781);
    \draw (0.5118,0.6172) -- (0.6538,0.3781);
    \draw (0.7677,0.6172) -- (0.6615,0.3781);
    \draw (0.8426,0.6172) -- (0.9846,0.3781);
    \end{scope}
    \draw[red, line width=1.4pt, densely dotted] (0.7959,0.1843) ellipse [x radius=0.0728, y radius=0.0836];
    \end{scope}
  \end{tikzpicture}
  \caption{\textbf{Qualitative result of hand refinement module on \datasetname{}.} The bottom row shows zoomed-in views of the hands.}
  \label{fig:abl-body}
\end{figure}

\begin{table}[t]
  \centering
  \caption{\textbf{Ablation on clay reconstruction module on
  \datasetname{}.}}
  \label{tab:clay-ablation}
  \small
  \setlength{\tabcolsep}{3pt}
  \renewcommand{\arraystretch}{1.15}
  \begin{adjustbox}{max width=\linewidth}
  \begin{tabular}{@{}l *{5}{c}@{}}
    \toprule
    \multirow{2}{*}{{Ablation}}
    & \multirow{2}{*}{CD-$L_1$$\downarrow$} & \multirow{2}{*}{F@5$\uparrow$}
    & \multirow{2}{*}{F@10$\uparrow$}
    & \multicolumn{2}{c}{Distance$\downarrow$} \\
    \cmidrule(lr){5-6}
    & & & & Seen & Hidden \\
    \midrule
    \textbf{(a)~Full}
    & 2.50 & 84.5 & 94.0 & 1.94 & 3.25 \\
    (b)~w/o surface of revolution
    & 4.80 & 69.2 & 87.7 & 2.71 & 5.54 \\
    (c)~w/o space-time fitting
    & 3.48 & 77.5 & 90.9 & 3.15 & 4.44 \\
    \bottomrule
  \end{tabular}
  \end{adjustbox}
\end{table}

\begin{figure}[t]
  \centering
  \begin{tikzpicture}
    \node[inner sep=0, anchor=south west] (im) at (0,0)
      {\includegraphics[width=\columnwidth]{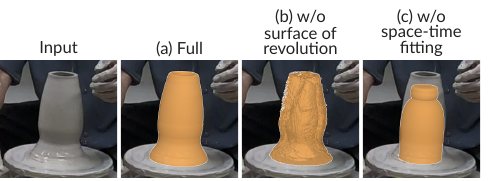}};
    \begin{scope}[x={(im.south east)}, y={(im.north west)}]
    \draw[red, line width=1.4pt, densely dotted] (0.8704,0.5272) ellipse [x radius=0.0469, y radius=0.1081];
    \end{scope}
  \end{tikzpicture}
  \caption{\textbf{Qualitative results of the clay reconstruction ablation on \datasetname{}.} Dotted red circles mark reconstruction errors.}
  \label{fig:abl-clay}
\end{figure}

\subsection{Ablation Studies}
\label{sec:ablations}

We ablate the key modules of our annotation pipeline: hand refinement on ARCTIC, where marker-based ground truth is available, and spatio-temporal clay reconstruction on \datasetname{}.

\vspace{0.6em}
\noindent\textbf{Ablation on Hand Refinement.} We ablate the hand refinement of our whole-body motion reconstruction (\cref{sec:human}) by comparing the multi-view body fit alone with the full reconstruction. \Cref{tab:arctic-stages} reports the results on ARCTIC. Adding hand refinement~(b) reduces the hand MPJPE of the body fit~(a) by about a third (14.66 to 9.61) and lowers the acceleration error. This indicates that the refinement mainly corrects where the hands are placed in the world frame, which matters for their contact with the clay. See \cref{fig:abl-body} for a visual comparison on \datasetname{}: without hand refinement, the fingers are misplaced and intersect the clay.

\vspace{0.6em}
\noindent\textbf{Ablation on Clay Reconstruction.} We ablate the two modules of our spatio-temporal clay reconstruction (\cref{sec:clay}) by removing one at a time. \Cref{tab:clay-ablation} reports the results, where each variant is compared with our annotation in the shared world frame without alignment, and the distance to the annotated surface is reported separately for regions seen by and hidden from the cameras. Removing the surface of revolution~(b) nearly doubles CD-$L_1$ (2.50 to 4.80), with most of the degradation on hidden clay. This is mainly because the voted voxels alone leave holes and lumps in unseen regions. Removing space-time fitting~(c), \ie, fitting the surface to each time step independently, increases the error on both seen and hidden clay, since each time step can no longer draw on evidence from the others. See \cref{fig:abl-clay} for a visual comparison of the ablation.

\section{Conclusion and Limitations}
\label{sec:conclusion}

We present \datasetname{}, a multi-view ego--exo dataset of wheel-thrown pottery that jointly captures the potter's whole body, both hands, and deforming clay throughout complete pottery-making sessions. To obtain these annotations, we develop a markerless pipeline that first reconstructs the body and hands and then leverages the reconstructed hands to recover the clay, through multi-view volumetric fusion and parametric surfaces of revolution fitted across time. Benchmarking existing monocular hand, whole-body, object, and hand--object reconstruction methods on \datasetname{} reveals their limitations under severe occlusion and continuous deformation, particularly in reconstructing hand motion and the evolving clay geometry. We hope \datasetname{} will facilitate future research on 4D reconstruction of human interactions with deformable objects, with potential applications in immersive craft teaching and digital preservation.

\vspace{0.6em}
\noindent\textbf{Limitations.} Our clay representation assumes approximate rotational symmetry and thus cannot capture asymmetric details such as finger marks. Unlike the body and hands, the clay has no independent ground truth and is evaluated only through ablations. \datasetname{} currently covers wheel-thrown pottery; extending it to other deformable materials and crafts is left for future work.

\clearpage
\section*{LLM Usage Statement}

We used large language model (LLM) assistants in this work. Coding agents
(Anthropic Claude through Claude Code, and OpenAI Codex) wrote and debugged
parts of the processing pipeline, the evaluation scripts, and the scripts that
render the figures from pipeline outputs. The same assistants drafted and
edited parts of the text and checked its statements against the code and data.
The authors directed this work, reviewed the code, outputs, and text, and take
full responsibility for the content.

\FloatBarrier
{
    \small
    \bibliographystyle{ieeenat_fullname}
    \bibliography{main}
}

\clearpage
\makeatletter
\setlength{\@fptop}{0pt}\setlength{\@fpsep}{12pt plus 2pt}\setlength{\@fpbot}{0pt plus 1fil}
\setlength{\@dblfptop}{0pt}\setlength{\@dblfpsep}{12pt plus 2pt}\setlength{\@dblfpbot}{0pt plus 1fil}
\makeatother
\setcounter{page}{1}
\maketitlesupplementary
\appendix

This supplement extends \cref{sec:dataset,sec:experiments}.
\Cref{sec:suppcapture} details the cameras, calibration, and synchronization
of \cref{sec:setup} and lists the capture sessions.
\Cref{sec:suppimplementation} gives the settings of the annotation pipeline
of \cref{sec:human,sec:fusion,sec:clay}, the evaluation of our whole-body
annotation on ARCTIC (\cref{sec:annotation-accuracy}), and the protocols of
the benchmarks (\cref{sec:benchmark}). \Cref{sec:suppexp} shows our
annotation on more sequences and sessions, adds multiview and whole-body
baselines, breaks the benchmark down by artist and sequence, compares
hand--object statistics with ARCTIC, and analyzes two hand--object methods
that fail on clay. \Cref{sec:supp-release} lists the files to be released.

\section{Capture Setup Details}
\label{sec:suppcapture}

\definecolor{caplow}{HTML}{3B6FB6}\definecolor{caphigh}{HTML}{D07A1E}\definecolor{capego}{HTML}{127887}
\newlength{\capcellw}
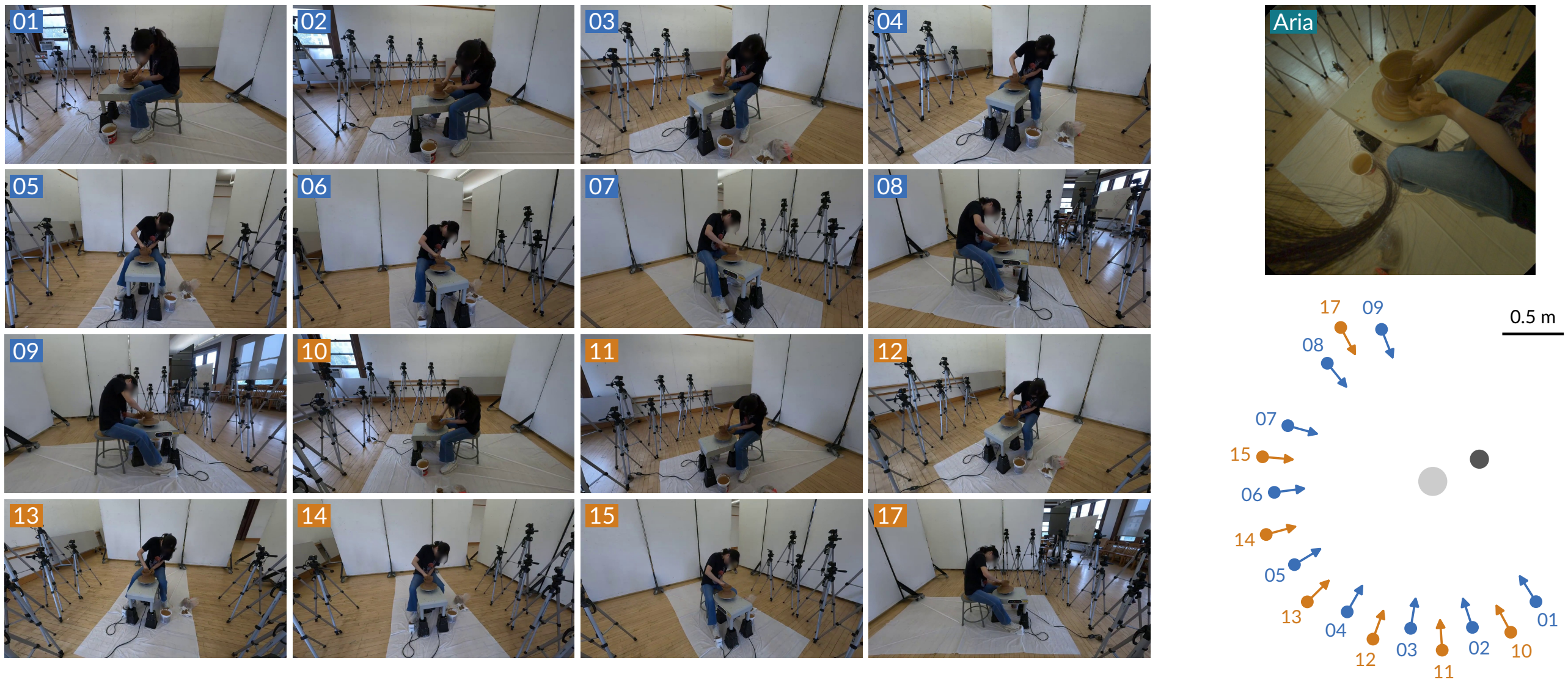
\begin{figure*}[t]
  \centering
  {\figfont\scriptsize
  \setlength{\capcellw}{\dimexpr(0.71\textwidth-6pt)/4\relax}%
  \newcommand{\capcell}[2]{\begin{tikzpicture}
      \node[inner sep=0, anchor=south west] (im) {\includegraphics[width=\capcellw]{sec/X_suppl_imgs/capture/cam#1.jpg}};
      \node[anchor=north west, inner sep=1pt, text=white, fill=#2] at ([xshift=1.5pt,yshift=-1.5pt]im.north west) {#1};
    \end{tikzpicture}}%
  \begin{minipage}[t]{0.71\textwidth}\vspace{0pt}%
    \setlength{\tabcolsep}{0pt}\renewcommand{\arraystretch}{0}%
    \begin{tabular}{@{}c@{\hspace{2pt}}c@{\hspace{2pt}}c@{\hspace{2pt}}c@{}}
      \capcell{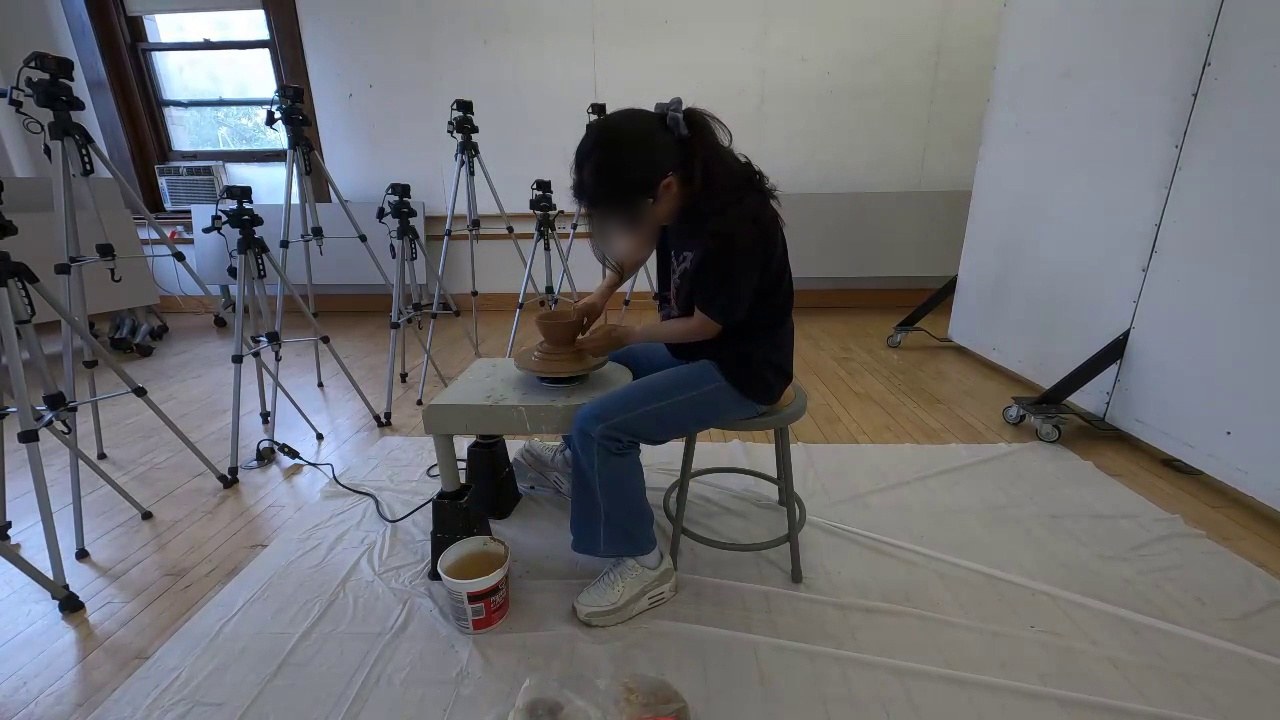}{caplow} & \capcell{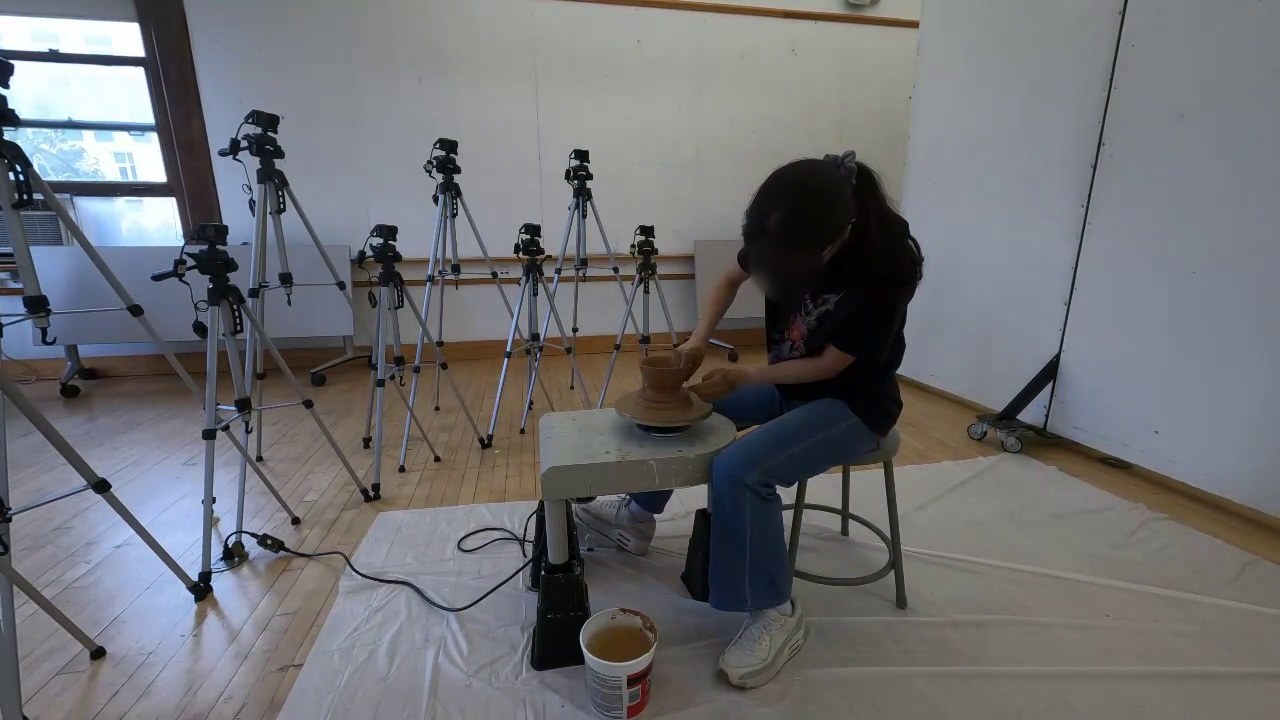}{caplow} & \capcell{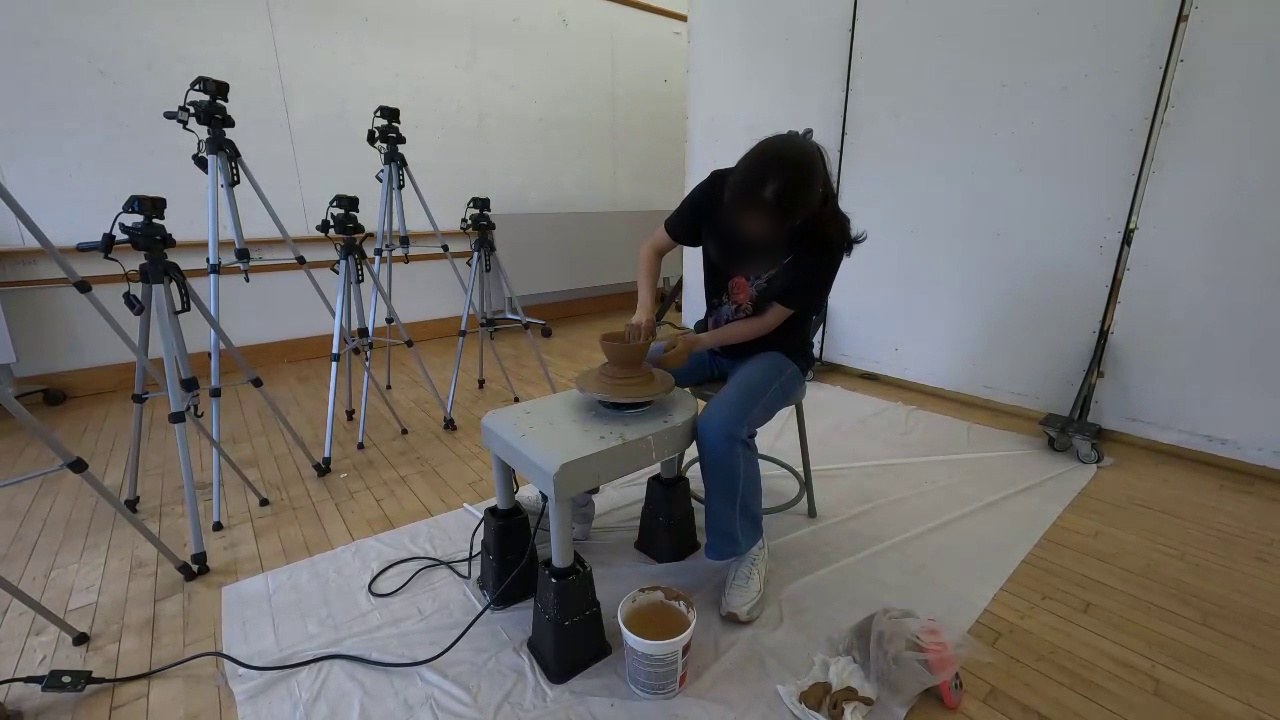}{caplow} & \capcell{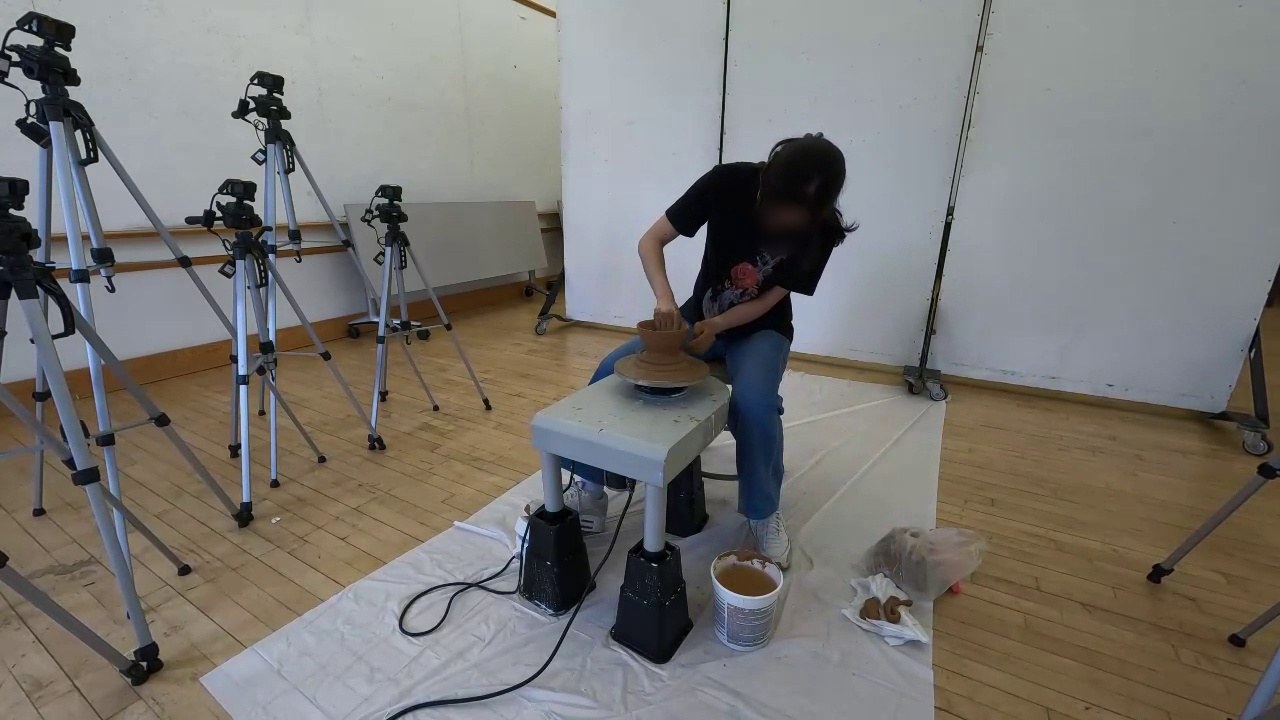}{caplow} \\[2pt]
      \capcell{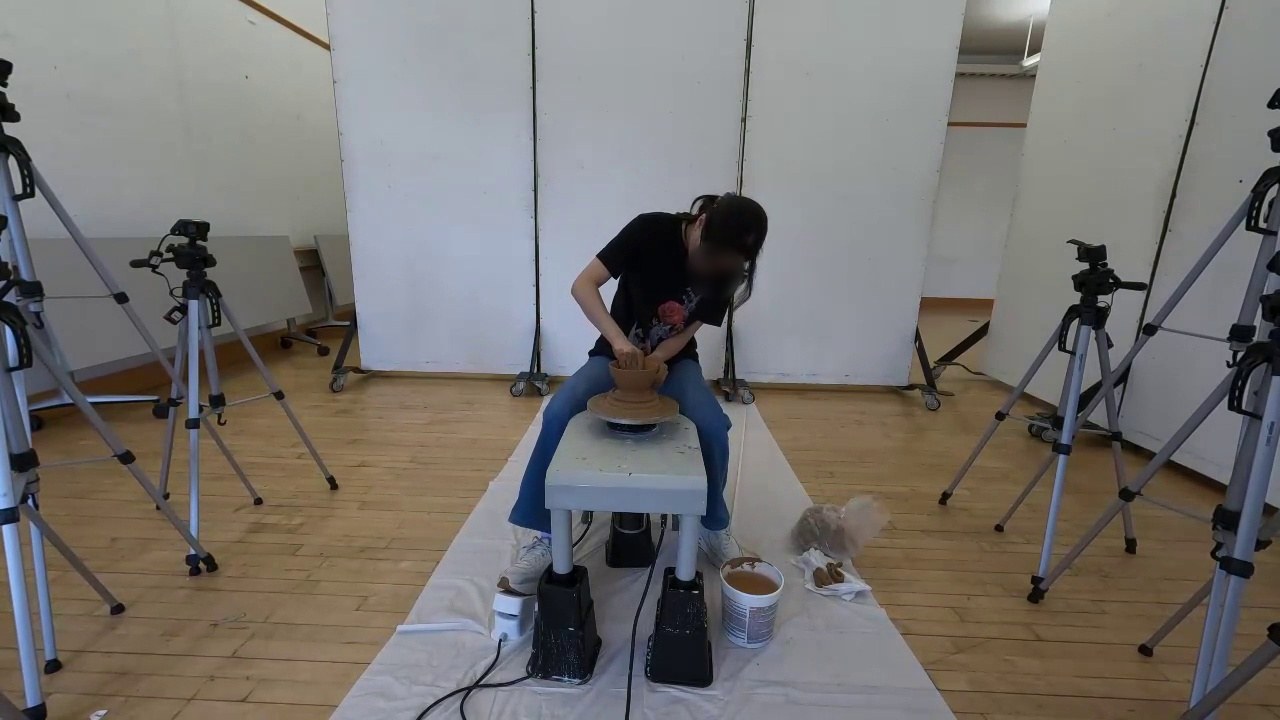}{caplow} & \capcell{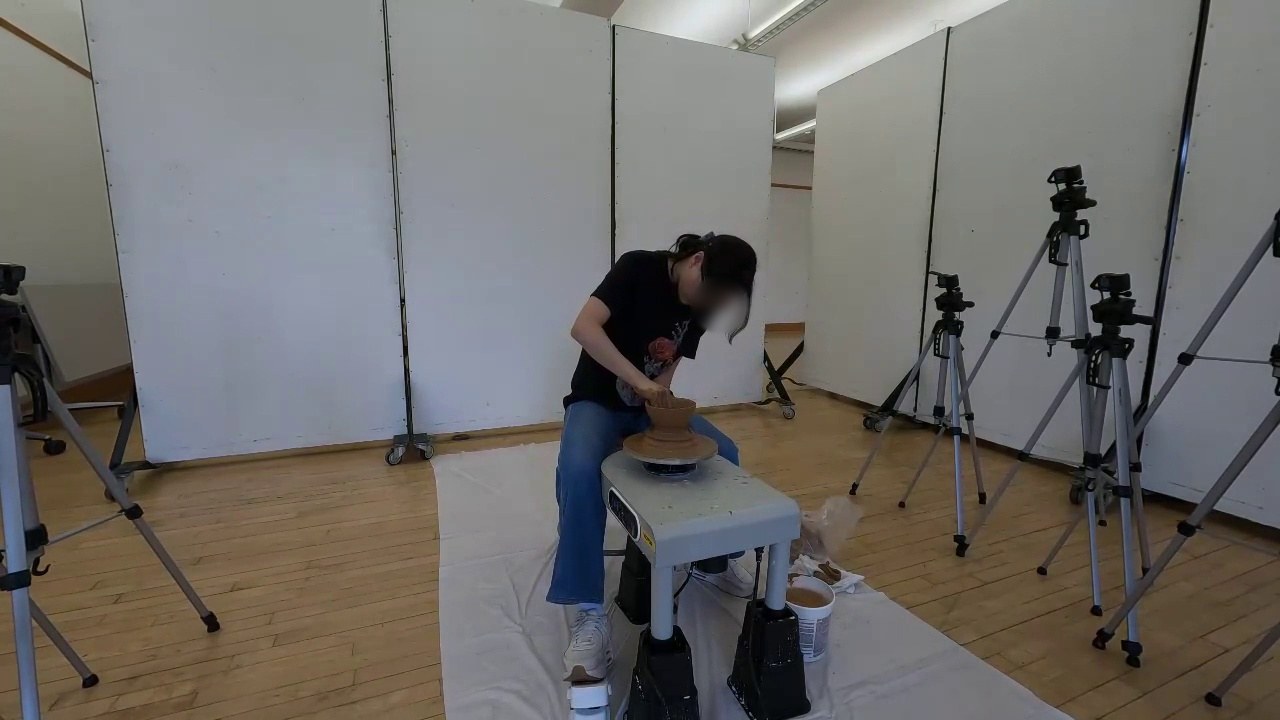}{caplow} & \capcell{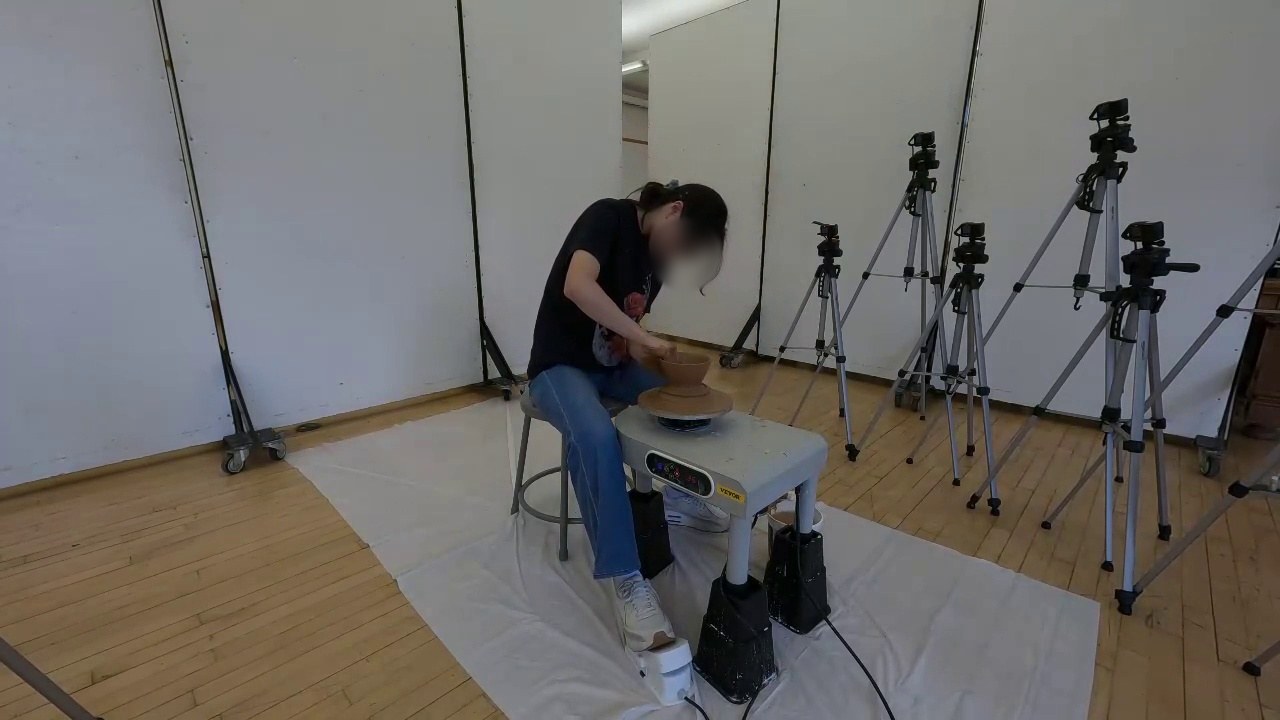}{caplow} & \capcell{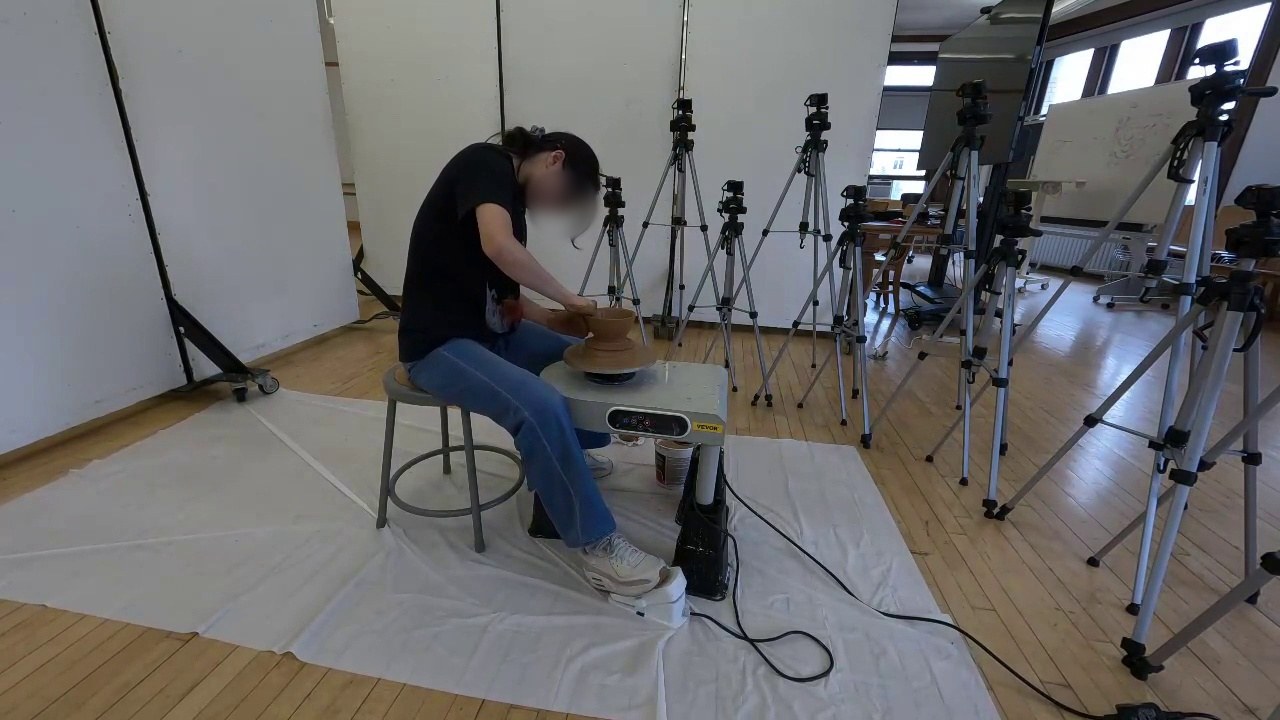}{caplow} \\[2pt]
      \capcell{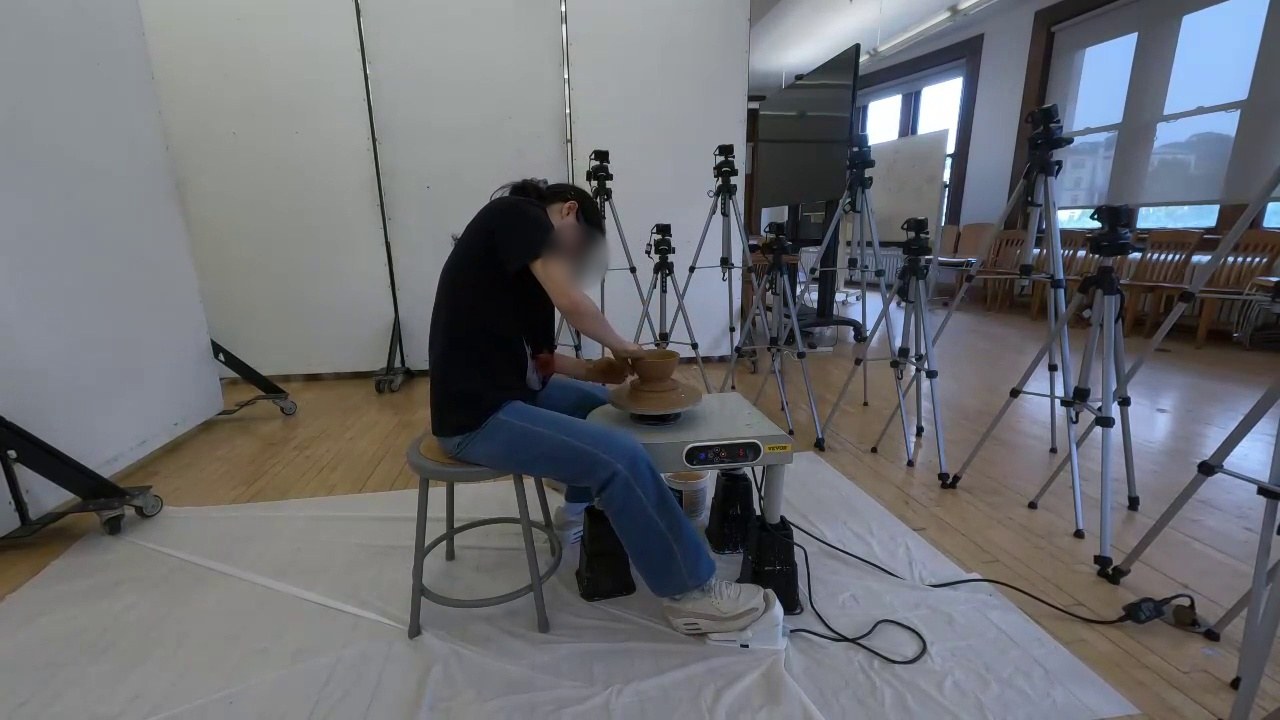}{caplow} & \capcell{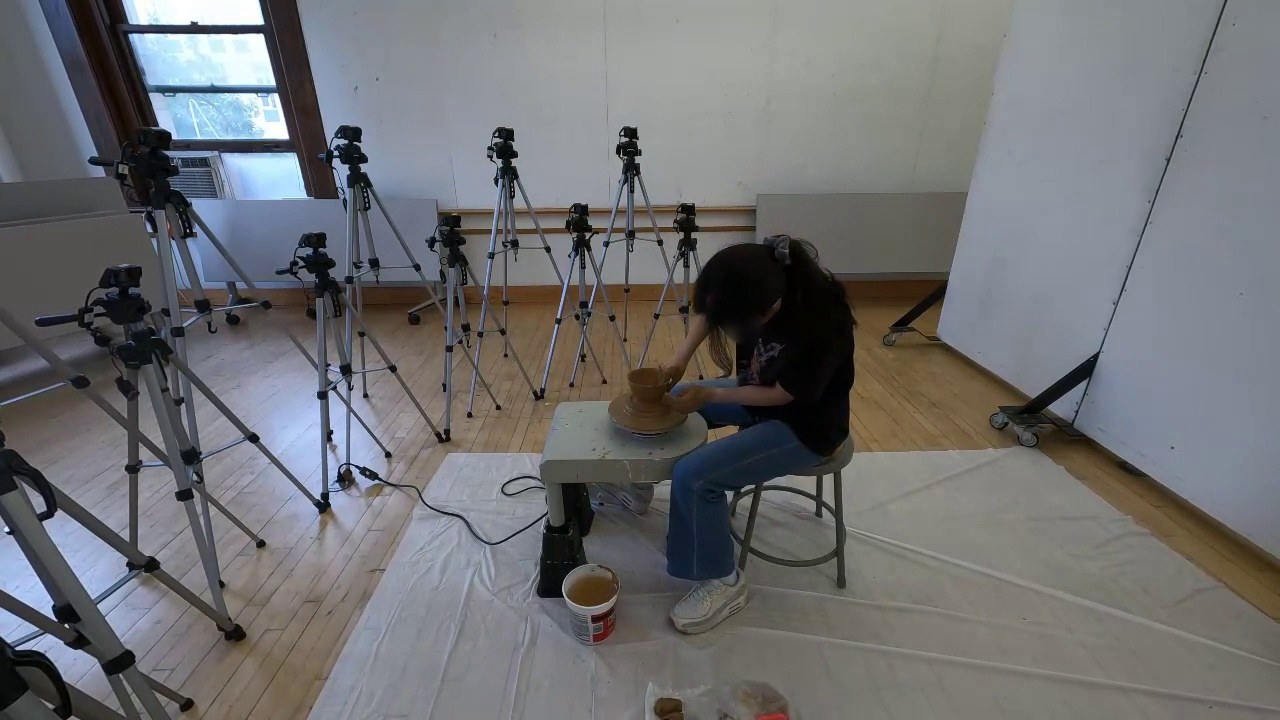}{caphigh} & \capcell{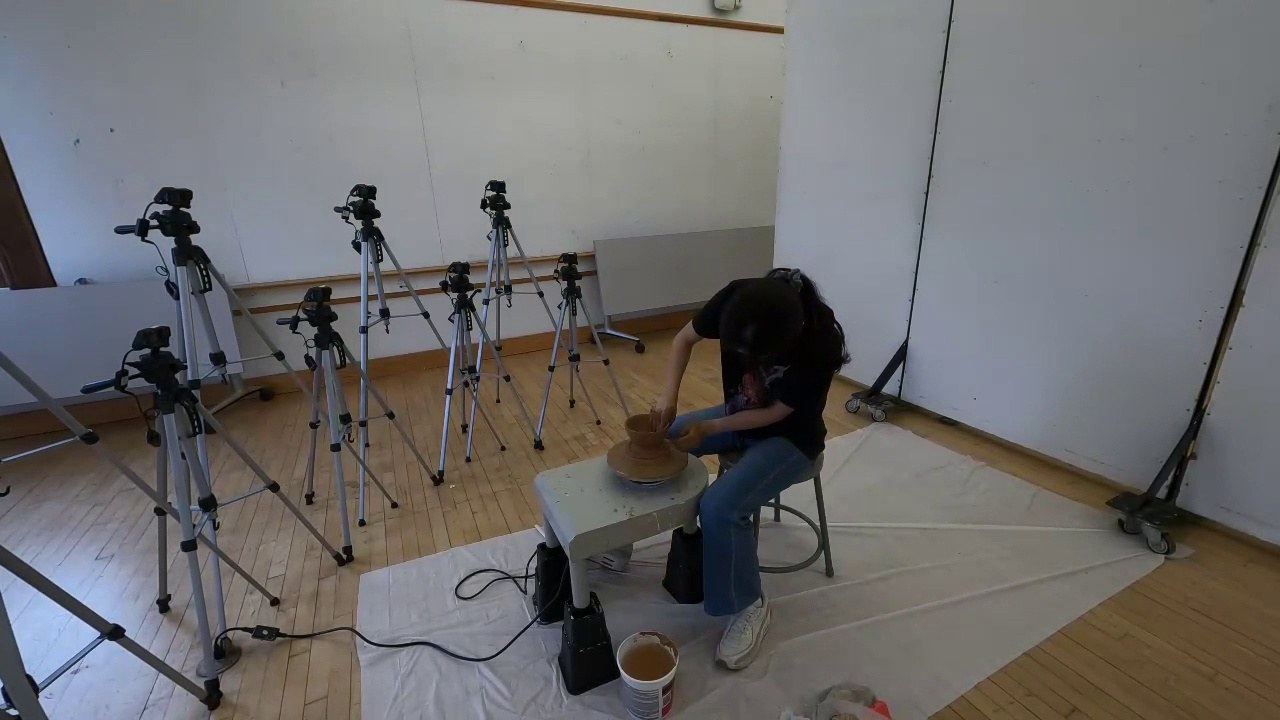}{caphigh} & \capcell{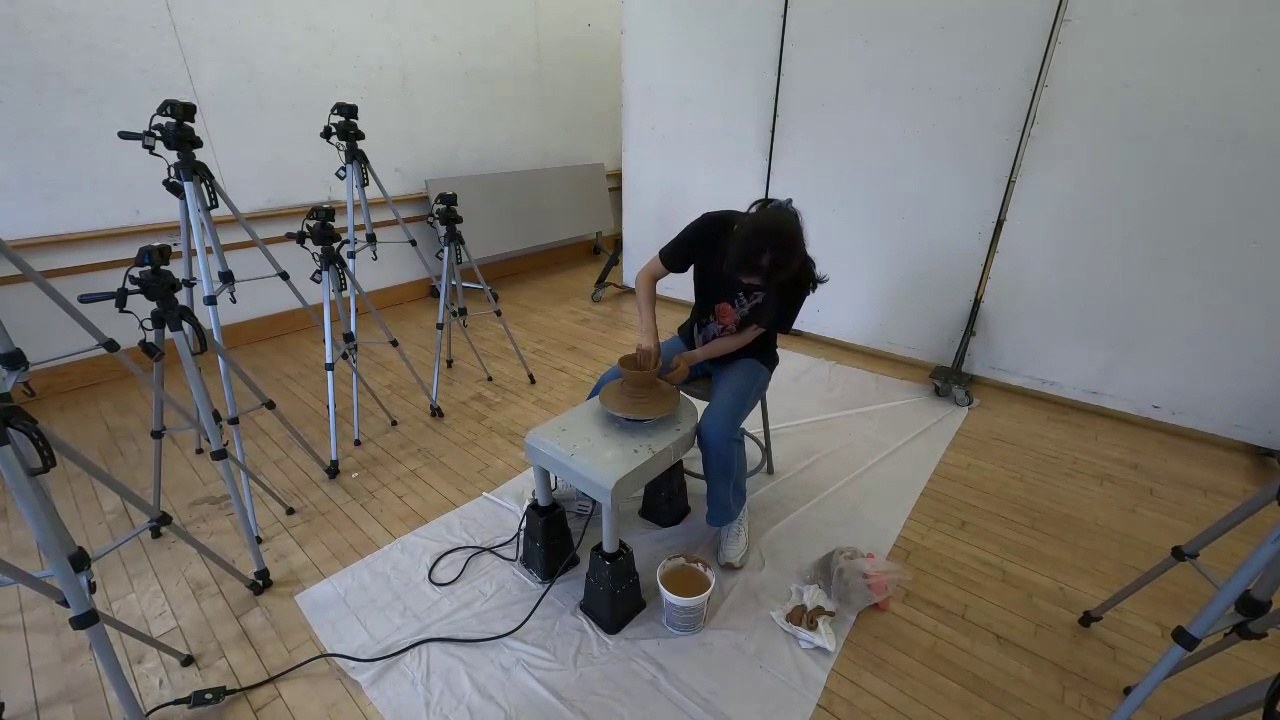}{caphigh} \\[2pt]
      \capcell{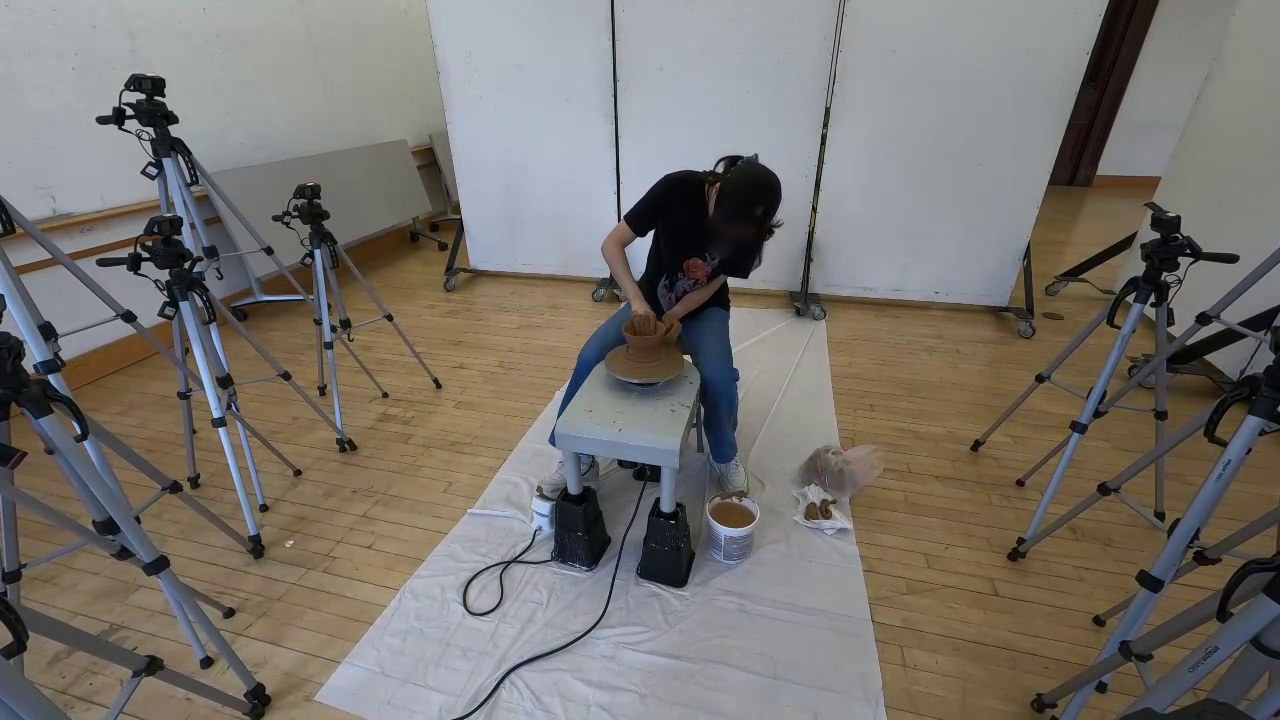}{caphigh} & \capcell{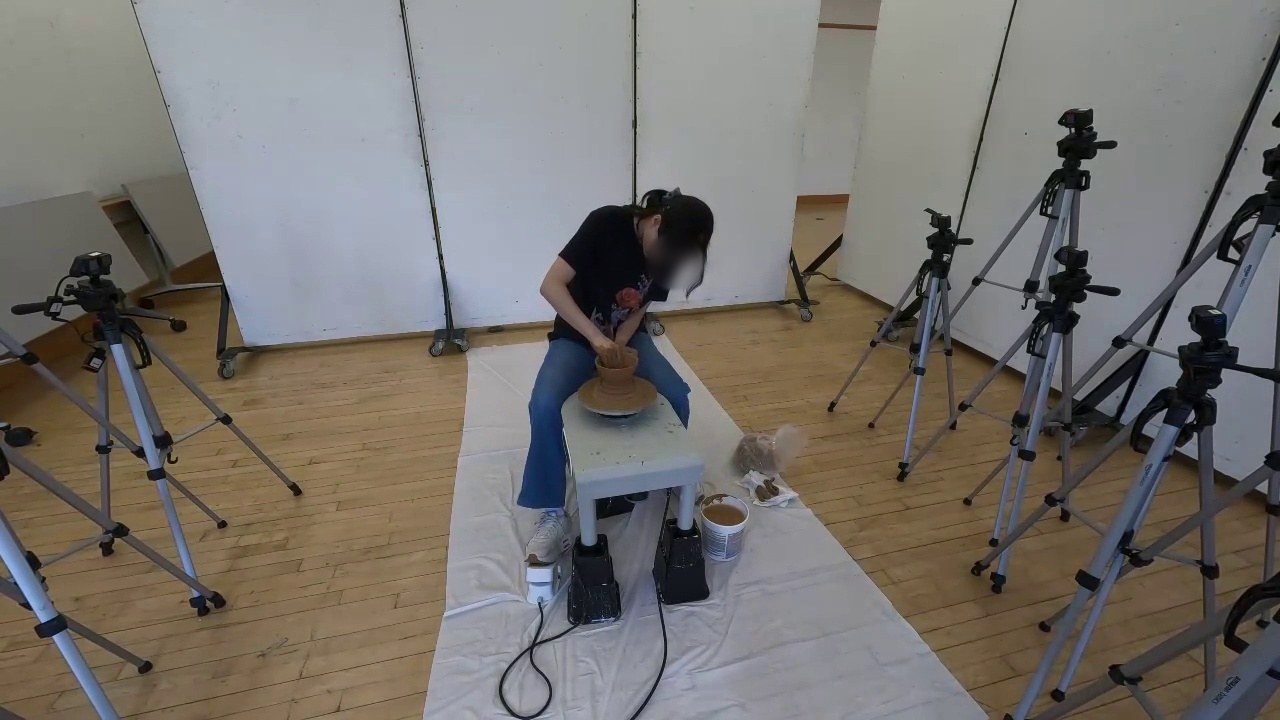}{caphigh} & \capcell{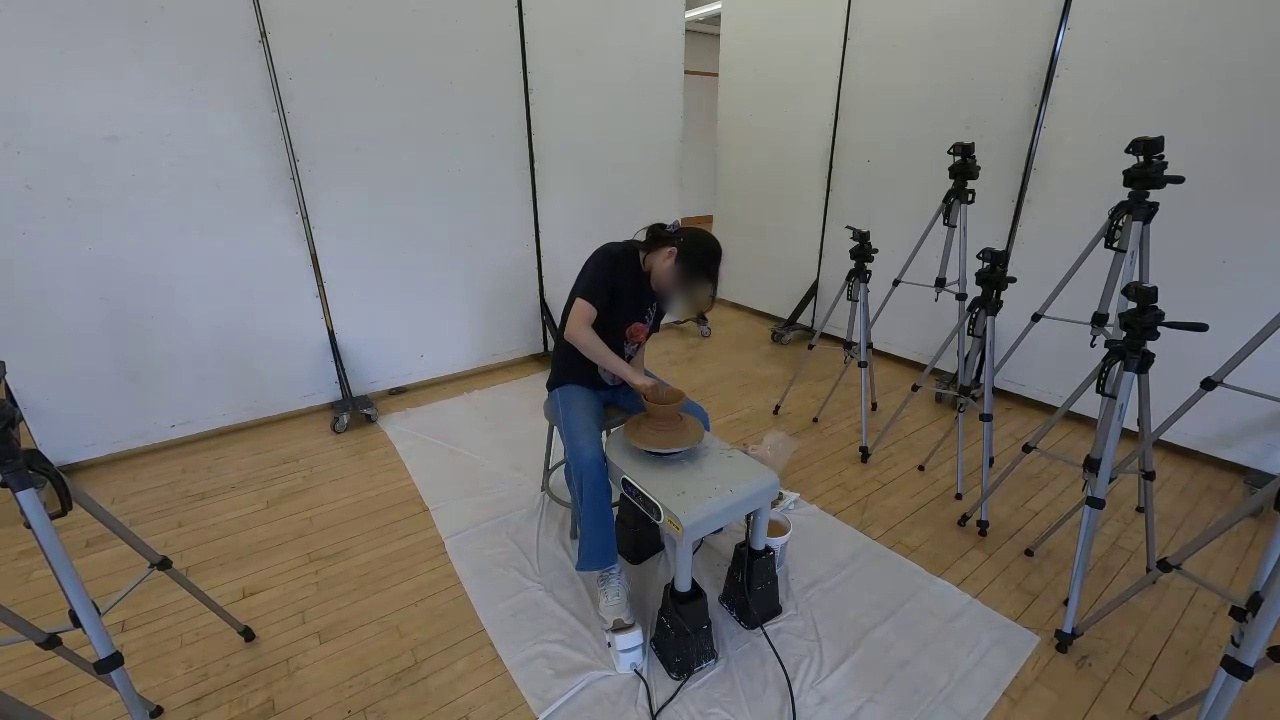}{caphigh} & \capcell{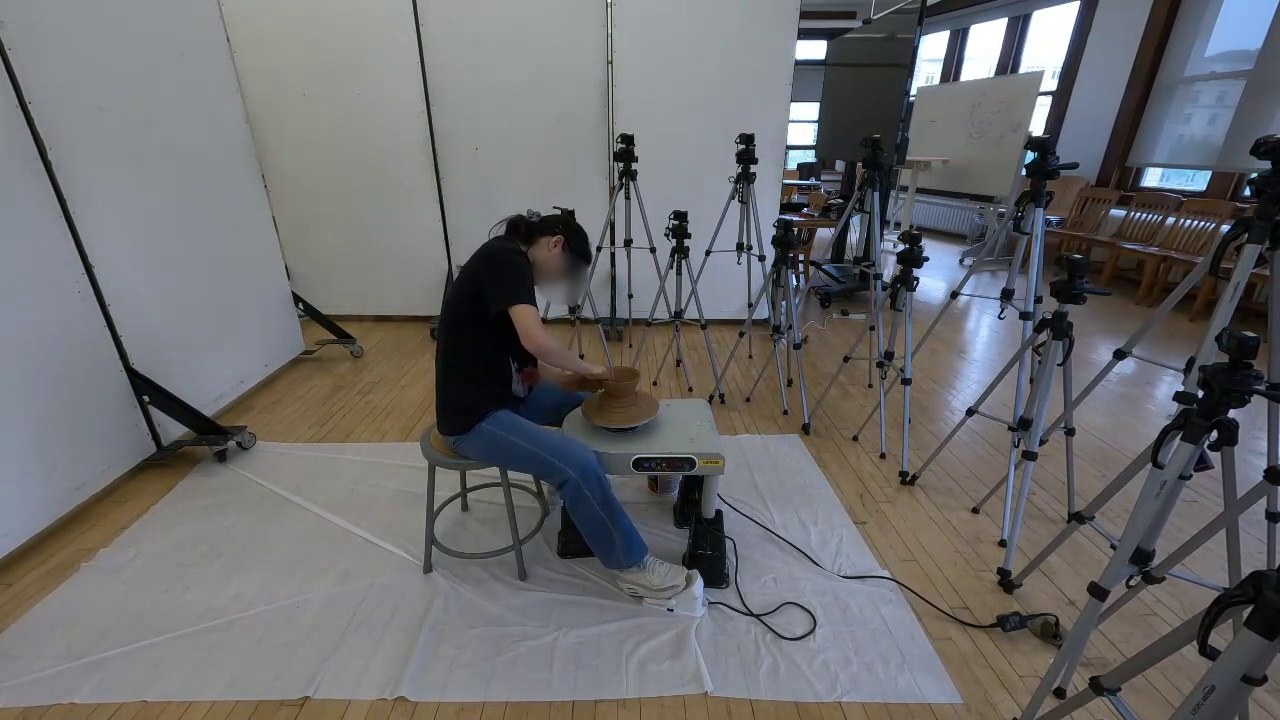}{caphigh}
    \end{tabular}
  \end{minipage}\hfill
  \begin{minipage}[t]{0.27\textwidth}\vspace{0pt}\centering
    \begin{tikzpicture}
      \node[inner sep=0, anchor=south west] (im) {\includegraphics[width=0.62\linewidth]{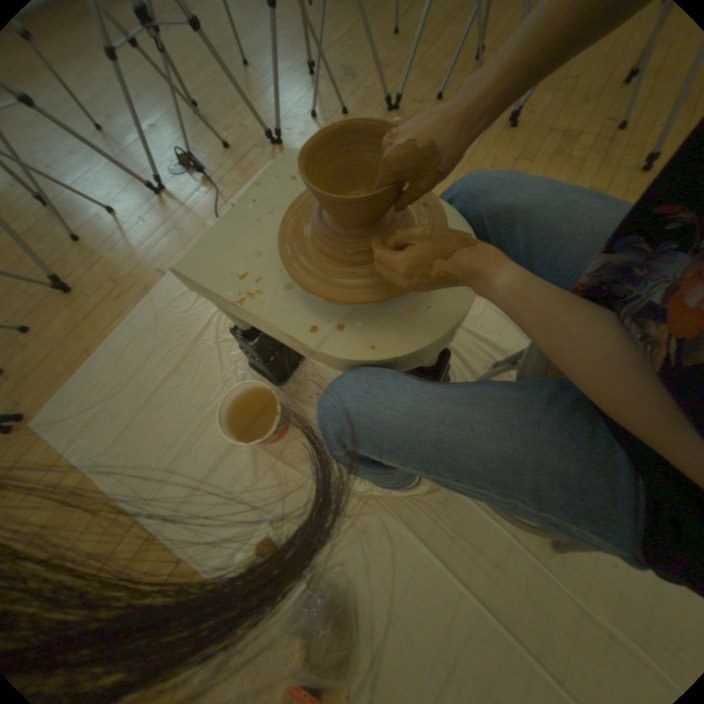}};
      \node[anchor=north west, inner sep=1pt, text=white, fill=capego] at ([xshift=1.5pt,yshift=-1.5pt]im.north west) {Aria};
    \end{tikzpicture}\\[3pt]
    \includegraphics[width=\linewidth]{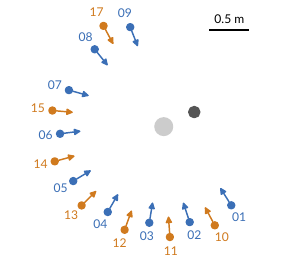}
  \end{minipage}}
  \caption{\textbf{All views at one time step.} Left: the 16 usable static
  cameras of a session, at about \textcolor{caplow}{0.4\,m} and
  \textcolor{caphigh}{0.8\,m} above the wheel head. Right: the Aria view and a
  top view of the camera centres and viewing directions around the wheel
  (grey disc) and the artist (dark dot).}
  \label{fig:supp-views}
\end{figure*}

\paragraph{Cameras.} The static cameras are GoPro HERO10 Black, recording
$3840\times2160$ HEVC video at 60\,fps with the LTC timecode on their audio
track. Of the 17 cameras, 15 to 17
are usable per session (\cref{fig:supp-views,tab:supp-sessions}): cam16 failed in six of the
eight sessions and is excluded from synchronization and all processing there,
and cam13 is missing in one session. The Aria glasses record RGB at 20\,fps,
and Project Aria MPS~\cite{engel2023projectaria} provides their SLAM
trajectory.

\paragraph{Calibration.} SfM uses about 300 images per capture: five early
frames of each static camera, 108 frames of a moving camera, and 107 Aria RGB
frames taken before the QR codes of the Aria recording.

\begin{figure}[t]
  \centering
  \includegraphics[width=\linewidth]{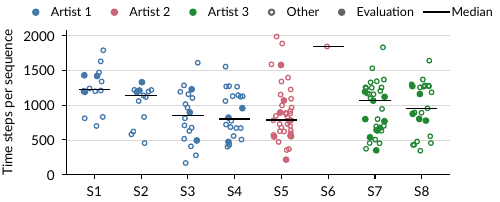}
  \caption{\textbf{Sequence lengths per session.} Each dot is one sequence;
  filled dots are the 34 evaluation sequences and black bars the median of each
  session. Time steps at 20\,Hz.}
  \label{fig:supp-lengths}
\end{figure}

\paragraph{Synchronization.} QR codes align the Aria to the exo timecode
within 24\,ms (median at most 8\,ms) in seven of the eight sessions; the
eighth has no codes. The Aria recording covers 140 of the 165 sequences: the
session without codes has no ego view, and two recordings end before their
session does. \Cref{fig:supp-sessions} shows one view of every session, and
\cref{fig:supp-lengths} the length of every sequence.

\begin{table}[t]
  \centering
  \caption{\textbf{Capture sessions.} Time steps at 20\,Hz; exo views are the
  usable static cameras; Aria and Eval count the sequences with an ego view and
  the evaluation sequences.}
  \label{tab:supp-sessions}
  \small
  \setlength{\tabcolsep}{3.5pt}
  \begin{tabular}{@{}l c r r c r r@{}}
    \toprule
    Session & Artist & Seq. & Time steps & Exo views & Aria & Eval \\
    \midrule
    S1 & 1 & 14 & 17,474 & 16 & 14 & 4 \\
    S2 & 1 & 13 & 13,168 & 17 & 13 & 3 \\
    S3 & 1 & 18 & 15,146 & 15 & 18 & 3 \\
    S4 & 1 & 22 & 19,041 & 16 & 12 & 3 \\
    S5 & 2 & 39 & 34,490 & 16 & 39 & 7 \\
    S6 & 2 & 1 & 1,845 & 17 & 0 & 0 \\
    S7 & 3 & 33 & 31,542 & 16 & 33 & 9 \\
    S8 & 3 & 25 & 24,254 & 16 & 11 & 5 \\
    \midrule
    Total & 3 & 165 & 156,960 & 15--17 & 140 & 34 \\
    \bottomrule
  \end{tabular}
\end{table}

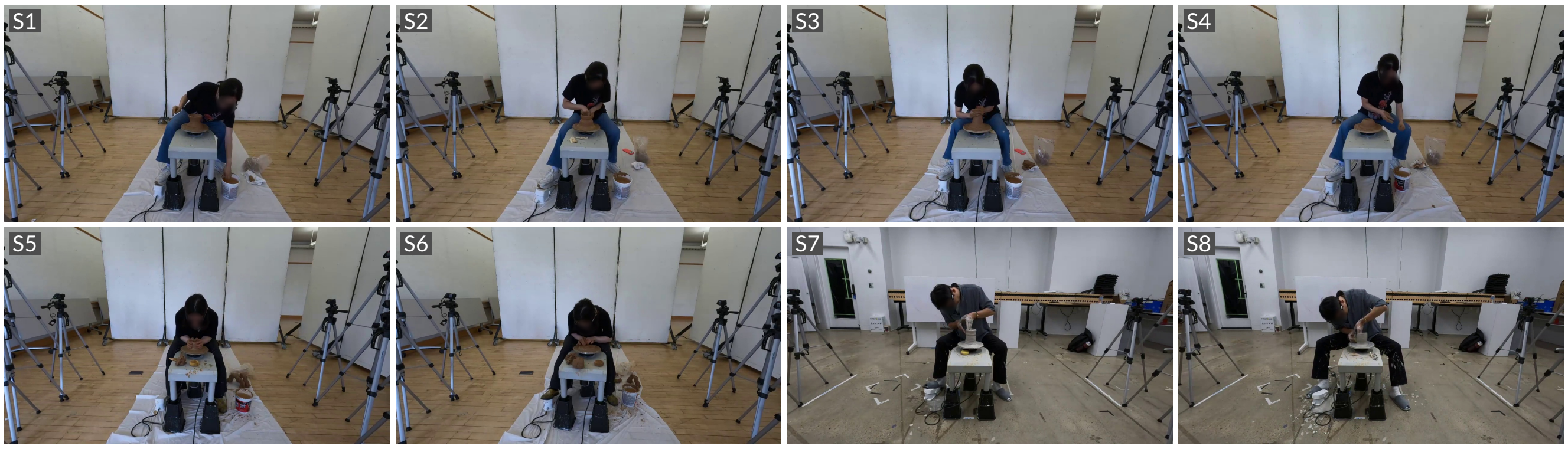
\begin{figure*}[t]
  \centering
  {\figfont\scriptsize
  \newcommand{\sesscell}[1]{\begin{tikzpicture}
      \node[inner sep=0, anchor=south west] (im) {\includegraphics[width=\dimexpr(\textwidth-6pt)/4\relax]{sec/X_suppl_imgs/sessions/#1.jpg}};
      \node[anchor=north west, inner sep=1pt, text=white, fill=black!70] at ([xshift=1.5pt,yshift=-1.5pt]im.north west) {#1};
    \end{tikzpicture}}%
  \setlength{\tabcolsep}{0pt}\renewcommand{\arraystretch}{0}%
  \begin{tabular}{@{}c@{\hspace{2pt}}c@{\hspace{2pt}}c@{\hspace{2pt}}c@{}}
    \sesscell{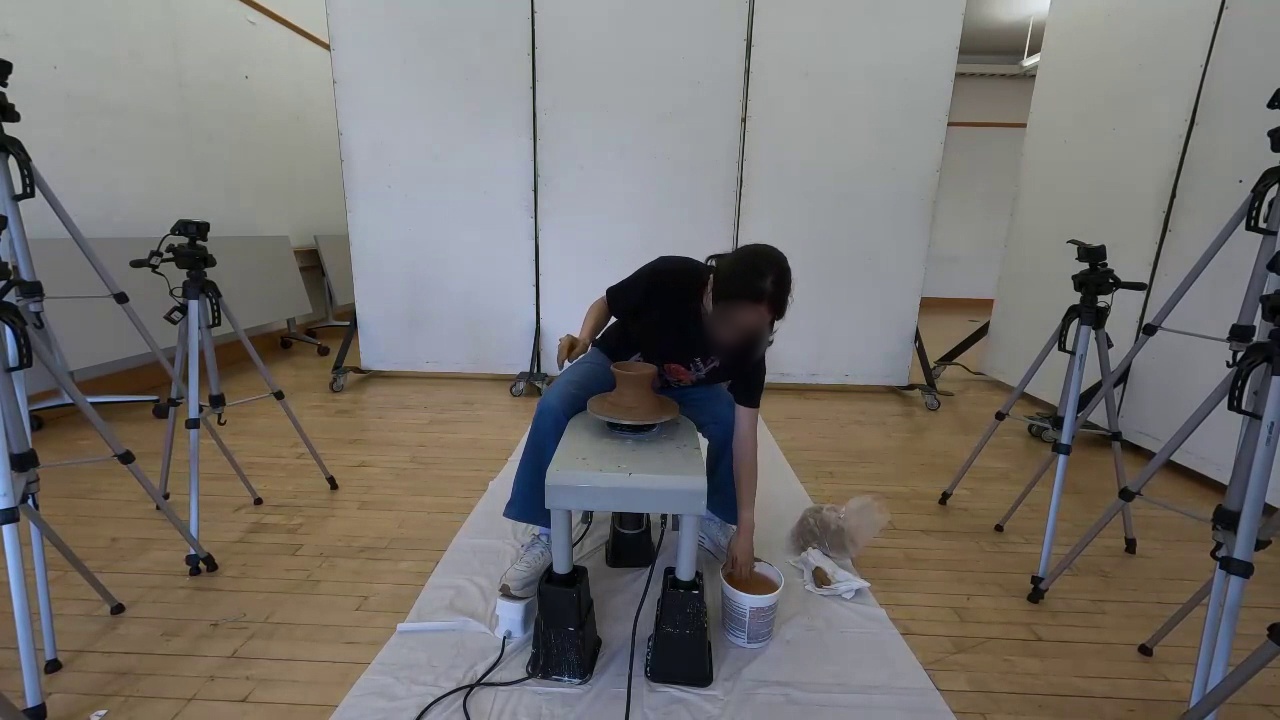} & \sesscell{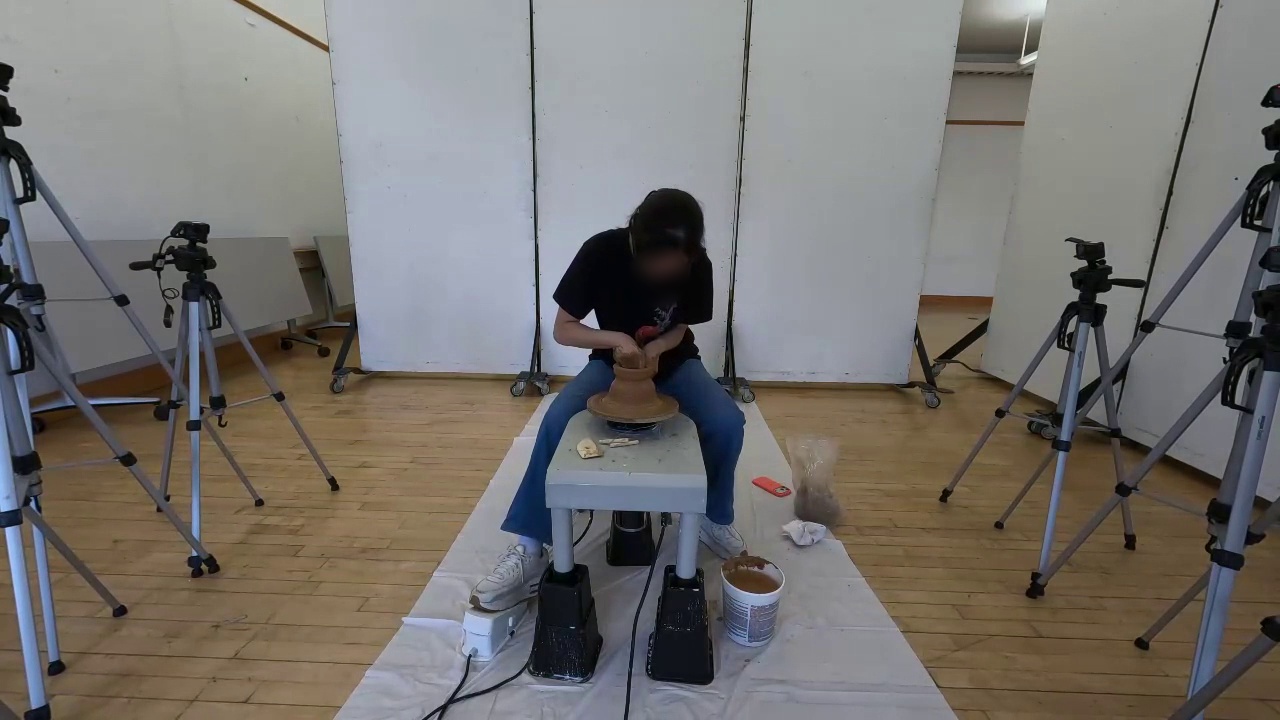} & \sesscell{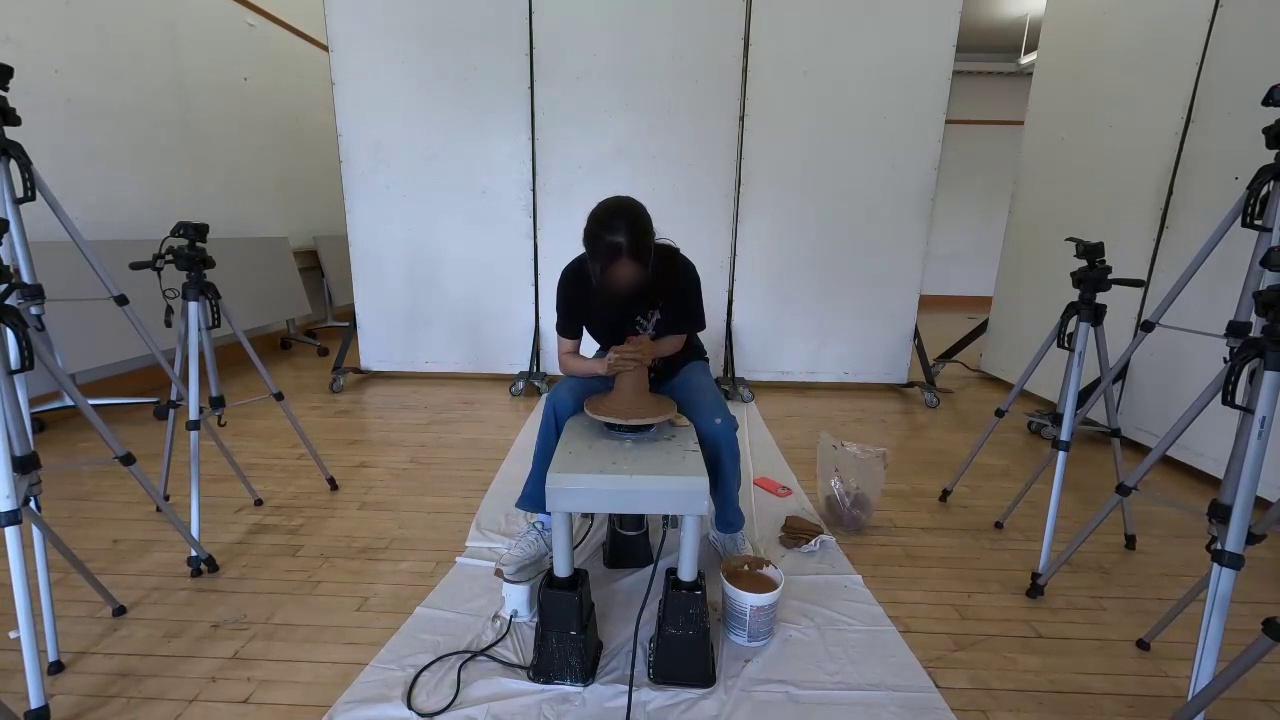} & \sesscell{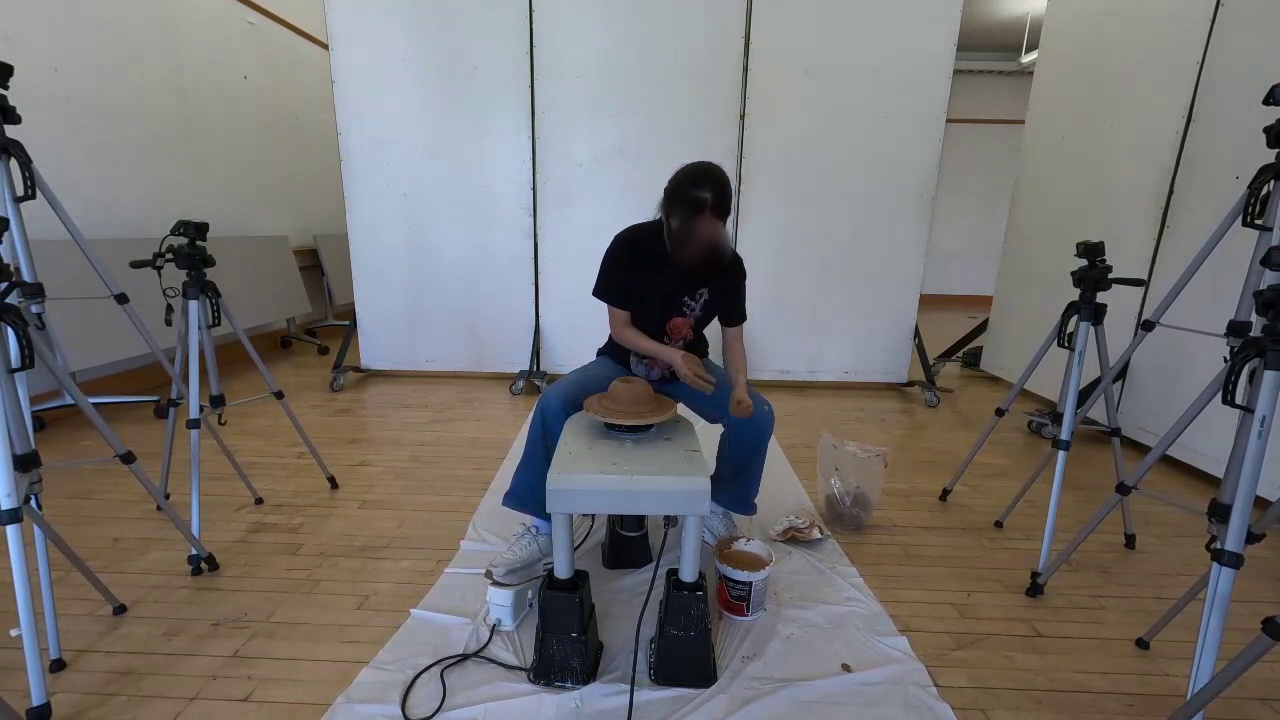} \\[2pt]
    \sesscell{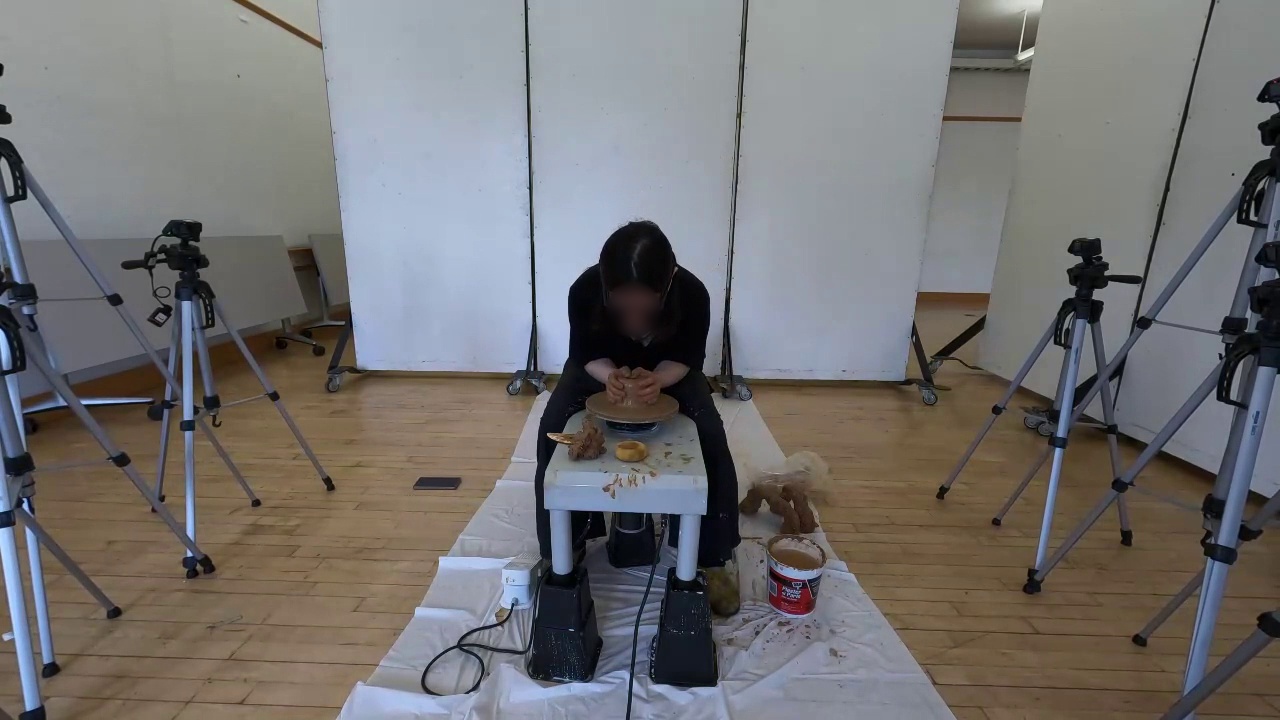} & \sesscell{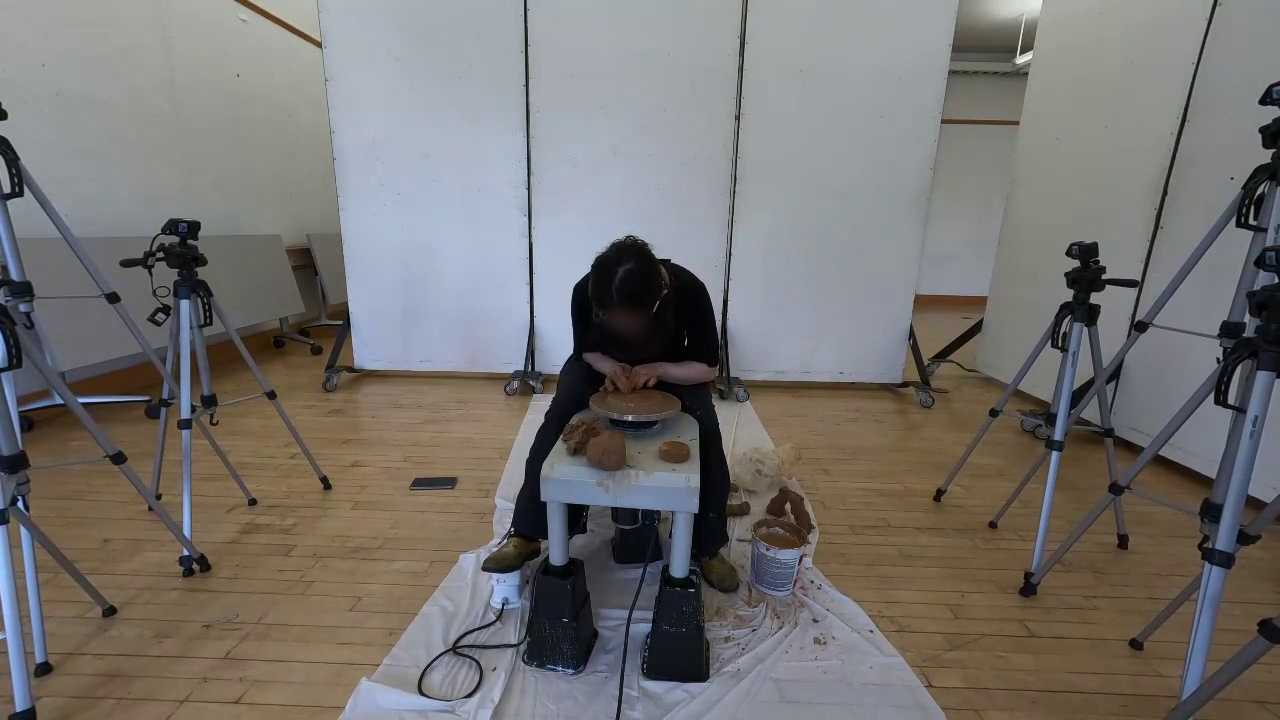} & \sesscell{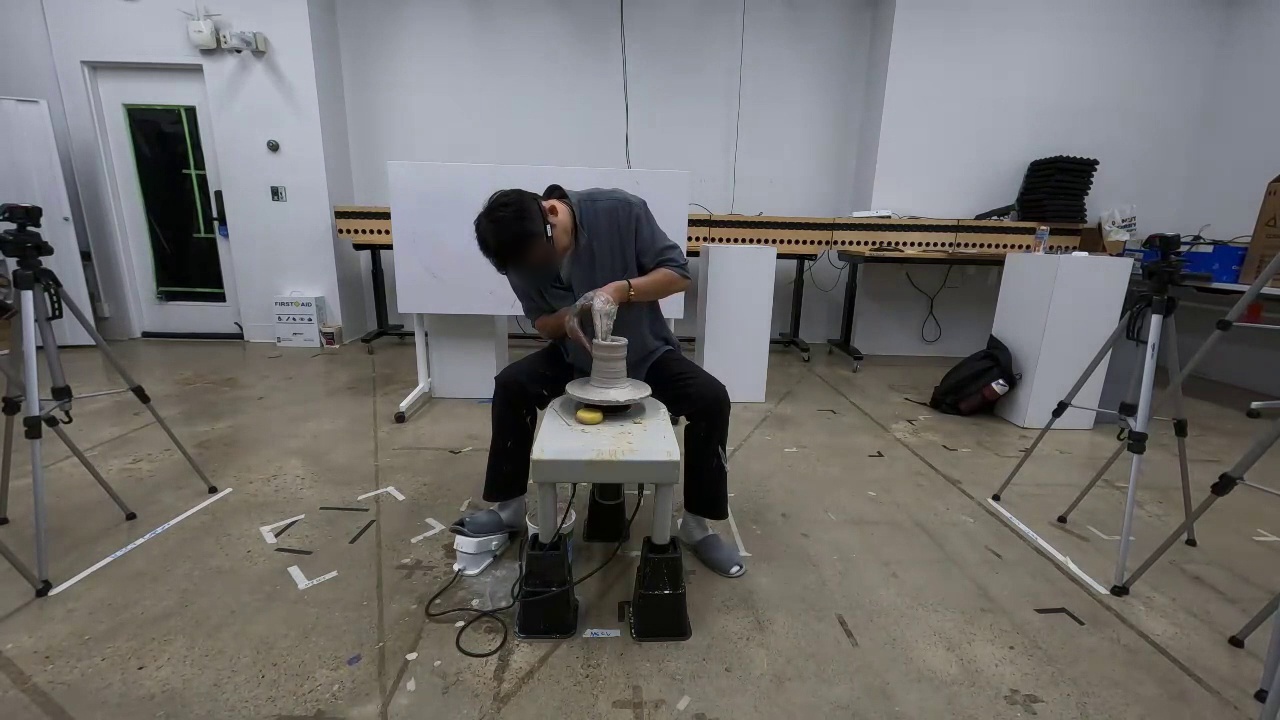} & \sesscell{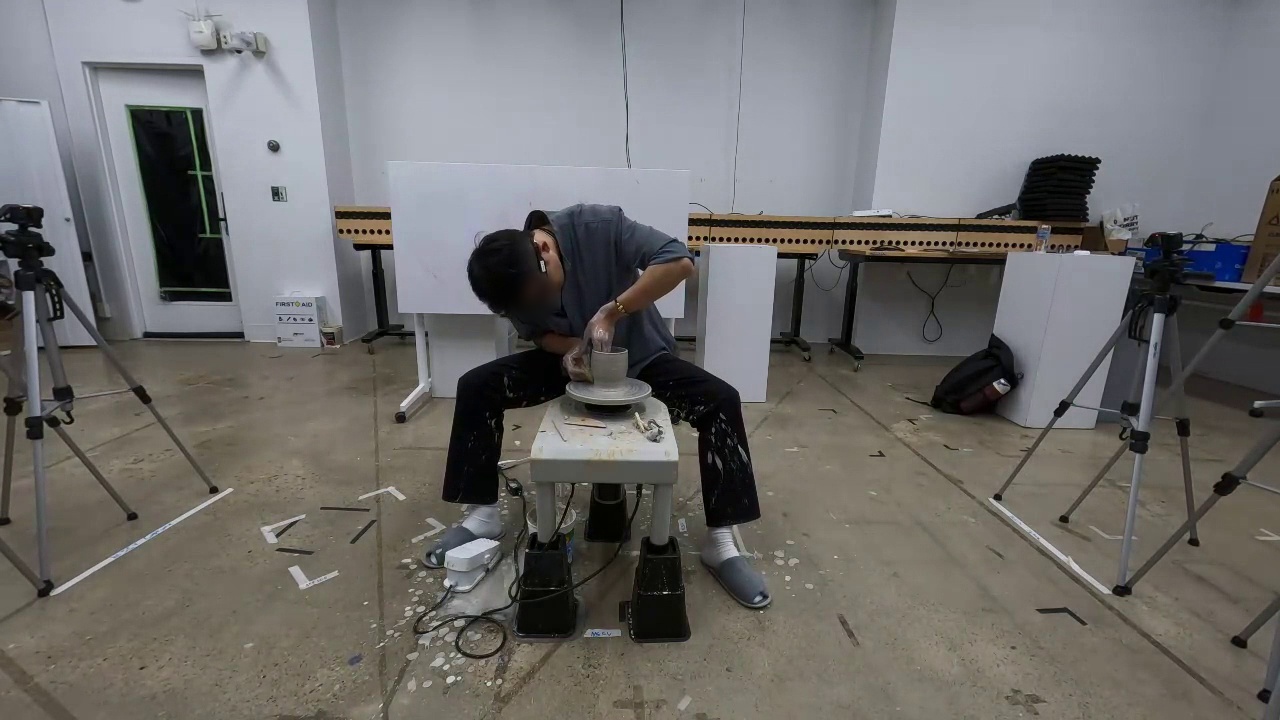}
  \end{tabular}}
  \caption{\textbf{The eight capture sessions,} seen from the front static camera
  (cam05) in the middle of one sequence each. Artist~1 throws in S1--S4,
  artist~2 in S5--S6, and artist~3 in S7--S8
  (\cref{tab:supp-sessions}). Faces are blurred.}
  \label{fig:supp-sessions}
\end{figure*}

\section{Implementation Details}
\label{sec:suppimplementation}

We give the settings of the modules of \cref{sec:dataset}
(\cref{sec:supp-annotation}; defaults collected in \cref{tab:supp-settings}), the evaluation of our whole-body annotation on
ARCTIC (\cref{sec:supp-arctic}), and the benchmark protocols
(\cref{sec:supp-baselines}).

\subsection{Annotation Pipeline}
\label{sec:supp-annotation}

\paragraph{Multi-View Body Fitting.} Body smoothing uses a quadratic
Savitzky--Golay filter over 13 time steps. For foot refinement, RTMW runs on a
crop of the projected legs; a foot keypoint is triangulated from at least
three views agreeing within 12\,px, and heel and ankle points are used only
when their distance to the big toe matches the body's within 3\,cm.

\paragraph{Visibility-Weighted Triangulation.} A hand joint is retained when at
least a quarter of the cameras (at least two) detect it, and triangulated
joints are smoothed over five time steps.

\paragraph{Hand Pose Refinement.} We give the three prior terms of
\cref{eq:hand}.

\emph{Joint limits.} Let $\pose_{t,i}$ be the local rotation, in axis-angle form, of
finger joint $i\in\{1,\dots,30\}$ (15 per hand). On hand motion
capture~\cite{fan2023arctic}, without the subjects of our hand evaluation, we
compute for each joint the principal axes $\limmat_i$ of its rotations
about their mean $\posemean_i$ and the range
$[\limlo_i,\limhi_i]$ real hands cover along them.
Pottery fingertips curl further than grasps, so on each bending axis the
curl side widens to the range of clearly seen hands in our data. With
$\limerr_{t,i}=\limmat_i(\pose_{t,i}-\posemean_i)$
and $(\cdot)_+=\max(0,\cdot)$ taken per component,
\begin{equation}
  \Elim=\sum_{t,i}\big\|(\limlo_i-\limerr_{t,i})_+
  +(\limerr_{t,i}-\limhi_i)_+\big\|^2,
  \label{eq:lim}
\end{equation}
which is zero inside the range and grows with the excess beyond it.

\emph{Temporal hand priors.} Like the temporal term of MAMMA~\cite{velasquez2026mamma},
$\Etemp$ penalizes change over time, but of acceleration rather
than velocity, so the hands may move fast but do not jerk. Let
$\handz_t$ stack the hand-joint and elbow positions, the finger rotations
$\pose_{t,i}$, the global rotation of each hand, and the twist
of each forearm about its own bone, accumulated over time. Then
\begin{equation}
  \Etemp=\sum_t\big\|\handz_{t+1}-2\handz_t+\handz_{t-1}\big\|^2_{\tempW},
  \label{eq:temp}
\end{equation}
where the diagonal $\tempW$ balances positions against rotations and the
sum runs over consecutive time steps in which the hand is measured.

\emph{Hand interpenetration.} For a vertex $\hvtx$ of one hand mesh, let $\hnn$ be the nearest
vertex of the other hand's mesh $\handmesh$ and $\hnormal_{\hnn}$
its outward normal. The depth by which $\hvtx$ lies inside $\handmesh$
is $\pendepth(\hvtx;\handmesh)=(-\hnormal_{\hnn}^{\top}(\hvtx-\hnn))_+$,
counted only near the surface. With $\handmesh_{t,h}$ the mesh of hand $h$
in $\smplxref_t$ and $\bar h$ the other hand,
\begin{equation}
  \Epen=\sum_t\penw_t\sum_h\sum_{\hvtx\in\handmesh_{t,h}}
  \pendepth(\hvtx;\handmesh_{t,\bar h})^2,
  \label{eq:pen}
\end{equation}
where $\penw_t\in[0,1]$ eases the term in and out over the time steps in
which both hands are measured and close together.

Joint limits are the 0.5--99.5\% range of each finger rotation in ARCTIC,
without subject s05, which our ARCTIC evaluation uses; the curl side is
widened with joints clear (visibility $\geq0.5$) in at least two cameras and
seen by at least four. In \cref{eq:hand-data}, $\robust$ is quadratic up to
2\,cm and linear beyond. With each term averaged over its time steps (and
$\Edata$ over joints), $\wlim=10^{-3}$, $\wtemp=0.1$, and $\wpen=0.03$;
$\tempW$ weights hand joints by 1, elbows by 10, and rotations by $10^{-2}$,
and the elbows' distance to $\smplx_t$ has weight 0.01. Penetration counts
within 2\,cm of the other surface, for wrists less than 40\,cm apart, and
$\penw_t$ ramps over 5 time steps. Hand size is MAMMA's.

A hand inside the vessel or behind its wall is
still detected from the little of it that shows, and triangulating those
detections contorts the fingers. A joint therefore counts as clearly seen only
when at least two views with an associated detection give it a visibility
$\vis_{t,c,j}$ of at least 0.5. Joints hidden for 10 or more time steps get no
target in $\Edata$: their wrist and finger rotations keep the last clearly seen
value and are interpolated spherically into the next one over the last 10 time
steps of the gap, eased in and out over 5 time steps at each end, while the
shoulders and elbows keep moving with the temporal terms. When no joint of a hand is seen, its wrist keeps the fit's correction to
the wrist of $\smplx_t$, interpolated between the time steps on either side.

\paragraph{Multi-View Volumetric Fusion.} Masks and depth are fused every
second time step (10\,Hz) into 2\,mm voxels. For hand volume registration, the
hand meshes of $\smplxref_t$ are aligned rigidly to $\depth_{t,c}$, coarse to
fine, before the voxels inside them are marked as hand.

Segmentation and depth both use each camera's native-resolution crop of the
clay region. For the clay masks, positive and negative clicks
on keyframes of each camera mark the clay, and SAM~3.1 tracks it forward and
backward through the whole sequence, with keyframes added where it fails.
MVSAnywhere receives the crop resized to
576\,px with seven source views chosen by pose distance and a depth range of
0.15 to 3\,m. At each time step, rays that end within 40\,mm of the wheel disc
calibrate each camera's depth scale and noise; a voxel is occupied when
at least two cameras end their rays in it, within $2.5\times$ the noise (at
least 2\,mm), and no more cameras see through it than end in it.

Near the disc, a ray that passes the pot
ends on the disc only millimetres behind it, so carving alone leaves false clay
around the base. We clear seen clay voxels just above the disc where rays
reach the disc through them and at least two cameras that see the voxel label
its pixel background.

\paragraph{Spatio-Temporal Clay Reconstruction.} Voting runs at 20\,Hz with
$\tdecay=160$ time steps. The profile uses 2\,mm bins in $(r,z)$ with inferred
voxels weighted 0.3. The throwing axis is parallel to $\wheelax$ and offset
from it by $\axisoff$, the centre of the circle through the outermost clay,
taken as the median over height layers and fixed per sequence. The meridian
has 14 control points; the first sits at the disc centre, the second on the
disc, and the last on the axis, so the revolved curve closes a solid standing
on the wheel. A hand is near the clay ($\prox_t=1$) when at least 10 hand
voxels (40\,mm$^2$) are adjacent to clay or an SMPL-X hand vertex lies within
16\,mm of it (the hands' 99th-percentile error of 14.1\,mm plus a voxel), with
gaps shorter than 10 time steps bridged. Contact time is
$\ctime(t)=\sum_{t'\le t}\prox_{t'}$, with a knot every 40 time steps of
contact time, and $\sigsoft$ is annealed from 12 to 1\,mm. The bending
regularizer $\Ebend$ penalizes the bending of the control polygon along the
meridian,
\begin{equation}
  \Ebend=\sum_n \bweight_n\sum_i\big\|\coef_{n,i+1}
  -2\coef_{n,i}+\coef_{n,i-1}\big\|^2,
  \label{eq:bend}
\end{equation}
where $\coef_{n,i}$ is control point $i$ of $\coef_n$ and
$\bweight_n=\sum_t \basis_n(\ctime(t))/\sum_{t,n'}\basis_{n'}(\ctime(t))$ is
knot $n$'s share of time steps, so the first and last knots, which support
fewer time steps, are not over-smoothed.
With lengths in mm, $\Eclay=\Eprof+\wbend\Ebend$ with $\wbend=10^{-5}$, plus a
wall term that keeps non-adjacent parts of the curve 2.5\,mm apart (weight
0.01) and a temporal term on $\coef$ (weight $10^{-8}$); any optimization step
that would make a meridian cross itself is undone.

Only the cameras that look down into an opened form
see its inside. Where they see through an opening at least 20\,mm deep along
the axis, we mark the cavity free above an 8\,mm floor, and free space reached
from the opening is not refilled by the temporal voting of \cref{sec:clay}.

The per-view label maps mark background, clay, hand, arm, and wheel
in each camera's crop of the clay region; they are rendered from the voted
voxels into every camera at native resolution.

\paragraph{Manual Verification.} After fitting, we manually verify each body, hand, and clay sequence in all
views and re-optimize it with adjusted settings where necessary.

\paragraph{Models.} $\fbody$ is MAMMA~\cite{velasquez2026mamma}, $\fkp$ is
RTMW~\cite{jiang2024rtmw}, $\fhand$ is
WiLoR~\cite{potamias2025wilor}, $\fseg$ is
SAM~3.1~\cite{carion2025sam3}, and $\fmvs$ is
MVSAnywhere~\cite{izquierdo2025mvsanywhere}. SfM is
COLMAP~\cite{schonberger2016colmap}, the SLAM trajectory comes from Project
Aria MPS~\cite{engel2023projectaria}, and finger ranges are measured on
ARCTIC~\cite{fan2023arctic}.

\begin{table}[t]
  \centering
  \caption{\textbf{Default settings of the annotation pipeline,} gathered
  from \cref{sec:supp-annotation}. Time steps at 20\,Hz.}
  \label{tab:supp-settings}
  \small
  \setlength{\tabcolsep}{3pt}
  \begin{adjustbox}{max width=\linewidth}
  \begin{tabular}{@{}l l l@{}}
    \toprule
    \textbf{Module} & \textbf{Setting} & \textbf{Value} \\
    \midrule
    Body & Savitzky--Golay window (quadratic) & 13 time steps \\
    & Foot keypoint: views agreeing & $\geq3$ within 12\,px \\
    \midrule
    Hand & Joint retained: detecting cameras & $\geq\frac14$, at least 2 \\
    triangulation & Clearly seen: views with $\vis_{t,c,j}\geq0.5$ & $\geq2$ \\
    & Hold: gap / interpolation / ease & 10 / 10 / 5 time steps \\
    \midrule
    Hand & Joint limits (ARCTIC, without s05) & 0.5--99.5\% \\
    refinement & $\robust$: quadratic up to & 2\,cm \\
    & $\wlim$, $\wtemp$, $\wpen$ & $10^{-3}$, 0.1, 0.03 \\
    & $\tempW$: joints / elbows / rotations & 1 / 10 / $10^{-2}$ \\
    & Penetration: band / wrists apart / ramp & 2\,cm / $<$40\,cm / 5 time steps \\
    \midrule
    Fusion & Rate / voxel size & 10\,Hz / 2\,mm \\
    & MVSAnywhere: crop / source views / depth & 576\,px / 7 / 0.15--3\,m \\
    & Occupied: ray ends / band & $\geq2$ / $2.5\times$ noise, $\geq2$\,mm \\
    & Disc clearing: cameras calling background & $\geq2$ \\
    \midrule
    Clay & Voting rate / $\tdecay$ & 20\,Hz / 160 time steps \\
    & Profile bins / inferred-voxel weight & 2\,mm / 0.3 \\
    & Meridian control points & 14 \\
    & Hand near clay: voxels / vertex distance & $\geq10$ / 16\,mm \\
    & Knot spacing (contact time) & 40 time steps \\
    & $\sigsoft$ annealing & 12 to 1\,mm \\
    & $\wbend$ / wall gap (weight) / temporal & $10^{-5}$ / 2.5\,mm (0.01) / $10^{-8}$ \\
    & Cavity: opening depth / floor & $\geq20$\,mm / 8\,mm \\
    \bottomrule
  \end{tabular}
  \end{adjustbox}
\end{table}

\subsection{Evaluation on ARCTIC}
\label{sec:supp-arctic}

We evaluate on subject s05 of ARCTIC~\cite{fan2023arctic}, its public
validation subject (the test subject's annotations are withheld), in its
eight allocentric views. We use five of its sequences in full, box, notebook,
and laptop grab and microwave and espresso-machine use (3,896 frames at
30\,fps), and score all frames but the first two of each. The reference is ARCTIC's
SMPL-X annotation from marker-based capture. Each hand is compared on 21
SMPL-X joints, the wrist and three joints and the tip of each finger. MPJPE is
the joint error in the world frame without alignment; RR-MPJPE subtracts each
hand's wrist from both; Accel is the error of the wrist-relative joint
acceleration over three consecutive frames. Each row is scored on the hand
instances it outputs, and errors are pooled over all instances of the five
sequences.

\Cref{tab:supp-arctic-stages} adds the modules of \cref{sec:human} one at a
time; its first and last rows are those of \cref{tab:arctic-stages}. (a) is
MAMMA's multi-view fit with temporal smoothing, whose hands come from the body
model; (b) triangulates the WiLoR keypoints assigned by association, weighting
the views by detector confidence only; (c) adds the visibility weights and the
interpolation and temporal filter; and (d) refines the arms and hands
(\cref{eq:hand}). Triangulation places the hands better (MPJPE) but jitters (Accel) and loses
articulation (RR-MPJPE); the filter halves the jitter, and refinement returns RR-MPJPE to the body-fit level and
lowers MPJPE and Accel further.

\begin{table}[t]
  \centering
  \caption{\textbf{Whole-body annotation on ARCTIC, one module at a time.}
  Hand errors in mm and mm/s$^2$ over both hands; Body is the MPJPE of the 22
  SMPL-X body joints, in mm. Bold: best in each column. Triangulation places
  the hands better but nearly triples the jitter; the filter halves it.
  Refinement gives the lowest hand MPJPE and Accel, with RR-MPJPE back at the
  level of the body fit and the body within 0.2\,mm.}
  \label{tab:supp-arctic-stages}
  \small
  \setlength{\tabcolsep}{2pt}
  \begin{tabular}{@{}l c c c c@{}}
    \toprule
    & \multicolumn{3}{c}{\textbf{Hand}} & \textbf{Body} \\
    \cmidrule(lr){2-4}\cmidrule(lr){5-5}
    & \makecell{MPJPE\\$\downarrow$} & \makecell{RR-MPJPE\\$\downarrow$}
    & \makecell{Accel\\$\downarrow$} & \makecell{MPJPE\\$\downarrow$} \\
    \midrule
    (a) Body fit & 14.66 & 17.52 & 1524.16 & \textbf{20.05} \\
    (b) + Triangulate & 11.19 & 24.00 & 4167.08 & \textbf{20.05} \\
    (c) + Vis., filter & 10.40 & 23.55 & 1959.67 & \textbf{20.05} \\
    (d) + Refine & \textbf{9.61} & \textbf{17.37} & \textbf{1338.45} & 20.27 \\
    \bottomrule
  \end{tabular}
\end{table}

\begin{figure*}[!tp]
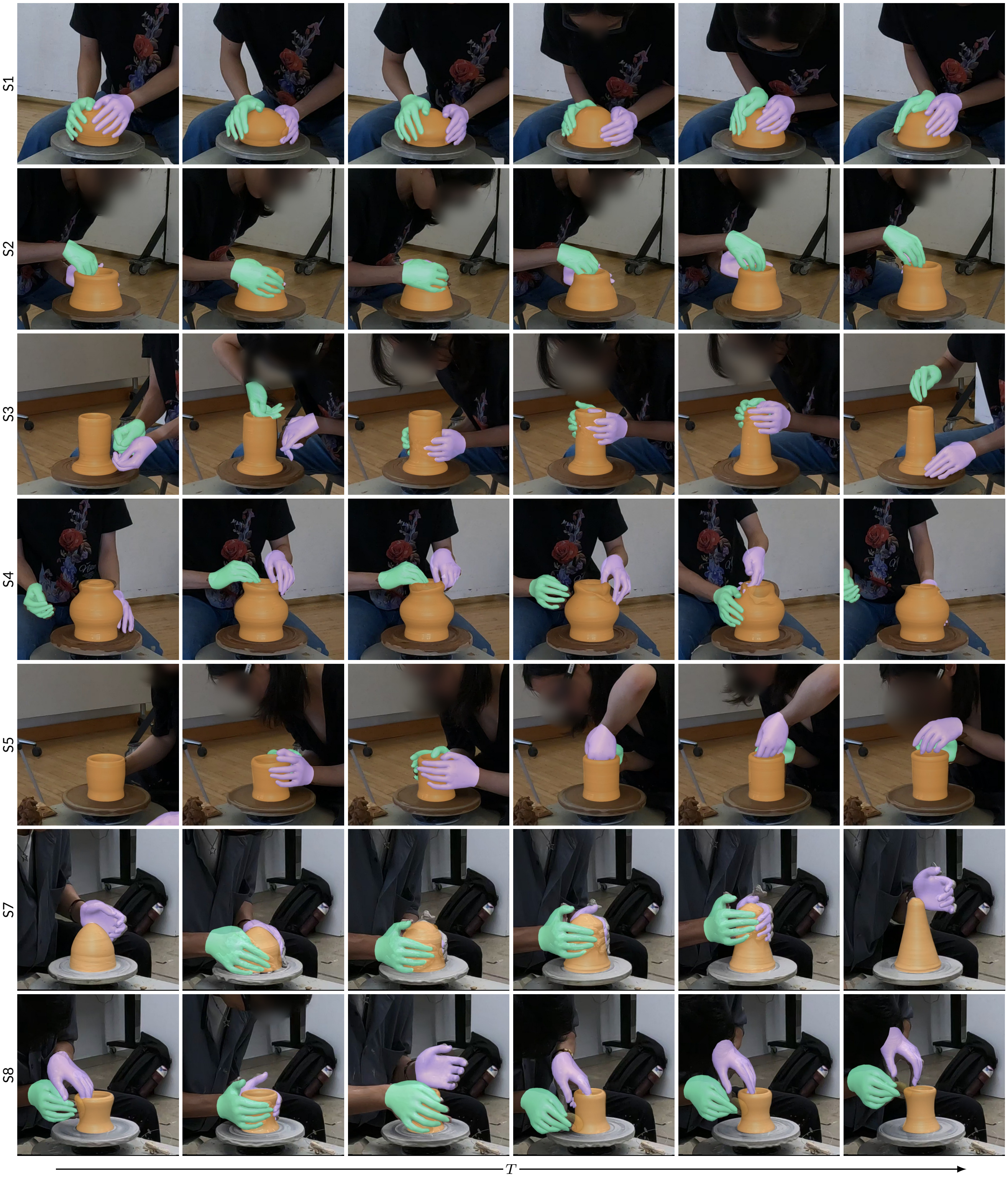

  \centering
  {\figfont\scriptsize
  \newlength{\galw}\setlength{\galw}{\dimexpr(\textwidth-12pt-10pt)/6\relax}%
  \newcommand{\galimg}[2]{\includegraphics[width=\galw]{sec/X_suppl_imgs/gallery/#1_#2.jpg}}%
  \newcommand{\galrow}[1]{\rotatebox{90}{\makebox[\galw]{#1}} & \galimg{#1}{0} & \galimg{#1}{1} & \galimg{#1}{2} & \galimg{#1}{3} & \galimg{#1}{4} & \galimg{#1}{5} \\[2pt]}%
  \setlength{\tabcolsep}{0pt}\renewcommand{\arraystretch}{0}%
  \begin{tabular}{@{}c@{\hspace{2pt}}c@{\hspace{2pt}}c@{\hspace{2pt}}c@{\hspace{2pt}}c@{\hspace{2pt}}c@{\hspace{2pt}}c@{}}
    \galrow{S1}
    \galrow{S2}
    \galrow{S3}
    \galrow{S4}
    \galrow{S5}
    \galrow{S7}
    \galrow{S8}
    & \multicolumn{6}{c}{\rule{0pt}{8pt}\tikz{\draw[-latex, line width=0.6pt] (0,0) -- node[fill=white, inner sep=1pt]{$T$} (0.9\textwidth,0);}}
  \end{tabular}}
  \caption{\textbf{Our annotation on every annotated session.} Rows: one
  evaluation sequence of each session (S6 has no evaluation sequence). Columns:
  six time steps from the start to the end of the shaping, spread over the
  change of the clay shape. Each tile is the native crop of the clay region
  from the static camera that sees the most clay, with our \cclay{clay} and the
  \chandL{left} and \chandR{right} hands of our annotation rendered in; the
  clay is hidden where the body is in front. Faces are blurred.}
  \label{fig:supp-gallery}
\end{figure*}

\newlength{\qualgridw}
\setlength{\qualgridw}{\dimexpr(\textwidth-0.18in-16pt)/7\relax}
\newcommand{\qualgridtile}[3]{%
  \IfFileExists{sec/X_suppl_imgs/qual/#1/#2_#3.jpg}{%
    \includegraphics[width=\qualgridw]{sec/X_suppl_imgs/qual/#1/#2_#3.jpg}}{%
    \includegraphics[width=\qualgridw]{sec/3_dataset_imgs/qual/#1/#2_#3.jpg}}}
\newcommand{\qualgridlabel}[1]{%
  \rotatebox{90}{\parbox{\qualgridw}{\centering\scriptsize #1}}}
\newcommand{\qualgridrow}[3]{%
  \qualgridlabel{#3} &
  \qualgridtile{#1}{#2}{0} & \qualgridtile{#1}{#2}{1} &
  \qualgridtile{#1}{#2}{2} & \qualgridtile{#1}{#2}{3} &
  \qualgridtile{#1}{#2}{4} & \qualgridtile{#1}{#2}{5} &
  \qualgridtile{#1}{#2}{6} \\[-1pt]}
\newcommand{\qualgridarrow}{%
  \tikz[baseline=(lab.base)]{\draw[->, line width=0.6pt] (0,0) -- (7\qualgridw+11pt,0)
    node[midway, above=1pt, inner sep=0pt] (lab) {\scriptsize $t$};}}
\newcommand{\qualgrid}[1]{%
  \centering
  \setlength{\tabcolsep}{1pt}%
  \renewcommand{\arraystretch}{0}%
  {\figfont\begin{tabular}{@{}c*{7}{c}@{}}
    & \multicolumn{7}{c@{}}{\qualgridarrow} \\[4pt]
    \qualgridrow{#1}{body}{Body}
    \qualgridrow{#1}{hand}{Hands}
    \qualgridrow{#1}{clay}{Clay}
  \end{tabular}}}

\begin{figure*}[t]
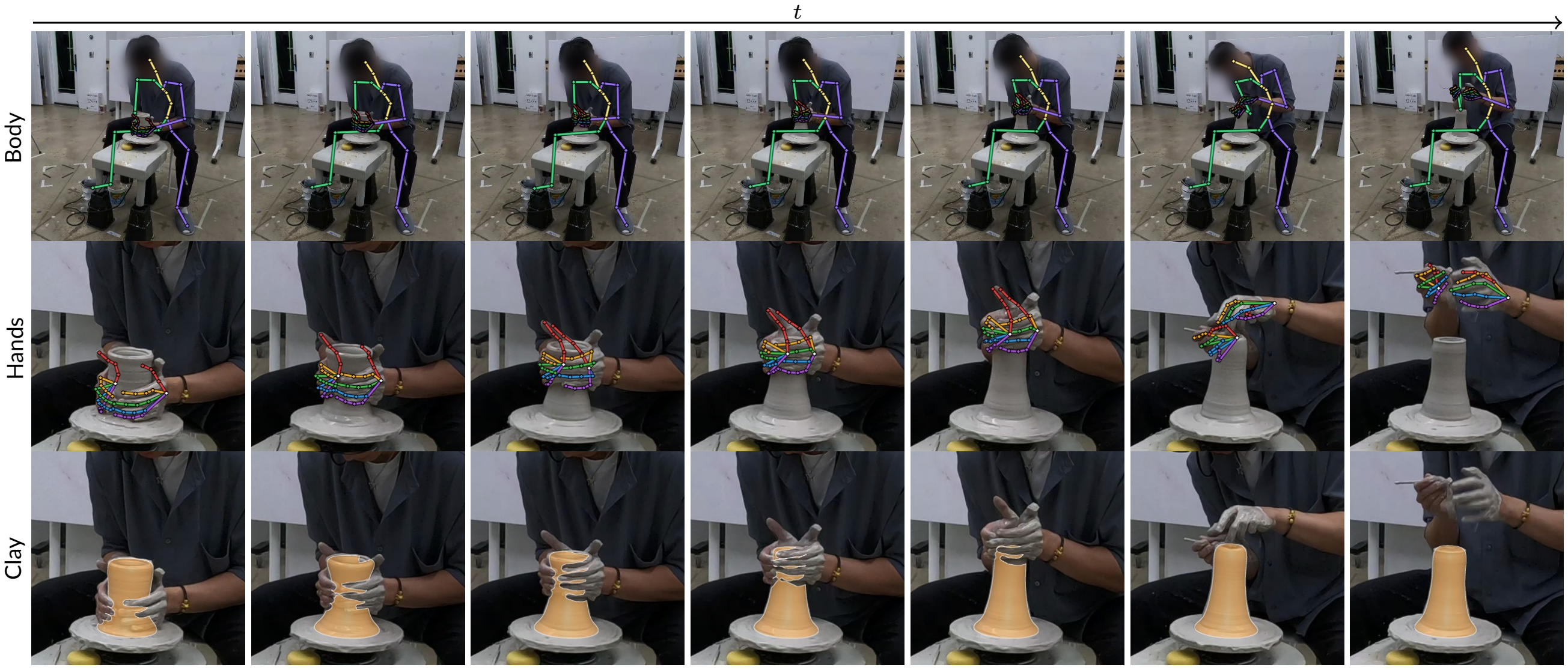

  \qualgrid{S7_018}
  \caption{\textbf{Annotations over a pulling and collaring sequence}
  (exo camera 4). Columns are seven
  time steps, from left to right in time. The artist lifts the wall from 150 to 185\,mm and narrows the rim
  from 38 to 19\,mm in radius. Top: the full frame with the body skeleton and
  both hand skeletons (left side violet, right side green; fingers coloured
  from thumb to pinky). Middle: the clay crop of the same camera with both
  21-joint hand skeletons. Bottom: the same crop with the reconstructed clay
  mesh, hidden where the fitted hand is in front of it. Body and hands come
  from multiview MAMMA with WiLoR hands; the clay mesh comes from our
  reconstruction. All three grids show an earlier version of our annotation.}
  \label{fig:qual-grid-s7-018}
\end{figure*}

\begin{figure*}[t]
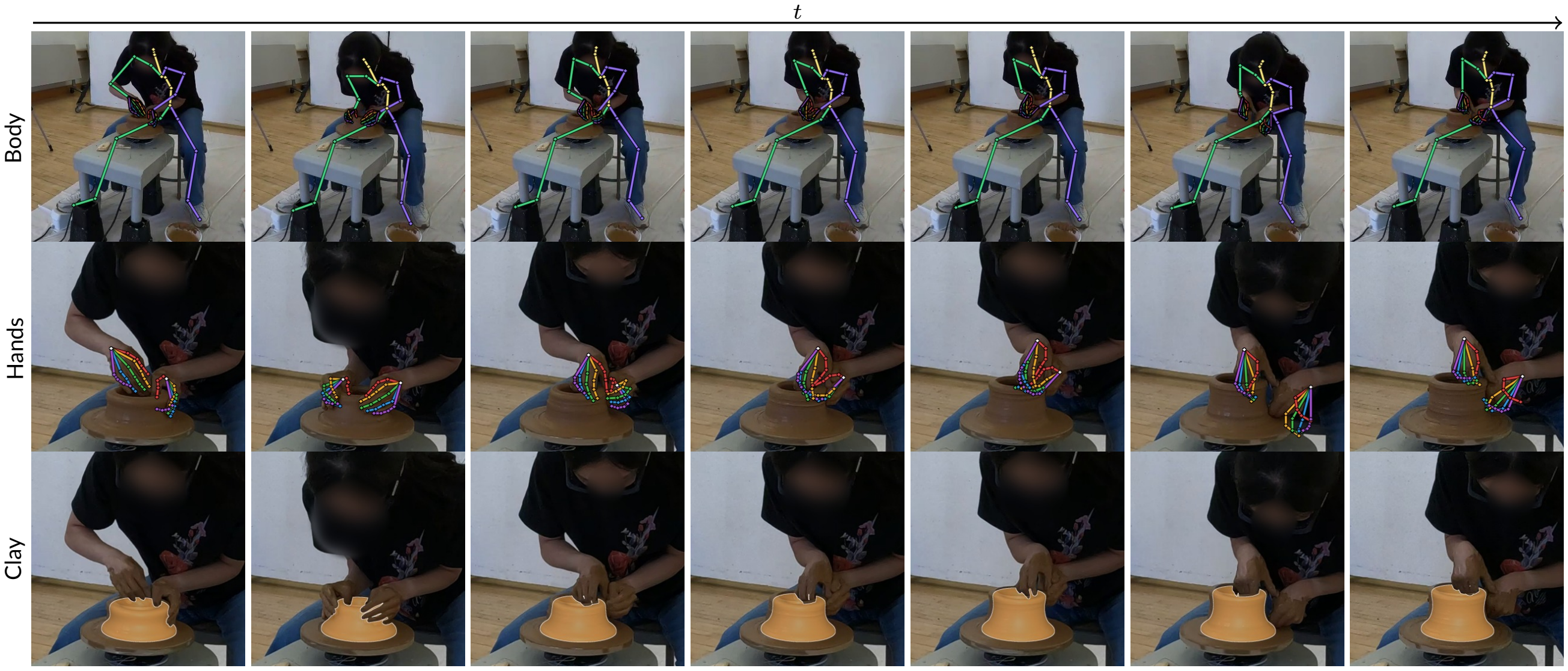

  \qualgrid{C005}
  \caption{\textbf{Annotations over a raising sequence}
  (exo camera 4). The rows are the same as in
  \cref{fig:qual-grid-s7-018}. The open form rises from 59 to 89\,mm above
  its wide base while both hands stay on the wall.}
  \label{fig:qual-grid-c005}
\end{figure*}

\begin{figure*}[t]
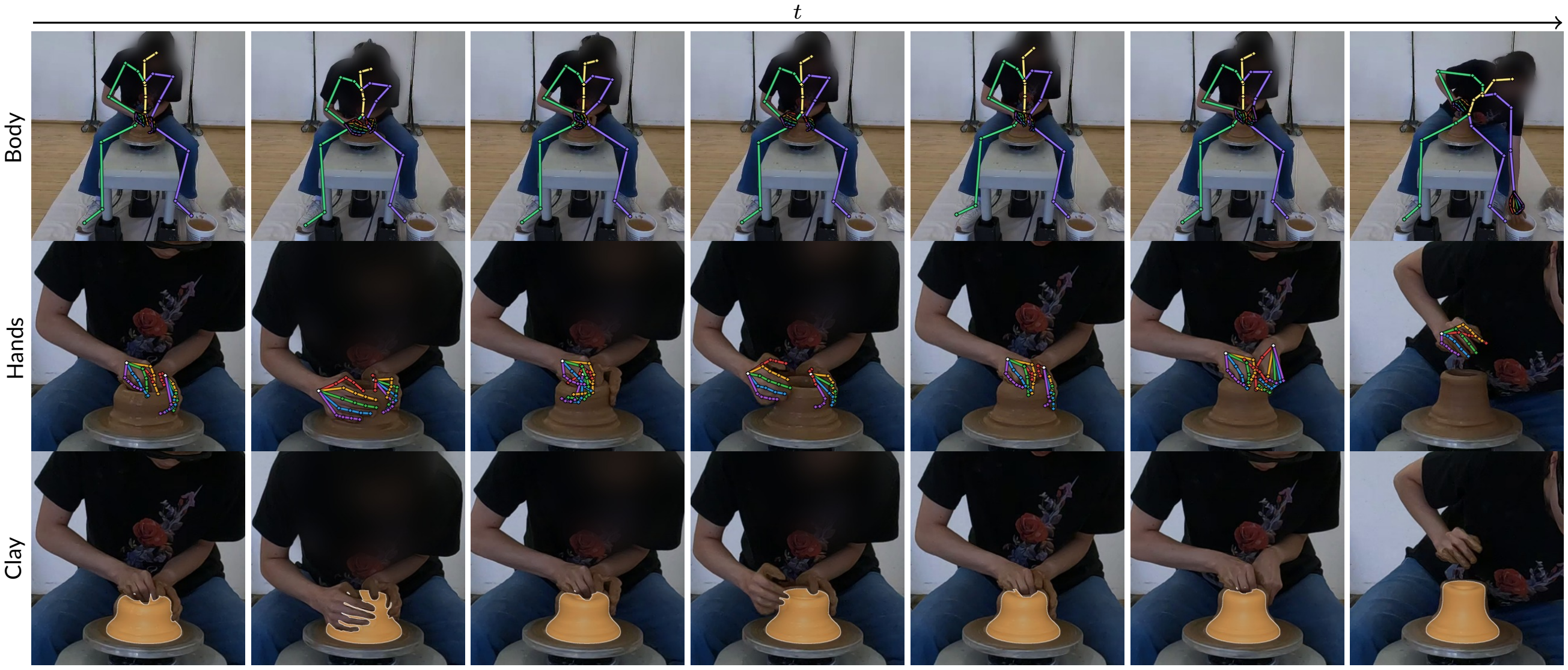

  \qualgrid{B004}
  \caption{\textbf{Annotations over a raising and narrowing sequence}
  (exo camera 5). The rows are the same as in
  \cref{fig:qual-grid-s7-018}. The wall rises from 69 to 98\,mm and the rim
  narrows from 44 to 30\,mm in radius before the artist reaches for water in
  the last column.}
  \label{fig:qual-grid-b004}
\end{figure*}

\subsection{Benchmark Protocols}
\label{sec:supp-baselines}

\paragraph{Common setup.} Unless noted, the benchmarks use the 34 evaluation sequences (31,295 time steps)
and the static exo cameras, without cam16 in the sessions where it
failed. Oracle inputs (hand boxes, clay and hand masks) come from our
annotations; every method otherwise runs its released code with its default
settings. \EvalNA{} marks a quantity the method does not output. Inputs
without a scored output are left out of a method's averages;
\cref{tab:supp-artist-breakdown} gives the share of inputs with one (Valid).
The 34 evaluation sequences are drawn by shuffling the 165
sequence IDs once with a fixed seed and taking the prefix whose time steps come
closest to 20\% of the dataset (31,295 of 156,960); the draw is not stratified
by artist or session (\cref{tab:supp-sessions}).

\paragraph{Hand methods (\cref{tab:single-view-hands}).} Each method receives the hand box projected from our hand mesh in each of the
544 static exo views, at every second time step, and runs on each view independently; video
methods receive the view's frame sequence. We score the 502,170 hand, frame,
and view samples for which every method returns a hand. MPJPE uses 21 joints
per hand (the wrist and four per finger, including the tip) after aligning
the wrist; PVE compares corresponding MANO vertices after the same alignment;
PA-MPJPE additionally applies a similarity Procrustes alignment.
$^\dagger$Our hand annotation is fitted to WiLoR's detections, so WiLoR's
score partly measures agreement with our refinement.
\Cref{fig:qual-hand-baselines} compares qualitative hand reconstructions.

\paragraph{Whole-body method (\cref{tab:single-view-body}).} SAM 3D Body, Multi-HMR~\cite{baradel2024multihmr}, and
SMPLest-X~\cite{yin2026smplestx} run on the native frames of all 541 static
exo views, every fifth time step. SAM 3D Body and SMPLest-X crop SAM 3D Body's
person box; Multi-HMR sees the full frame resized to 896\,px, keeping the
person overlapping that box most. SMPLest-X takes no intrinsics, so we place
its mesh by the translation reprojecting its joints onto its 2D joints; the
others use our calibration. SAM 3D Body's MHR
output is converted to SMPL-X with the official converter. We compare 12 limb
joints (shoulders, elbows, wrists, hips, knees, ankles) after aligning the hip
midpoint, and the hand joints, matched by name, with ours; PVE compares
the mesh and its hand region after aligning the root joint. A body or hand is
scored (Valid) if its projected joints' box has IoU $\geq 0.3$ with ours;
scores average per view, sequence, and artist.

\begin{table}[t]
  \centering
  \caption{\textbf{Single-view full-body reconstruction} with the body
  model's hands: 34 evaluation sequences, every fifth time step, 541 static exo
  views (\cref{sec:supp-baselines}). Lower is better except for Valid; mm;
  bold: best.}
  \label{tab:single-view-body}
  \small
  \setlength{\tabcolsep}{3pt}
  \renewcommand{\arraystretch}{1.15}
  \begin{adjustbox}{max width=\linewidth}
  \begin{tabular}{@{}l*{8}{c}@{}}
    \toprule
    \multirow{2}{*}{\textbf{Method}}
    & \multicolumn{4}{c}{\textbf{Human (body)}}
    & \multicolumn{4}{c}{\textbf{Hand}} \\
    \cmidrule(lr){2-5}\cmidrule(lr){6-9}
    & \makecell{MPJPE\\$\downarrow$} & \makecell{PA-MPJPE\\$\downarrow$}
    & \makecell{PVE\\$\downarrow$} & \makecell{Valid\\(\%)}
    & \makecell{MPJPE\\$\downarrow$} & \makecell{PA-MPJPE\\$\downarrow$}
    & \makecell{PVE\\$\downarrow$} & \makecell{Valid\\(\%)} \\

    \midrule
    SAM 3D Body~\cite{yang2026sam3dbody}
    & \textbf{50.47} & \textbf{34.52} & \textbf{51.05} & \textbf{100.0}
    & \textbf{23.21} & \textbf{8.63} & \textbf{20.19} & \textbf{95.9} \\
    Multi-HMR~\cite{baradel2024multihmr}
    & 85.52 & 64.86 & 88.50 & 97.7
    & 41.61 & 9.24 & 39.68 & 51.9 \\
    SMPLest-X~\cite{yin2026smplestx}
    & 91.04 & 58.90 & 95.35 & \textbf{100.0}
    & 44.80 & 11.67 & 42.41 & 60.0 \\
    \bottomrule
  \end{tabular}
  \end{adjustbox}
\end{table}

\begin{table*}[t]
  \centering
  \caption{\textbf{Multiview reconstruction} on the 34 evaluation sequences,
  every fifth time step, all static exo views, scored against an earlier
  version of our annotation. Not ranked against the single-view methods. Lower is better except for F-scores.
  \Cref{fig:qual-multiview} shows examples.}
  \label{tab:multi-view-baselines}
  \small
  \setlength{\tabcolsep}{3pt}
  \renewcommand{\arraystretch}{1.15}
  \begin{tabular}{@{}l l *{3}{c} *{3}{c} *{3}{c}@{}}
    \toprule
    \multirow{2}{*}{\textbf{Type}}
    & \multirow{2}{*}{\textbf{Method}}
    & \multicolumn{3}{c}{\textbf{Human (body)}}
    & \multicolumn{3}{c}{\textbf{Hand}}
    & \multicolumn{3}{c}{\textbf{Object (clay)}} \\
    \cmidrule(lr){3-5}
    \cmidrule(lr){6-8}
    \cmidrule(lr){9-11}
    &
    & \makecell{MPJPE\\$\downarrow$} & \makecell{PA-MPJPE\\$\downarrow$}
    & \makecell{Accel\\$\downarrow$}
    & \makecell{RR-MPJPE\\$\downarrow$} & \makecell{PA-MPJPE\\$\downarrow$}
    & \makecell{Accel\\$\downarrow$}
    & \makecell{CD-$L_1$\\$\downarrow$} & \makecell{F@5\\$\uparrow$}
    & \makecell{F@10\\$\uparrow$} \\
    \midrule

    Hand & POEM-v2$^{*}$~\cite{yang2025poemv2}
    & \EvalNA & \EvalNA & \EvalNA
    & 36.39 & 14.31 & 386.73
    & \EvalNA & \EvalNA & \EvalNA \\
    \addlinespace[2pt]

    Body + hand & MAMMA~\cite{velasquez2026mamma}
    & 13.03 & 13.18 & 70.35
    & 24.70 & 11.99 & 133.87
    & \EvalNA & \EvalNA & \EvalNA \\
    \addlinespace[2pt]

    Object & MapAnything~\cite{keetha2026mapanything}
    & \EvalNA & \EvalNA & \EvalNA
    & \EvalNA & \EvalNA & \EvalNA
    & 14.78 & 33.54 & 57.13 \\
    \bottomrule
  \end{tabular}

  \vspace{4pt}
  \begin{minipage}{\textwidth}
    \small
    $^{*}$Trained with at most eight views, fewer than our \numexoviews{}
    exo views. MAMMA is its official fit before our hand and arm refinement.
    POEM-v2 receives hand boxes projected from that fit, one frame at a time.
    MapAnything receives full-resolution 4K frames with our intrinsics and
    camera poses; our clay masks select its output pixels, which are scored in
    the camera-rig frame without alignment. Body MPJPE uses 12 limb joints
    after aligning the pelvis, hand RR-MPJPE 21 joints after aligning the
    wrist; Accel is the acceleration error over consecutive valid frames, in
    mm/s$^2$.
  \end{minipage}
\end{table*}

\newsavebox{\qualtimebox}
\newcommand{\qualtimearrow}[1]{%
  \tikz[baseline=0pt]{\draw[->, line width=0.6pt] (0,#1) -- (0,0)
    node[midway, left=1pt, inner sep=0pt] {\scriptsize $t$};}}
\begin{figure}[t]
  \centering
  \begin{minipage}{\linewidth}
  \centering
  \setlength{\tabcolsep}{1pt}
    \renewcommand{\arraystretch}{1}
    \setlength{\qualcellmv}{\dimexpr(\linewidth-14pt-8pt)/4\relax}
    \newcommand{\qualimgmv}[1]{%
      \includegraphics[width=\qualcellmv]{sec/4_experiments_imgs/multiview/#1.png}}
    \newcommand{\qualrowmv}[1]{%
      \qualimgmv{rgb_#1} & \qualimgmv{poem_#1} & \qualimgmv{mamma_#1} & \qualimgmv{ours_#1}}
    {\figfont
    \sbox{\qualtimebox}{\begin{tabular}[b]{@{}*{4}{c}@{}}
      \qualrowmv{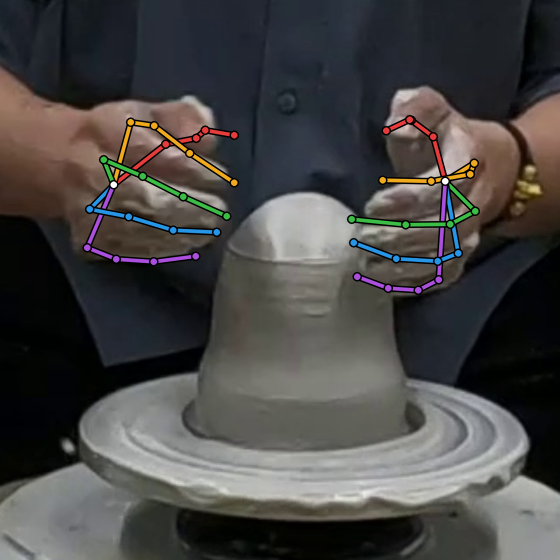} \\[0pt]
      \qualrowmv{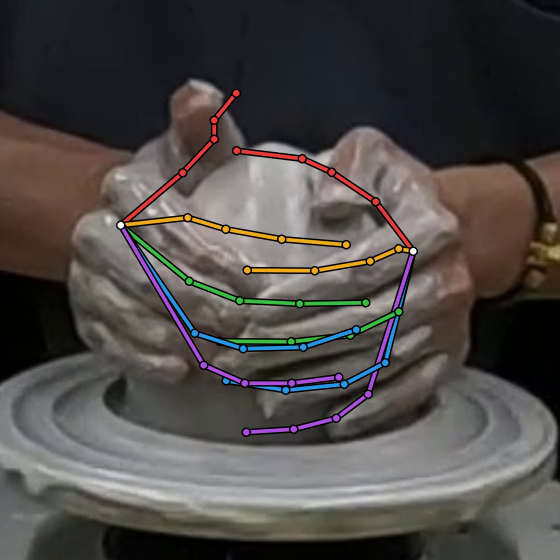} \\[0pt]
      \qualrowmv{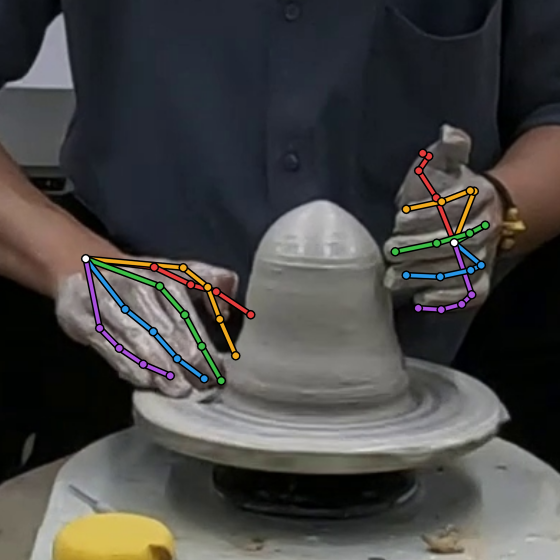}
    \end{tabular}}%
    \begin{tabular}{@{}c@{\hspace{3pt}}c@{}}
      & \begin{tabular}{@{}*{4}{>{\centering\arraybackslash}p{\qualcellmv}}@{}}
          \scriptsize RGB & \scriptsize POEM-v2 & \scriptsize MAMMA &
          \scriptsize \datasetname{} (ours)
        \end{tabular} \\[1pt]
      \qualtimearrow{\ht\qualtimebox} & \usebox{\qualtimebox}
    \end{tabular}}
  \end{minipage}
  \caption{\textbf{Multiview reconstruction comparison on \datasetname{}.}
    Results at three time steps of one evaluation sequence. Each row uses the
    same image crop across methods; each column overlays one method's
    reconstructed hands on the image.}
    \label{fig:qual-multiview}
\end{figure}

\begin{figure*}[t]
  \centering
  \setlength{\tabcolsep}{1pt}
  \renewcommand{\arraystretch}{1}
  \newlength{\qualcellhand}
  \setlength{\qualcellhand}{\dimexpr(\textwidth-14pt-16pt)/8\relax}
  \newcommand{\qualimghand}[1]{%
    \includegraphics[width=\qualcellhand]{sec/4_experiments_imgs/hand_six/#1.png}}
  \newcommand{\qualrowhand}[1]{%
    \qualimghand{rgb_#1} & \qualimghand{hamer_#1} & \qualimghand{hamba_#1} &
    \qualimghand{wilor_#1} & \qualimghand{hawor_#1} & \qualimghand{haptic_#1} &
    \qualimghand{handflow_#1} & \qualimghand{ours_#1}}
  {\figfont
  \sbox{\qualtimebox}{\begin{tabular}[b]{@{}*{8}{c}@{}}
    \qualrowhand{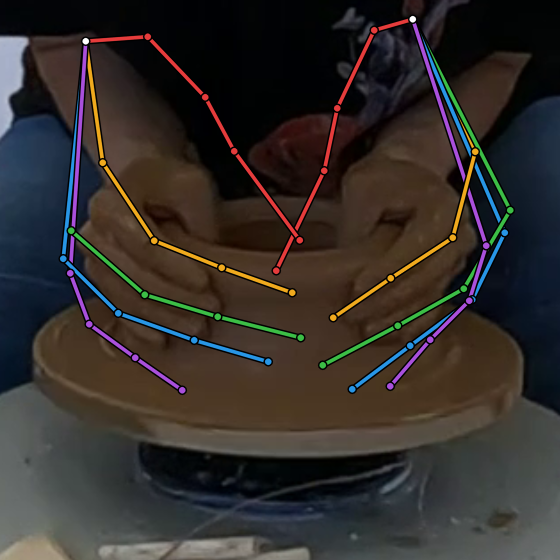} \\[0pt]
    \qualrowhand{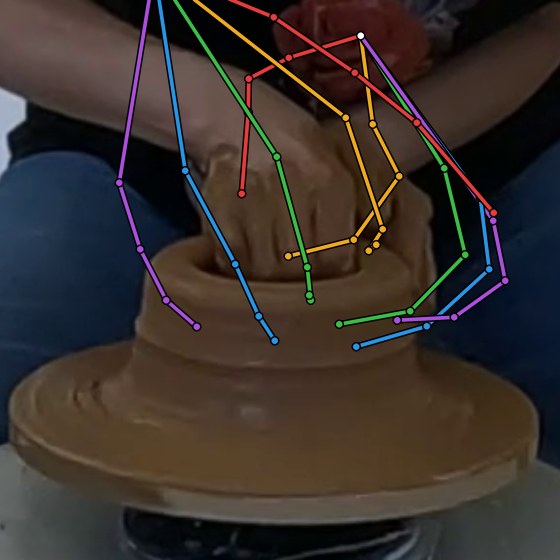} \\[0pt]
    \qualrowhand{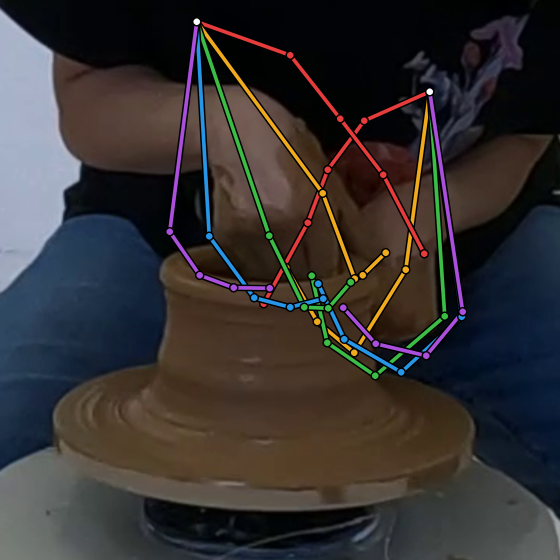}
  \end{tabular}}%
  \begin{tabular}{@{}c@{\hspace{3pt}}c@{}}
    & \begin{tabular}{@{}*{8}{>{\centering\arraybackslash}p{\qualcellhand}}@{}}
        \scriptsize RGB & \scriptsize HaMeR & \scriptsize Hamba & \scriptsize WiLoR &
        \scriptsize HaWoR & \scriptsize HaPTIC & \scriptsize HandFlow &
        \scriptsize \datasetname{} (ours)
      \end{tabular} \\[1pt]
    \qualtimearrow{\ht\qualtimebox} & \usebox{\qualtimebox}
  \end{tabular}}
  \caption{\textbf{Hand reconstruction on \datasetname{}.}
    Six hand baselines at three time steps of one evaluation sequence,
    with identical image crops across methods. Predictions are projected using their
    inference cameras, without alignment to our annotations.}
  \label{fig:qual-hand-baselines}
\end{figure*}

\paragraph{Object methods (\cref{tab:single-view-objects}).} All three methods receive cam05 at every fifth time step (6,275 frames).
MapAnything receives the full 4K frame, and the annotated clay mask selects
which of its output points are scored. SAM 3D Objects and Lift4D receive the
frame cut at native resolution to the clay region our pipeline uses, with the
annotated clay mask as a separate input (the alpha channel for SAM 3D Objects). MapAnything and SAM 3D Objects run
per frame with their public inference defaults; Lift4D runs on consecutive clips of at most 50
requested frames, and frames whose clay mask has fewer than 64 pixels count as
failures. Each output surface is aligned to our clay surface per frame by a
similarity ICP (24 PCA starts, the best three refined for 50 iterations on
2,000 points), without nonrigid alignment, and scored on 10,000 area samples.
CD-$L_1$ is half the sum of the two directed mean point-to-surface distances;
F@5 and F@10 are F-scores at 5 and 10~mm.

\paragraph{Hand--object methods (\cref{tab:single-view-hand-objects}).} We evaluate the right hand and clay across the static exo views of the 34
evaluation sequences, supplying annotation-derived boxes and masks as required
by each method. MCC-HO, HORT, and iHOI run on every 40th time step, and EasyHOI
on every 80th. ForeHOI receives eight consecutive time steps per clip,
sampled every 200 time steps, and GraG runs on cam05 with two 8-frame windows
per sequence. ForeHOI's reconstructed object is evaluated at each input frame.

\paragraph{Object evaluation.} We align each prediction to the reference with similarity ICP, allowing
rotation, translation, and uniform scale but no deformation. Meshes are
sampled with 10,000 area-uniform points; native point clouds from HORT and
MCC-HO use up to 10,000 points without surface fitting or upsampling.
CD-$L_1$, F@5, and F@10 are as for the object methods. For each method, the
valid predictions of a sequence are pooled into one mean, the sequence means
of each artist are averaged, and the reported score is the mean of the three
artists' scores; the object methods above are averaged the same way.

\paragraph{Hand evaluation.} EasyHOI and GraG are evaluated on their refined right MANO hands, expressed
in the input camera coordinates, using 21 joints and 778 corresponding
vertices. MPJPE and PVE are wrist-relative without scale fitting;
PA-MPJPE additionally uses similarity Procrustes alignment. Hand scores average
the valid samples within each camera, then equally across cameras within each
sequence, and equally across sequences. We omit hand metrics for iHOI and HORT
(unrefined input hands), MCC-HO (point clouds without correspondences), and
ForeHOI (no hand export).

The clay ablation of \cref{tab:clay-ablation} uses the same metrics. Each
variant reruns the
clay reconstruction of \cref{sec:fusion,sec:clay} from the same voxel grids
with one module removed: (b) scores the voted voxels of \cref{eq:carry}
directly, without the surface of revolution, and (c) fits the meridian to each
time step independently. Every tenth time step of 32 evaluation sequences is
compared with our clay annotation in the world frame without alignment, on
10,000 area samples per surface; scores are averaged over the time steps of a
sequence and then over sequences. Seen and Hidden split the distance from the
annotated surface to the variant's surface by whether a sample of the
annotated surface is seen by at least one static camera, \ie, projects into
the image with neither our clay annotation nor our body mesh in front of it
(66\% of samples are seen).

\section{Additional Experimental Results}
\label{sec:suppexp}

\Cref{fig:qual-grid-s7-018,fig:qual-grid-c005,fig:qual-grid-b004} show
the body, hand, and clay annotations on three sequences from three captures.

\Cref{fig:supp-gallery} shows our final annotation on one evaluation sequence of
every annotated session, from the start to the end of the shaping.

\Cref{tab:single-view-body} evaluates three whole-body methods, \cref{tab:multi-view-baselines,fig:qual-multiview} multiview methods,
and \cref{fig:qual-hand-baselines} the hand methods of
\cref{tab:single-view-hands}.

\begin{figure}[t]
  \centering
  \includegraphics[width=\linewidth]{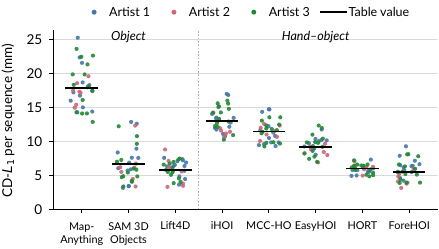}
  \caption{\textbf{Per-sequence clay error} of the methods of
  \cref{tab:supp-artist-breakdown}. Each dot is the mean CD-$L_1$ over the
  evaluated frames of one evaluation sequence, coloured by artist; black bars are
  the values of \cref{tab:single-view-objects,tab:single-view-hand-objects}.
  For every method, the error varies more between sequences than between
  artists.}
  \label{fig:supp-perseq}
\end{figure}

\Cref{tab:supp-artist-breakdown,fig:supp-perseq} break the object and
hand--object results of \cref{tab:single-view-objects,tab:single-view-hand-objects}
down by artist and by sequence.

\Cref{tab:interaction-statistics} compares how the hands meet the object in
\datasetname{} and in ARCTIC~\cite{fan2023arctic}, computed with the same code
on both. On \datasetname{}, the two hands work close to each other and move
slowly, and the little finger is near the object more often than the thumb,
unlike in ARCTIC; the share of hand-time near the object and the occlusion of
the hands are similar on both datasets.

\begin{table*}[t]
  \centering
  \caption{\textbf{Object and hand--object results per artist} on
  \datasetname{} with annotated masks. Artist~1 throws in S1--S4, artist~2 in
  S5--S6, and artist~3 in S7--S8. The methods and protocol are those of
  \cref{tab:single-view-objects,tab:single-view-hand-objects}; GraG, scored
  on two 8-frame windows per sequence, is left out. CD-$L_1$ in mm, F-scores in \%;
  Valid is the share of a method's inputs with a scored output. Each method's
  CD-$L_1$ stays within 2\,mm across the three artists.}
  \label{tab:supp-artist-breakdown}
  \small
  \setlength{\tabcolsep}{4pt}
  \begin{tabular}{@{}l *{9}{c} c@{}}
    \toprule
    \multirow{2}{*}{\textbf{Method}} & \multicolumn{3}{c}{\textbf{Artist 1}} & \multicolumn{3}{c}{\textbf{Artist 2}} & \multicolumn{3}{c}{\textbf{Artist 3}} & \multirow{2}{*}{\makecell{Valid\\(\%)}} \\
    \cmidrule(lr){2-4}\cmidrule(lr){5-7}\cmidrule(lr){8-10}
    & CD-$L_1$$\downarrow$ & F@5$\uparrow$ & F@10$\uparrow$ & CD-$L_1$$\downarrow$ & F@5$\uparrow$ & F@10$\uparrow$ & CD-$L_1$$\downarrow$ & F@5$\uparrow$ & F@10$\uparrow$ & \\
    \midrule
    MapAnything~\cite{keetha2026mapanything} & 18.04 & 19.34 & 33.47 & 17.16 & 24.44 & 38.13 & 18.17 & 20.32 & 34.63 & 100.0 \\
    SAM 3D Objects~\cite{sam3dteam2025sam3d} & 7.09 & 59.43 & 76.86 & 6.37 & 65.41 & 79.46 & 6.42 & 61.72 & 79.41 & 100.0 \\
    Lift4D~\cite{litman2026lift4d} & 6.16 & 55.15 & 80.43 & 5.45 & 61.53 & 83.02 & 5.78 & 58.61 & 81.83 & 100.0 \\
    \midrule
    iHOI~\cite{ye2022ihoi} & 13.33 & 26.19 & 47.51 & 11.97 & 28.38 & 51.21 & 13.54 & 25.75 & 46.51 & 98.1 \\
    MCC-HO~\cite{wu2024mccho} & 11.38 & 33.68 & 56.05 & 11.42 & 31.24 & 53.02 & 11.50 & 33.22 & 55.09 & 99.9 \\
    EasyHOI~\cite{liu2025easyhoi} & 9.54 & 34.87 & 61.91 & 8.44 & 42.65 & 68.21 & 9.46 & 38.39 & 63.84 & 83.2 \\
    HORT~\cite{chen2025hort} & 5.86 & 53.95 & 85.10 & 6.10 & 53.88 & 82.71 & 5.97 & 52.16 & 84.32 & $>$99.9 \\
    ForeHOI~\cite{chen2026forehoi} & 6.29 & 53.41 & 82.14 & 4.41 & 72.80 & 90.61 & 5.72 & 58.30 & 84.34 & 99.9 \\
    \bottomrule
  \end{tabular}
\end{table*}

\begin{table}[t]
  \centering
  \caption{\textbf{Hand--object statistics from annotated meshes,} computed
  with the same code on the 34 evaluation sequences of \datasetname{} and on
  ARCTIC~\cite{fan2023arctic} (motion capture), both sampled at 5\,Hz. Shares
  are of hand-time. ``Within'' is proximity between surfaces, not sensed
  contact. Hidden: a ray from a static camera meets the object (for
  fingertips, the object or the body) more than 10\,mm before the hand surface.}
  \label{tab:interaction-statistics}
  \small
  \setlength{\tabcolsep}{3pt}
  \begin{adjustbox}{max width=\linewidth}
  \begin{tabular}{@{}l c c@{}}
    \toprule
    & \textbf{\datasetname{}} & \textbf{ARCTIC} \\
    \midrule
    \multicolumn{3}{@{}l}{\textit{Different}} \\
    Hands within 10\,mm of each other & 47\% & 3\% \\
    Median palm speed (cm/s) & 1.7 & 11.5 \\
    Hand vertices within 5\,mm, median & 155 & 90 \\
    Thumb within 5\,mm & 41--45\% & 58--64\% \\
    Little finger within 5\,mm & 54--55\% & 35--38\% \\
    \addlinespace[2pt]
    \multicolumn{3}{@{}l}{\textit{Similar}} \\
    Hand within 5\,mm of the object & 73\% & 71\% \\
    Fingertip inside the object's opening & 33\% & 32\% \\
    Hand surface hidden by the object & 19\% & 21\% \\
    Fingertip views hidden & 30\% & 28\% \\
    \addlinespace[2pt]
    \multicolumn{3}{@{}l}{\textit{Capture}} \\
    Static exo views & 15--17 & 8 \\
    Sequences & 34 & 301 \\
    \bottomrule
  \end{tabular}
  \end{adjustbox}
\end{table}

\subsection{Hand--Object Methods That Fail on Clay}
\label{sec:supp-hoi-failures}

\paragraph{Setup.} HOLD~\cite{fan2024hold} and MagicHOI~\cite{wang2025magichoi} reconstruct
the hand and one rigid object from a monocular video. We run fresh clones of
their released code (HOLD 065c0e1, MagicHOI 3997e06) with the documented
settings on cam05 of an evaluation sequence, cut at native resolution to the
clay region (535~px), on 80 consecutive frames and on shorter windows of 10
and 30 frames.

\begin{figure}[t]
  \centering
  \includegraphics[width=\linewidth]{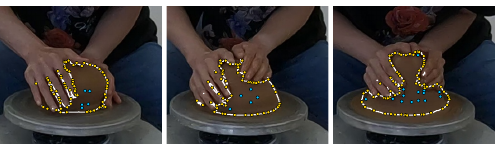}
  \caption{\textbf{HOLD's keypoints on clay,} on the first, middle, and last of
  its 80 input frames. White: the clay mask HOLD receives. Keypoints within
  4\,px of the mask edge are \textcolor[HTML]{C9A800}{yellow}, the others
  \textcolor[HTML]{0097C9}{blue}. Most lie on the silhouette or the boundary of
  the occluding hand, not on the clay.}
  \label{fig:supp-hold-keypoints}
\end{figure}

\paragraph{Structure from motion on clay.} Both methods estimate a per-frame object pose by structure from motion
(NetVLAD retrieval, SuperPoint and SuperGlue matching, COLMAP) on the masked
object and then fit one rigid object to all frames. Clay breaks three
assumptions of this stage. Wet clay has little texture: HOLD finds 47 to 94
keypoints per image, and 89\% of them lie within about 4~px of the mask
edge, on the silhouette or the boundary of the occluding hand, not on the
clay (\cref{fig:supp-hold-keypoints}).

 The clay spins and is nearly rotationally symmetric, so views at
different rotations look alike and matches are ambiguous. And the clay is not
rigid: its shape changes between frames. On 80 frames, HOLD's structure from
motion is degenerate, with a focal length of 425~px against the calibrated
1,758~px, radial distortion $k=-0.63$, and no image pair verified with 100 or
more inliers, so HOLD produces no object; on 10 frames it reconstructs no
model. MagicHOI keeps keypoints inside the mask, finds 9 to 41 per image, and
reconstructs no model from 80 frames or from 30.

\paragraph{Failure, not a missing input.} Object poses from outside would replace the stage each method is built on,
and none exist for clay: our annotation is a surface of revolution, whose spin
angle is undefined. Neither method's rigid object model can represent
reshaped clay. We therefore report both as failures in the caption of
\cref{tab:single-view-hand-objects}.

\section{Release and Ethics}
\label{sec:supp-release}

Upon acceptance, we will release SMPL-X body and hand annotations,
time-varying clay surfaces, and per-view label maps of clay, hands, arms, and the wheel
(\cref{sec:statistics}); \cref{tab:supp-release} lists the
annotation files of one sequence.

\begin{table}[t]
  \centering
  \caption{\textbf{Annotation files of one sequence} with $T$ time steps and
  $C$ static cameras. Lengths in metres.}
  \label{tab:supp-release}
  \small
  \setlength{\tabcolsep}{3pt}
  \begin{adjustbox}{max width=\linewidth}
  \begin{tabular}{@{}l p{0.62\linewidth}@{}}
    \toprule
    \textbf{File} & \textbf{Contents} \\
    \midrule
    \texttt{human/smplx.npz} & SMPL-X pose ($T\times165$), shape (16), and translation ($T\times3$); per-time-step body validity and, per hand, support and interpolation flags \\
    \texttt{human/smplx-mesh.npz} & the posed mesh: 10,475 vertices and 127 joints per time step, with the 21 joints of each hand \\
    \texttt{clay/clay.npz} & per time step, the meridian of the surface of revolution (256 points in $r$, $z$) and the axis offset and tilt (4); the wheel disc: centre, rotation, radius, and thickness \\
    \texttt{clay/roi\_cameras.npz} & per camera, intrinsics, fisheye distortion, pose, and the crop of the clay region; the source frame of every time step \\
    \texttt{clay/masks/<cam>/<t>.png} & per camera and time step, labels in the crop: background, clay, hand, arm, wheel \\
    \bottomrule
  \end{tabular}
  \end{adjustbox}
\end{table}

Data collection was approved by an institutional review board, all
participants gave informed consent, and faces are blurred in the paper's
figures.

\end{document}